\documentclass[10pt,twocolumn,letterpaper]{article}
\PassOptionsToPackage{table}{xcolor}
\usepackage[T1]{fontenc}
\usepackage[pagenumbers]{cvpr}
\usepackage{xspace,placeins,float,graphicx,pdflscape,booktabs,array,multirow,tabularx}
\usepackage[normalem]{ulem}
\usepackage{microtype,textcomp,gensymb,bm,pifont}
\usepackage{algorithm}
\usepackage[noend]{algpseudocode}
\algrenewcommand{\algorithmicrequire}{\textbf{Input:}}
\algrenewcommand{\algorithmicensure}{\textbf{Output:}}
\usepackage{xcolor,colortbl,tcolorbox}
\tcbuselibrary{breakable}
\usepackage{tikz,pgfplots}
\pgfplotsset{compat=1.18}
\usepackage{cuted}
\usepackage{etoc}
\definecolor{cvprblue}{rgb}{0.21,0.49,0.74}
\usepackage[pagebackref,breaklinks,colorlinks,allcolors=cvprblue]{hyperref}
\usepackage[capitalize]{cleveref}
\crefname{section}{Sec.}{Secs.}
\Crefname{section}{Section}{Sections}
\Crefname{table}{Table}{Tables}
\crefname{table}{Tab.}{Tabs.}
\crefname{algorithm}{Algorithm}{Algorithms}
\Crefname{algorithm}{Algorithm}{Algorithms}

\usepackage{amsmath,amsfonts,bm}

\def\eqref#1{equation~\ref{#1}}

\def\1{\bm{1}}

\DeclareMathAlphabet{\mathsfit}{\encodingdefault}{\sfdefault}{m}{sl}
\SetMathAlphabet{\mathsfit}{bold}{\encodingdefault}{\sfdefault}{bx}{n}

\DeclareMathOperator*{\argmax}{arg\,max}
\DeclareMathOperator*{\argmin}{arg\,min}

\tcbset{qaspacing/.style={before skip=10pt plus 2pt minus 1pt,
                        after skip=10pt plus 2pt minus 1pt}}

\definecolor{bestgreen}{RGB}{153,200,76}
\definecolor{worstred}{RGB}{192,0,0}

\definecolor{cbad}{HTML}{FFD0D0}
\definecolor{cmedium}{HTML}{FFF0D0}
\definecolor{cgood}{HTML}{90C060}

\newlength\savewidth

\definecolor{GreenColor}{rgb}{0.137,0.573,0.565}
\definecolor{ForestGreen}{rgb}{0.13,0.55,0.13}
\definecolor{Red}{rgb}{0.80,0.10,0.10} %
\definecolor{DeltaColor}{rgb}{0.039,0.73,0.71}
\definecolor{SigmaColor}{rgb}{0.98,0.45,0.0}
\definecolor{AlphaColor}{rgb}{0,0,0.8}
\definecolor{BetaColor}{rgb}{0.8,0,0.8}
\definecolor{GammaColor}{rgb}{0.514,0.34,0.224}
\definecolor{EpsilonColor}{rgb}{0.353,0.725,0.906}
\definecolor{PurpleColor}{HTML}{9839ff}
\definecolor{RedColor}{rgb}{0.949,0.275, 0.224}
\definecolor{citecolor}{HTML}{0071bc}

\definecolor{deepred}{HTML}{940000}
\definecolor{cvprblue}{rgb}{0.21,0.49,0.74}
\hypersetup{allcolors=cvprblue}

\providecommand{\ie}{\mbox{i.e.}\xspace}

\newcommand{\modelname}{\mbox{ContextDepth}\xspace}                  %
\newcommand{\longtitle}{Boosting Metric Depth \mbox{Estimation} via Richer Context}\xspace           %

\newcommand{\suppl}{\textcolor{magenta}{\emph{Sup.Mat.}}\xspace}

\newcommand{\queryimage}{x}                                    %
\newcommand{\outpaintedimage}[1]{\hat{x}_{#1}}                 %
\newcommand{\outpaintedset}{\hat{\mathcal{X}}}                 %
\newcommand{\candidatedepth}[1]{\hat{d}_{#1}}                  %
\newcommand{\depthset}{\hat{\mathcal{D}}}                      %
\newcommand{\candidateintrinsics}[1]{\hat{k}_{#1}}             %
\newcommand{\intrinsicsset}{\hat{\mathcal{K}}}                 %
\newcommand{\queryintrinsics}{k}                               %
\newcommand{\queryonlydepth}{\hat{d}_{\queryimage}}            %
\newcommand{\candidateindex}{i}                                %
\newcommand{\numcontexts}{N}                                   %
\newcommand{\referenceimage}{y}                                %
\newcommand{\referencedepth}{d_{\referenceimage}}              %
\newcommand{\referenceprediction}{\hat{d}_{\referenceimage}}   %
\newcommand{\referenceintrinsics}{k_{\referenceimage}}         %
\newcommand{\referenceerror}{e_{\referenceimage}}              %
\newcommand{\finaldepth}{\hat{d}^{\star}}                      %
\newcommand{\anchorindex}{a}                                   %
\newcommand{\selectedindex}{i^{\star}}                         %
\newcommand{\depthchange}[1]{\Delta_{#1}}                      %
\newcommand{\median}{\operatorname{median}}
\newcommand{\cameradistance}{\delta}                           %
\newcommand{\focal}[2]{f^{#1}_{#2}}                            %
\newcommand{\focalhat}[2]{\hat{f}^{#1}_{#2}}                   %
\newcommand{\focalindex}{\alpha}                               %
\newcommand{\pixelindex}{p}                                    %
\newcommand{\validpixel}[1]{\Omega_{#1}}                       %
\newcommand{\roipixels}{\Omega_{\mathrm{ROI}}}                 %
\newcommand{\concept}{z}                                       %
\newcommand{\conceptspace}{\mathcal{Z}}                        %
\newcommand{\prior}{\pi}                                       %
\newcommand{\likelihood}{\ell}                                 %
\newcommand{\outpaintedcontext}{c}                             %
\newcommand{\depthmodel}{\mathcal{F}}                          %
\newcommand{\medlog}{\operatorname{med}\log}                   %
\newcommand{\medlogset}[3]{\underset{\pixelindex\in#3}{\median}\;\log\frac{#1(\pixelindex)}{#2(\pixelindex)}}
\definecolor{OrangeColor}{RGB}{255,140,0}          %

\usepackage{balance}
\title{\modelname: \longtitle}
\definecolor{projectlink}{HTML}{A6673C}
\newcommand{\visitingmark}{\hyperlink{visiting-students}{\textcolor{black}{\S}}}
\author{Zeyu Xiao$^{1,2,\text{\visitingmark}}$ \quad Shuting Zhao$^{1,2,\text{\visitingmark}}$ \quad Yuliang Xiu$^{1\dagger}$\\
        $^{1}$Westlake University \qquad $^{2}$National University of Singapore\\
        $^{\dagger}$Corresponding Author\\[3pt]
        \href{https://zeyu-xiao.github.io/contextdepth/}{\textcolor{projectlink}{\normalfont\fontfamily{pcr}\bfseries\selectfont zeyu-xiao.github.io/contextdepth/}}}

\hypersetup{pdftitle={ContextDepth: Boosting Metric Depth Estimation via Richer Context},
            pdfauthor={Zeyu Xiao, Shuting Zhao, Yuliang Xiu}}

\renewcommand{\dblfloatpagefraction}{0.70}

\begin{document}
\raggedbottom
\etocdepthtag.toc{main}
\maketitle
\begingroup
\setlength{\stripsep}{2pt plus 1pt minus 1pt}
\begin{strip}
    \centering
    \includegraphics[width=0.95\linewidth]{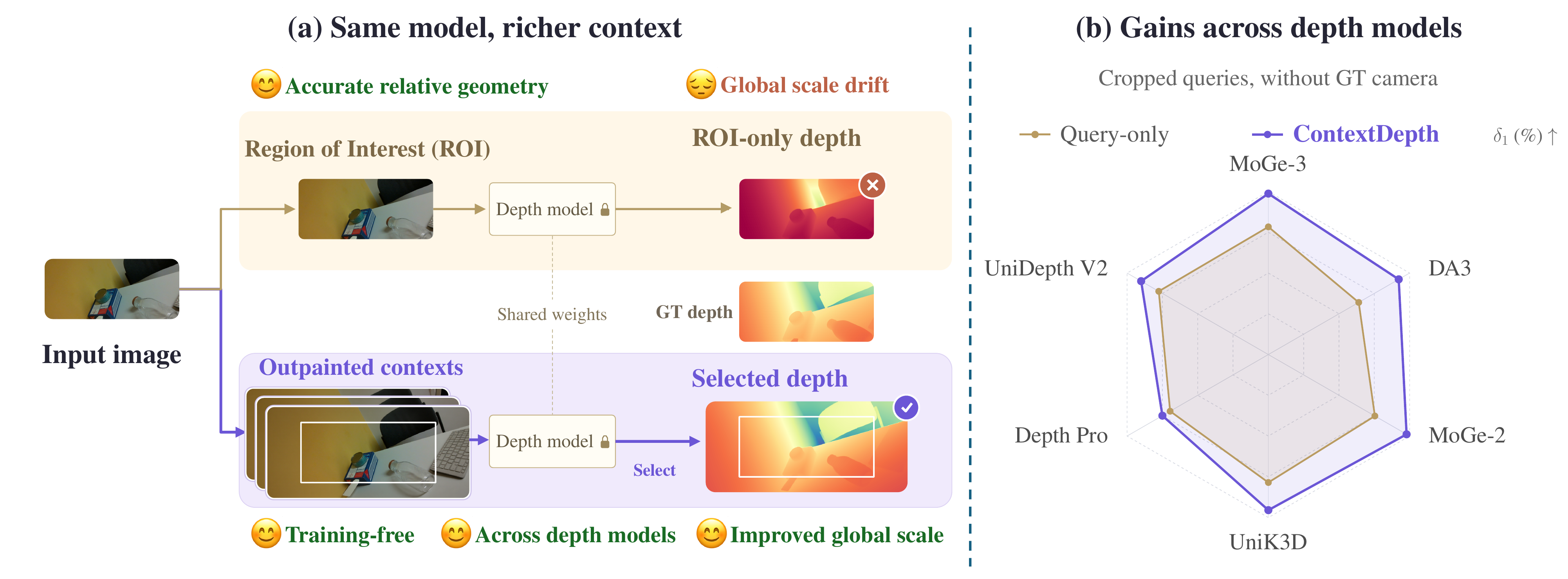}\par
    \captionsetup{type=figure,hypcap=false}
    \captionof{figure}{\textbf{Contextual depth reasoning with \modelname.}
    (a) Limited FOV can cause scale drift despite sharp relative geometry. \modelname outpaints surroundings and uses a retrieved reference to select depth, keeping model weights and query pixels fixed.
    (b) Context improves $\delta_1$ across six depth models.}
    \label{fig:teaser}
\end{strip}
\endgroup

{\renewcommand{\thefootnote}{\S}%
 \footnotetext[0]{\hypertarget{visiting-students}{Work done as visiting students at Westlake University.}}}

\begin{abstract}
    Monocular metric depth estimation is inherently ill-posed: a single image provides only a keyhole view of the scene, causing models to misestimate absolute scale despite recovering sharp relative geometry.
    While in-context learning (ICL) steers models through inputs alone, existing visual ICL frameworks focus on instructing generalist models on \emph{which} task to perform.
    We ask a different question: can context improve \emph{how well} a fixed specialist model executes its task?
    We therefore propose \textbf{\modelname}, a training-free spatial ICL framework that improves pretrained metric depth estimators without updating model weights or modifying raw query pixels.
    First outpaint, then select.
    \modelname surrounds the query with diverse outpainted contexts to produce candidate depth predictions.
    We retrieve similar scenes from a reference bank of images with ground-truth depth, including in-domain examples.
    The model's tendency to overestimate or underestimate depth on these references then guides candidate selection, yielding the final depth prediction.
    We evaluate six mainstream depth models on six benchmarks, with and without camera intrinsics.
    On cropped images, \modelname improves $\delta_1$ by up to $22.65$ percentage points on Depth Anything 3.
    On full images, additional context remains useful, but gains are smaller and less consistent across models.
    To further examine this observation, we vary the amount of real context with and without camera intrinsics to study diminishing returns.
    We find that not all models use additional context effectively, and their sensitivity to input field of view (FOV) varies.
    \modelname thus offers a training-free approach to improving metric depth estimation through spatial context expansion and reference guidance, while probing models' FOV sensitivity and efficiency in using additional context.
    We will release all code and provide \modelname as a plug-and-play skill.
\end{abstract}

\section{Introduction}
\label{sec:intro}
In-context learning (ICL) steers a pretrained model through its input alone: extended instructions placed in the prompt change the model's output without any parameter update~\cite{brown2020language}. Its effectiveness is well documented on LLMs, spanning few-shot demonstrations~\cite{brown2020language,agarwal2024many} and chain-of-thought reasoning~\cite{wei2022chain}. This principle was first established for text and has since been extended to vision, where a prompt of paired images tells a generalist model \emph{which} task to perform~\cite{wang2023painter,zhang2023what}. We ask a different question: can context improve \emph{how well} a fixed vision model executes a task it already knows? We probe this on monocular metric depth estimation, which predicts the absolute distance, in meters, between the camera and every pixel of a single RGB image---an output underpinning robot navigation and manipulation, autonomous driving, and AR/VR~\cite{xu2025towards,lin2025promptda,yu2026infinidepth}. The task offers a precise, quantitative measure of perceptual accuracy, so the benefit of added context is directly measurable.

Progress on metric depth, however, trails the relative domain. Feed-forward models recover accurate relative geometry with sharp boundaries~\cite{yu2026infinidepth,wang2025moge}, and diffusion-based estimators cast depth as a generative problem~\cite{ke2024marigold,pavlovic2026marigoldv2,fu2024geowizard}, yet accurate relative geometry alone does not determine absolute metric scale. Prior methods bridge the relative-to-metric gap via metric heads on relative backbones, canonical camera frames, or joint prediction of depth and intrinsics~\cite{bhat2023zoedepth,yin2023metric3d,piccinelli2024unidepth,piccinelli2025unidepthv2,bochkovskii2025depthpro,wang2025moge2,kong2026moge3,piccinelli2025unik3d,hu2024metric3dv2,lin2026depthanything3}.
However, these methods still require metric training supervision. The bottleneck is data: paired RGB-D captures are far costlier than RGB images~\cite{godard2019digging}. Beyond data, the task poses two fundamental challenges. First, depth is ambiguous: a single image is consistent with infinitely many 3D scenes~\cite{lee2019bigsmall}, making single-view recovery inherently one-to-many even with known camera intrinsics. Second, the camera frame offers only a keyhole view that cannot uniquely resolve overall spatial layout. The same local observation can thus match multiple scene configurations with different metric depths.

These limitations motivate us to explore new sources of information and richer context beyond the query pixels. The success of ICL in LLMs naturally raises a question for perception tasks: in what form should such external context be introduced to help a pretrained model infer absolute scale without updating its weights?

\begin{tcolorbox}[colback=gray!6, colframe=gray!50!black, boxrule=0.6pt, arc=2.5pt,
                  left=4pt, right=4pt, top=3pt, bottom=3pt, boxsep=1pt,
                  qaspacing]
\small
\textbf{Q1 --- How can we enrich context for metric depth?}\\[1.5pt]
\textbf{A: Outpaint, then select.} Outpainting adds plausible surroundings, while references from similar scenes guide the selection of context that improves absolute-scale estimation.
\end{tcolorbox}

We propose \modelname~(\cref{fig:teaser}), which enriches the context available to a pretrained metric depth model through two components: outpainting and reference-guided candidate selection. First, we keep the original image pixels fixed and use outpainting to generate candidate surroundings beyond the input field of view (FOV). These surroundings provide richer scene context, giving the depth model additional cues about spatial layout and scene scale. Second, we use references from similar scenes to guide selection among the resulting depth predictions. These references serve a role similar to in-domain examples in ICL: the direction of the model's scale error on them indicates which candidate to select for the query. Together, outpainting supplies additional scene information, while reference guidance helps select a prediction that better estimates absolute scale. This improves metric depth estimation without updating model weights, modifying the original image pixels, or rescaling the selected depth prediction.

\begin{tcolorbox}[colback=gray!6, colframe=gray!50!black, boxrule=0.6pt, arc=2.5pt,
                  left=4pt, right=4pt, top=3pt, bottom=3pt, boxsep=1pt,
                  qaspacing]
\small
\textbf{Q2 --- Does richer context improve metric depth?}\\[1.5pt]
\textbf{A: Yes, yet with diminishing returns.} The complete pipeline improves most models on both cropped and full images, with smaller gains when the original context is richer.
\end{tcolorbox}

Across six models and six benchmarks, the complete pipeline improves $\delta_1$ in all 12 model--camera settings on cropped images and 11 of 12 on full images (\cref{tab:exp_generated_delta1}). Gains are generally smaller on full images, where more scene context is already visible. This pattern of diminishing returns also appears in controlled experiments that progressively restore real surroundings: for several models, the marginal benefit decreases as the visible scene expands (\cref{sec:exp_probe}).

\begin{tcolorbox}[colback=gray!6, colframe=gray!50!black, boxrule=0.6pt, arc=2.5pt,
                  left=4pt, right=4pt, top=3pt, bottom=3pt, boxsep=1pt,
                  qaspacing]
\small
\textbf{Q3 --- Do all models benefit from richer context?}\\[1.5pt]
\textbf{A: Not always.} FOV sensitivity can offset the benefit of added scene cues, so some models fail to use richer context effectively.
\end{tcolorbox}

\looseness=-1 Depth Pro without query intrinsics is the full-image exception, prompting us to examine why richer context does not always help. Controlled experiments with real surroundings show that models differ in both their use of added context and their sensitivity to FOV changes (\cref{sec:exp_probe}). Depth Pro predicts focal length separately from focal-normalized inverse depth, so focal-estimation errors directly affect its final metric scale. Changes in canvas and composition can disturb focal estimation, offsetting the benefit of added scene cues (\suppl's~\cref{sec:supl_full_image}). These findings suggest that gains depend on a model's ability to use richer context while maintaining accurate scale estimates as the FOV changes. \modelname thus also provides a probe of FOV sensitivity and context use.

Our main contributions are threefold:\par\nopagebreak
\begin{itemize}[leftmargin=0pt, labelsep=4pt, itemsep=2pt, topsep=3pt, beginpenalty=10000]
    \item \textbf{\modelname.} We combine outpainting with reference-guided candidate selection to strengthen pretrained models' ability to estimate absolute depth. Model weights and original image pixels remain fixed; reference error provides only a selection direction.
    \item \textbf{Performance.} Across six mainstream depth models and six benchmarks, the complete pipeline improves most models on both cropped and full images, with diminishing returns as the original context becomes richer.
    \item \looseness=-1 \textbf{FOV sensitivity probe.} Controlled analyses with real context and camera reveal differences in how models use richer context and maintain metric scale as the FOV changes. \modelname also provides a probe of these properties.
\end{itemize}

Head-worn capture devices are adopting wider FOVs to capture more scene context and maintain visibility of hand--object interactions. GenRobot's DAS Ego increases its overall horizontal coverage from $270^\circ$ in the first generation to $340^\circ$ in DAS Ego~2.0. At the individual-camera level, GILabs expands the FOV from $120^\circ\!\times\!72^\circ$ (horizontal $\times$ vertical) in EGO1 to $157^\circ\!\times\!84^\circ$ in EGO1GS. This trend strengthens the practical relevance of both training-free metric depth enhancement and our FOV probing pipeline for exploiting richer context and assessing how \mbox{reliably depth models use it.}

\section{Related Work}
\label{sec:related}

\subsection{Metric Depth Estimation}
\label{sec:related_a}
Monocular metric depth estimation recovers absolute 3D scene geometry from a single RGB image, where camera-dependent scale ambiguity and cross-scene generalization remain fundamental challenges. ZoeDepth~\cite{bhat2023zoedepth} incorporates metric depth heads on relative-depth backbones, while Metric3D~\cite{yin2023metric3d} normalizes camera views into a canonical space to resolve scale ambiguity across different focal lengths. The UniDepth family~\cite{piccinelli2024unidepth,piccinelli2025unidepthv2} and UniK3D~\cite{piccinelli2025unik3d} jointly predict depth and camera intrinsics to accommodate diverse uncalibrated setups. Recent work has focused on improving scale fidelity and high-frequency geometric detail: Depth Pro~\cite{bochkovskii2025depthpro} employs a multi-scale architecture for zero-shot metric depth, MoGe-2~\cite{wang2025moge2} predicts metric point maps directly, MoGe-3~\cite{kong2026moge3} refines geometric details through sparse volumetric representations, and Depth Anything 3~\cite{lin2026depthanything3} unifies monocular and multi-view geometry via a depth--ray formulation. These methods primarily enhance performance through model architectures, camera modeling, or supervised training on metric datasets. In contrast, we propose a training-free inference framework that enriches spatial context and uses reference guidance to improve metric depth predictions on a frozen model.

\subsection{Visual In-Context Learning}
\label{sec:related_b}
In-context learning steers pretrained models through input prompts alone without updating model parameters~\cite{brown2020language}. In computer vision, visual in-context learning provides paired visual examples to guide task execution at inference time. Visual Prompting~\cite{bar2022visualprompting} formulates in-context prediction as image inpainting on example grids, while Painter~\cite{wang2023painter} and SegGPT~\cite{wang2023seggpt} adopt unified output representations to enable example-driven multi-task prediction and segmentation. Example quality and composition also directly influence prediction accuracy: \citet{zhang2023what} investigate demonstration retrieval and selection, while Condenser~\cite{condenser2025} and PromptHub~\cite{prompthub2026} aggregate multiple visual prompts to combine complementary evidence. Beyond discriminative tasks, PromptDiffusion~\cite{wang2023promptdiffusion} and VisualCloze~\cite{visualcloze2025} adapt visual in-context learning to generative diffusion models, and SD-VICL~\cite{sdvicl2025} shows that off-the-shelf diffusion models possess in-context capabilities without fine-tuning. While prior works use in-context examples to specify \emph{which} task a generalist vision or diffusion model should perform, we apply spatial in-context learning to a single-task specialist, probing whether generated spatial context and reference evidence can improve \emph{how well} a fixed metric depth estimator performs.

\section{Method}
\label{sec:method}

\begin{figure*}[!t]
    \centering
    \includegraphics[width=\linewidth]{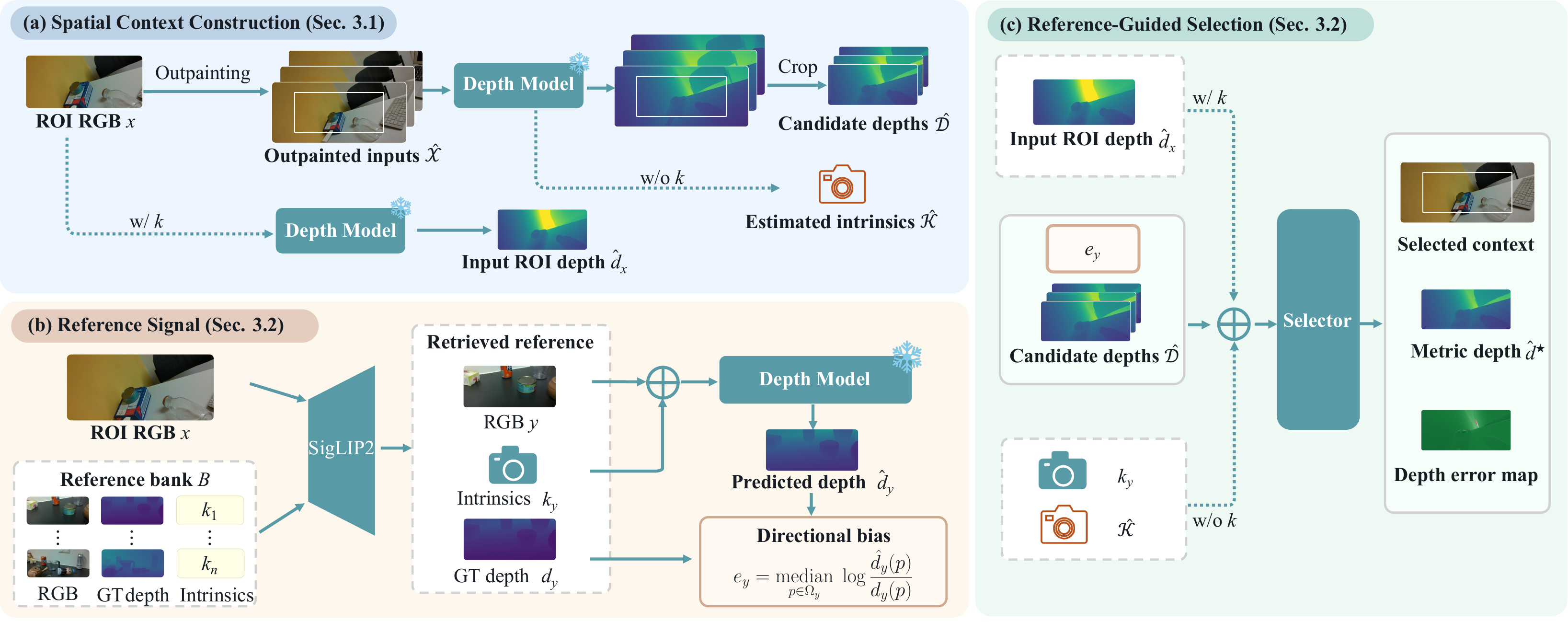}
    \caption{\textbf{Overview of \modelname.}
    \textbf{(a)} We generate multiple outpainted contexts while preserving
    the original ROI pixels, run the same frozen depth model on each expanded
    image, and crop the predictions back to the ROI.
    \textbf{(b)} We retrieve a reference image similar to the input and
    compare the model's prediction with the ground-truth reference depth map
    to obtain a directional bias.
    \textbf{(c)} The selector uses this bias to choose the final ROI depth.
    }
    \label{fig:pipeline}
\end{figure*}

Our goal is to apply in-context learning (ICL) to monocular metric depth estimation: introducing visual context to improve metric accuracy without model finetuning (\cref{fig:pipeline}). We first construct spatial context around the input image (\cref{sec:spatial_context}). Then, a reference image with known depth guides candidate selection with or without known query intrinsics (\cref{sec:context_selection}). See \suppl's~\cref{sec:supl_spatial_icl_view} for a latent-concept view and relative-depth analyses.

\subsection{Spatial Context Construction}
\label{sec:spatial_context}

Given an RGB image $\queryimage$, an outpainting model, OneReward~\cite{gong2025onereward}, generates visual context beyond its boundaries, with $\queryimage$ centered on the expanded canvas (\cref{fig:pipeline}(a)). We refer to $\queryimage$ as the region of interest (ROI) pixels or the query image. The generated surroundings form the spatial context for estimating the metric depth of the ROI pixels.
The outpainting model may slightly alter pixels inside the ROI. We therefore paste the original pixels back, so that only the generated surroundings serve as context. Repeating this process yields $\numcontexts$ candidates $\outpaintedset=\{\outpaintedimage{\candidateindex}\}_{\candidateindex=1}^{\numcontexts}$, $\candidateindex\in\{1,\ldots,\numcontexts\}$.

Next, each candidate is processed independently by the same frozen depth model, and the prediction is cropped back to the ROI at its original resolution, giving $\candidatedepth{\candidateindex}$. Over all candidates this yields the prediction set $\depthset=\{\candidatedepth{\candidateindex}\}_{\candidateindex=1}^{\numcontexts}$ and, when the model estimates intrinsics, the set $\intrinsicsset=\{\candidateintrinsics{\candidateindex}\}_{\candidateindex=1}^{\numcontexts}$.

\subsection{Reference-Guided Context Selection}
\label{sec:context_selection}

\subsubsection{Overview}
\label{sec:selection_overview}

For a query $\queryimage$, a retrieved reference guides selection of the final depth $\finaldepth$ from the candidate predictions $\depthset$ (\cref{sec:spatial_context}).

The reference bank stores RGB images with ground-truth depth (\ie, RGBD scans) and intrinsics. A frozen encoder SigLIP2~\citep{tschannen2025siglip2} retrieves the image visually most similar to the query, yielding the triplet $(\referenceimage,\referencedepth,\referenceintrinsics)$; the bank's construction and composition are examined in \cref{sec:experiments}.

The selection exploits the \textbf{model's scene-dependent bias}. As discussed in \suppl's~\cref{sec:supl_spatial_icl_view}, scale estimation is prior-driven, so the model errs in a direction that depends largely on the type of scene. Since the reference depicts a scene similar to the query, the model tends to err on it in the same direction as on the query. Comparing the model's prediction on the reference against its ground-truth depth therefore estimates this bias: whether the model tends to over- or under-estimate depth for scenes of this type. Selection keeps the candidate whose scale change corrects this bias.

The reference also supplies \textbf{camera calibration}. When $\queryintrinsics$ are unknown, the reference intrinsics $\referenceintrinsics$ serve as calibration for depth estimation. Selection favors candidates that correct the model bias and have intrinsics close to the reference. \Cref{alg:reference_guided_selection} summarizes the procedure; \cref{sec:selection_unknown_intrinsics,sec:selection_known_intrinsics} give the two branches. \suppl's~\cref{sec:supl_reference_strategy,sec:supl_reference_strategy_absrel} compare selection with direct rescaling.

\begin{algorithm*}[t]
    \caption{Reference-guided outpainting selection}
    \label{alg:reference_guided_selection}
    \small
    \setlength{\parskip}{0pt}
    \algrenewcommand{\algorithmicindent}{0.75em}
    \begin{algorithmic}[1]
        \Require Candidates $\outpaintedset=\{\outpaintedimage{\candidateindex}\}_{\candidateindex=1}^{\numcontexts}$ with predictions $\depthset=\{\candidatedepth{\candidateindex}\}$; reference $(\referenceimage,\referencedepth,\referenceintrinsics)$;\quad \textbf{Output:} final query depth $\finaldepth$
        \Statex \hspace{\algorithmicindent} Unknown mode: estimates $\intrinsicsset=\{\candidateintrinsics{\candidateindex}\}$;\quad Known mode: query intrinsics $\queryintrinsics$ and baseline $\queryonlydepth$
        \Statex \hspace{\algorithmicindent} $\depthmodel$: frozen depth model;\; $\cameradistance$: intrinsics distance (Eq.~\ref{eq:anchor});\; $\medlog$: pixelwise median log ratio (Eqs.~\ref{eq:reference_error},~\ref{eq:depth_change_unknown},~\ref{eq:selection_known})
        \State $\referenceprediction \gets \depthmodel(\referenceimage;\,\referenceintrinsics)$
        \State $\referenceerror \gets \medlogset{\referenceprediction}{\referencedepth}{\validpixel{\referenceimage}}$
        \algstore{sharedstart}
    \end{algorithmic}
    \noindent\begin{minipage}[t]{0.49\linewidth}\raggedright
    \begin{algorithmic}[1]
        \algrestore{sharedstart}
        \If{$\queryintrinsics$ unknown}
            \State $\anchorindex \gets \argmin_{\candidateindex}\,\cameradistance(\candidateintrinsics{\candidateindex},\,\referenceintrinsics)$
            \State $\mathcal{E} \gets \{\candidateindex : \referenceerror \cdot \depthchange{\candidateindex} < 0\}$
            \State $\selectedindex \gets \argmin_{\candidateindex \in \mathcal{E}}\,\cameradistance(\candidateintrinsics{\candidateindex},\,\referenceintrinsics)$ \textbf{if} $\mathcal{E}\neq\emptyset$ \textbf{else} $\anchorindex$
        \algstore{branchchange}
    \end{algorithmic}
    \end{minipage}\hfill
    \begin{minipage}[t]{0.49\linewidth}\raggedright
    \begin{algorithmic}[1]
        \algrestore{branchchange}
        \Else \Comment{$\queryintrinsics$ known}
            \State $\mathcal{E} \gets \{\candidateindex : \depthchange{\candidateindex} < 0\}$ \textbf{if} $\referenceerror>0$ \textbf{else} $\{\candidateindex : \depthchange{\candidateindex} \geq 0\}$
            \State $\selectedindex \gets \argmax_{\candidateindex \in \mathcal{E}}\,|\depthchange{\candidateindex}|$
            \If{$\mathcal{E} = \emptyset$}
                \State \Return $\finaldepth \gets \queryonlydepth$
            \EndIf
        \EndIf
        \algstore{branchend}
    \end{algorithmic}
    \end{minipage}
    \begin{algorithmic}[1]
        \algrestore{branchend}
        \State \Return $\finaldepth \gets \candidatedepth{\selectedindex}$
    \end{algorithmic}
\end{algorithm*}

\subsubsection{Selection with Unknown Query Intrinsics}
\label{sec:selection_unknown_intrinsics}

We predict reference depth $\referenceprediction$ from $\referenceimage$ with known intrinsics $\referenceintrinsics$. Its signed median log ratio to the GT depth $\referencedepth$ is:
\begin{equation}
    \referenceerror
    \;=\; \underset{\pixelindex\in\validpixel{\referenceimage}}{\median}\;
    \log\frac{\referenceprediction(\pixelindex)}{\referencedepth(\pixelindex)}.
    \label{eq:reference_error}
\end{equation}
Here, $\referenceerror$ is a \emph{directional bias}:
$\referenceerror>0$ means the model overestimates reference depth, and $\referenceerror<0$ means it underestimates. The ratio and logarithm are pixelwise, and $\validpixel{\referenceimage}\subset\{1,\ldots,H\}\times\{1,\ldots,W\}$ collects the pixels where both depths are finite and positive; the same convention defines the valid sets in all subsequent equations. This sign sets the depth-change direction for filtering.

\begingroup
\predisplaypenalty=0
Each outpainting $\outpaintedimage{\candidateindex}\in\outpaintedset$ comes with a depth prediction $\candidatedepth{\candidateindex}$ and model-estimated intrinsics $\candidateintrinsics{\candidateindex}\in\intrinsicsset$. The anchor $\outpaintedimage{\anchorindex}$ is the candidate whose estimated intrinsics are closest to $\referenceintrinsics$:
\begin{equation}
    \begin{aligned}
    \anchorindex
    &= \argmin_{\candidateindex}\,
    \cameradistance\!\left(\candidateintrinsics{\candidateindex},\,\referenceintrinsics\right),\\
    \cameradistance\!\left(\candidateintrinsics{\candidateindex},\,\referenceintrinsics\right)
    &= \sum_{\focalindex\in\{u,v\}}
    \Bigl(\log\frac{\focalhat{\focalindex}{\candidateindex}}{\focal{\focalindex}{\referenceimage}}\Bigr)^{\!2}.
    \end{aligned}
    \label{eq:anchor}
\end{equation}
\par\endgroup
Here, $u$ and $v$ denote the horizontal and vertical image axes, respectively, and $\candidatedepth{\anchorindex}$ is the baseline for comparison. The distance $\cameradistance$ compares the model-reported focal components $\{\focalhat{\focalindex}{\candidateindex}\}_{\focalindex\in\{u,v\}}$ with the reference focal components $\{\focal{\focalindex}{\referenceimage}\}_{\focalindex\in\{u,v\}}$, each normalized by \mbox{its image dimension.}

Each candidate's depth change from the anchor is the median of the pixelwise log-depth ratio over the common query pixels $\roipixels$ where all $\numcontexts$ predictions are \mbox{finite and positive:}
\begin{equation}
    \depthchange{\candidateindex}
    \;=\; \underset{\pixelindex\in\roipixels}{\median}\;
    \log\frac{\candidatedepth{\candidateindex}(\pixelindex)}{\candidatedepth{\anchorindex}(\pixelindex)}.
    \label{eq:depth_change_unknown}
\end{equation}
We retain candidates whose change has the opposite sign to $\referenceerror$, \ie the eligible set $\mathcal{E}=\{\candidateindex:\referenceerror\cdot\depthchange{\candidateindex}<0\}$, and among them select the one whose estimated intrinsics are \mbox{closest to $\referenceintrinsics$:}
\begin{equation}
    \selectedindex
    \;=\;
    \begin{cases}
        \displaystyle\argmin_{\scriptscriptstyle\candidateindex\in\mathcal{E}}
        \cameradistance\!\left(\candidateintrinsics{\candidateindex},\,\referenceintrinsics\right),
        & \text{if } \mathcal{E}\neq\emptyset,\\[4pt]
        \anchorindex, & \text{otherwise}.
    \end{cases}
    \label{eq:selection_unknown}
\end{equation}
We return $\finaldepth=\candidatedepth{\selectedindex}$ without rescaling.

\subsubsection{Selection with Known Query Intrinsics}
\label{sec:selection_known_intrinsics}

When the query intrinsics $\queryintrinsics$ are known, both the query $\queryimage$ and each candidate $\outpaintedimage{\candidateindex}\in\outpaintedset$ are processed with this calibration, using the query-only prediction $\queryonlydepth$ as the baseline. The sign of $\referenceerror$ sets the required direction of change: candidates with $\depthchange{\candidateindex}<0$ qualify when $\referenceerror>0$, and those with $\depthchange{\candidateindex}\geq0$ qualify when $\referenceerror\leq0$. Among qualifying candidates, we select the one with the largest change:
\begin{equation}
    \selectedindex
    \;=\;
    \begin{cases}
        \displaystyle\argmax_{\candidateindex:\,\depthchange{\candidateindex}<0}
        \bigl|\depthchange{\candidateindex}\bigr|,
        & \text{if } \referenceerror>0,\\[4pt]
        \displaystyle\argmax_{\candidateindex:\,\depthchange{\candidateindex}\geq0}
        \depthchange{\candidateindex},
        & \text{if } \referenceerror\leq0,
    \end{cases}
    \label{eq:selection_known}
\end{equation}
where
\begin{equation*}
    \depthchange{\candidateindex}
    \;=\; \underset{\pixelindex\in\validpixel{\queryimage}}{\median}\;
    \log\frac{\candidatedepth{\candidateindex}(\pixelindex)}{\queryonlydepth(\pixelindex)}.
\end{equation*}
The final prediction is $\finaldepth=\candidatedepth{\selectedindex}$ if any candidate qualifies, and $\finaldepth=\queryonlydepth$ otherwise.

\section{Experiments}
\label{sec:experiments}

We test context expansion, FOV sensitivity, and reference guidance. Additional experiments are in \suppl's~\cref{sec:supl_detailed_results}.

\subsection{Settings}
\label{sec:expr_setting}

\textbf{Data and models.}
Following MoGe-2 preprocessing~\cite{wang2025moge2}, we evaluate 3,406 images from NYUv2, KITTI, ETH3D, HAMMER, iBims-1, and DIODE~\citep{silberman2012indoor,geiger2012kitti,schoeps2017eth3d,jung2022hammer,koch2018ibims,vasiljevic2019diode}. We freeze all six models: MoGe-2, MoGe-3, Depth Anything 3 (DA3), UniDepth V2, UniK3D, and Depth Pro~\citep{wang2025moge2,kong2026moge3,lin2026depthanything3,piccinelli2025unidepthv2,piccinelli2025unik3d,bochkovskii2025depthpro}. DA3 uses DA3Metric-Large with known query intrinsics and DA3Nested-Giant-Large without; the others use the same checkpoint in both settings. Implementation details are in \suppl's~\cref{sec:supl_impl}.

\textbf{Context expansion.}
Center crops span two-thirds of the original width and height.
In \cref{tab:exp_generated_delta1,tab:exp_banks_combined}, we extend cropped queries by $25\%$ per side and full-image queries by $10\%$ per side for all six models, with or without query intrinsics. The latter gives a nominal $1.2W\times1.2H$ canvas for a $W\times H$ image.
We reuse generated surroundings across models and camera settings, scoring only query pixels.

\textbf{Metrics.}
\looseness=-1 We report threshold accuracy ($\delta_1\uparrow$) and absolute relative error ($\mathrm{AbsRel}\downarrow$)~\cite{godard2019digging}, averaged over valid pixels and then equally over images. We apply no test-time scale or shift alignment. Tables report $\delta_1$; AbsRel results are in \suppl's~\cref{sec:supl_absrel_results}.

\subsection{Comparisons}
\label{sec:compare}

\refstepcounter{subsubsection}
\label{sec:exp_cropped}
\begin{tcolorbox}[colback=gray!6, colframe=gray!50!black, boxrule=0.6pt, arc=2.5pt,
left=4pt, right=4pt, top=3pt, bottom=3pt, boxsep=1pt, qaspacing]
\small
\textbf{Q1: Does added context help cropped images?}\\[1.5pt]
\textbf{A: Yes.} Outpainting alone helps most models. Reference-guided selection adds gains for all six models and recovers cases where a single outpainting hurts.
\end{tcolorbox}

\begin{figure*}[p]
\centering
\begingroup
\definecolor{expBase}{HTML}{E5E5E5}
\definecolor{expGreenLight}{HTML}{E0F2DF}
\definecolor{expGreenDeep}{HTML}{87C995}
\definecolor{expRedLight}{HTML}{FBE1DD}
\definecolor{expRedDeep}{HTML}{EBA2A2}
\definecolor{expBlue}{HTML}{DDE7F5}
\definecolor{expYellow}{HTML}{FFF4C8}

\begin{minipage}{\linewidth}\centering\small
\captionsetup{type=table,hypcap=false}
\caption{Generated context on cropped and full-image queries ($\delta_1\uparrow$; 3,406 images). Outpaint uses seed 0; Outpaint + Select uses the mixed bank ($N=3$). Gray: Query-only. Green/red: gains/drops; blue/yellow: small gains/drops ($|\Delta\delta_1|<2$ relative to Query-only). Bold: best per model and setting. $\dagger$: Depth Pro, analyzed in Q3.}
\label{tab:exp_generated_delta1}
\label{tab:quantitative}
\setlength{\tabcolsep}{0pt}\renewcommand{\arraystretch}{1.08}
\begin{tabularx}{\textwidth}{@{}>{\raggedright\arraybackslash}p{61pt}@{\hspace{5pt}}*{3}{>{\centering\arraybackslash}X}@{\hspace{5pt}}*{3}{>{\centering\arraybackslash}X}@{\hspace{9pt}}*{3}{>{\centering\arraybackslash}X}@{\hspace{5pt}}*{3}{>{\centering\arraybackslash}X}@{}}\toprule
 & \multicolumn{6}{c}{\textbf{Without GT camera}} & \multicolumn{6}{c}{\textbf{With GT camera}} \\
\cmidrule(lr){2-7}\cmidrule(lr){8-13}
 & \multicolumn{3}{c}{Crop} & \multicolumn{3}{c}{Full image} & \multicolumn{3}{c}{Crop} & \multicolumn{3}{c}{Full image} \\
\cmidrule(lr){2-4}\cmidrule(lr){5-7}\cmidrule(lr){8-10}\cmidrule(lr){11-13}
Model & {\scriptsize Query-only} & {\scriptsize Outpaint} & \shortstack{\scriptsize Outpaint\\[-1pt]\scriptsize + Select} & {\scriptsize Query-only} & {\scriptsize Outpaint} & \shortstack{\scriptsize Outpaint\\[-1pt]\scriptsize + Select} & {\scriptsize Query-only} & {\scriptsize Outpaint} & \shortstack{\scriptsize Outpaint\\[-1pt]\scriptsize + Select} & {\scriptsize Query-only} & {\scriptsize Outpaint} & \shortstack{\scriptsize Outpaint\\[-1pt]\scriptsize + Select} \\\midrule
MoGe-3 & \cellcolor{expBase}62.67 & \cellcolor{expGreenDeep!75!expGreenLight}76.73 & \cellcolor{expGreenDeep!81!expGreenLight}\textbf{78.99} & \cellcolor{expBase}79.63 & \cellcolor{expGreenDeep!45!expGreenLight}84.77 & \cellcolor{expGreenDeep!48!expGreenLight}\textbf{85.40} & \cellcolor{expBase}78.36 & \cellcolor{expBlue}78.84 & \cellcolor{expGreenDeep!34!expGreenLight}\textbf{81.21} & \cellcolor{expBase}84.83 & \cellcolor{expBlue}85.81 & \cellcolor{expBlue}\textbf{86.53} \\
DA3 & \cellcolor{expBase}51.17 & \cellcolor{expGreenDeep!83!expGreenLight}68.47 & \cellcolor{expGreenDeep!95!expGreenLight}\textbf{73.82} & \cellcolor{expBase}73.06 & \cellcolor{expGreenDeep!32!expGreenLight}75.69 & \cellcolor{expGreenDeep!47!expGreenLight}\textbf{78.67} & \cellcolor{expBase}73.99 & \cellcolor{expGreenDeep!48!expGreenLight}79.64 & \cellcolor{expGreenDeep!53!expGreenLight}\textbf{81.05} & \cellcolor{expBase}84.17 & \cellcolor{expBlue}85.21 & \cellcolor{expGreenDeep!31!expGreenLight}\textbf{86.65} \\
MoGe-2 & \cellcolor{expBase}60.32 & \cellcolor{expGreenDeep!82!expGreenLight}77.06 & \cellcolor{expGreenDeep!85!expGreenLight}\textbf{78.28} & \cellcolor{expBase}78.35 & \cellcolor{expGreenDeep!48!expGreenLight}84.07 & \cellcolor{expGreenDeep!50!expGreenLight}\textbf{84.64} & \cellcolor{expBase}80.39 & \cellcolor{expBlue}82.02 & \cellcolor{expGreenDeep!31!expGreenLight}\textbf{82.83} & \cellcolor{expBase}86.77 & \cellcolor{expBlue}87.36 & \cellcolor{expBlue}\textbf{87.57} \\
UniDepth V2 & \cellcolor{expBase}62.06 & \cellcolor{expGreenDeep!56!expGreenLight}69.91 & \cellcolor{expGreenDeep!63!expGreenLight}\textbf{72.04} & \cellcolor{expBase}69.49 & \cellcolor{expBlue}71.23 & \cellcolor{expGreenDeep!33!expGreenLight}\textbf{72.24} & \cellcolor{expBase}73.01 & \cellcolor{expYellow}72.85 & \cellcolor{expGreenDeep!32!expGreenLight}\textbf{75.56} & \cellcolor{expBase}77.37 & \cellcolor{expYellow}77.28 & \cellcolor{expGreenDeep!32!expGreenLight}\textbf{79.92} \\
UniK3D & \cellcolor{expBase}62.80 & \cellcolor{expGreenDeep!69!expGreenLight}74.68 & \cellcolor{expGreenDeep!74!expGreenLight}\textbf{76.37} & \cellcolor{expBase}80.85 & \cellcolor{expBlue}81.03 & \cellcolor{expBlue}\textbf{81.58} & \cellcolor{expBase}76.26 & \cellcolor{expBlue}76.74 & \cellcolor{expGreenDeep!31!expGreenLight}\textbf{78.62} & \cellcolor{expBase}83.94 & \cellcolor{expYellow}82.73 & \cellcolor{expBlue}\textbf{84.87} \\
Depth Pro$^{\dagger}$ & \cellcolor{expBase}55.62 & \cellcolor{expBlue}57.40 & \cellcolor{expGreenDeep!42!expGreenLight}\textbf{60.00} & \cellcolor{expBase}\textbf{62.09} & \cellcolor{expRedDeep!74!expRedLight}48.48 & \cellcolor{expRedDeep!70!expRedLight}49.85 & \cellcolor{expBase}68.12 & \cellcolor{expYellow}67.75 & \cellcolor{expGreenDeep!31!expGreenLight}\textbf{70.56} & \cellcolor{expBase}67.69 & \cellcolor{expYellow}66.59 & \cellcolor{expBlue}\textbf{68.97} \\
\bottomrule\end{tabularx}\end{minipage}
\endgroup
\par
\vspace{10pt}
\includegraphics[width=\linewidth]{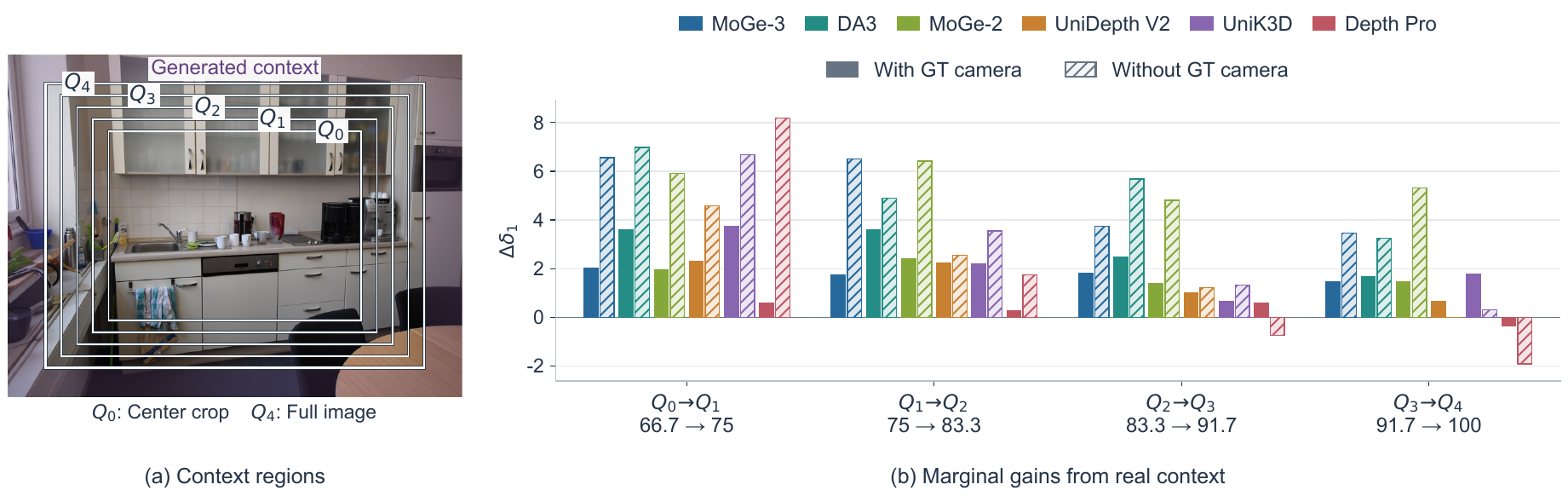}\par
\smallskip
\includegraphics[width=0.98\linewidth]{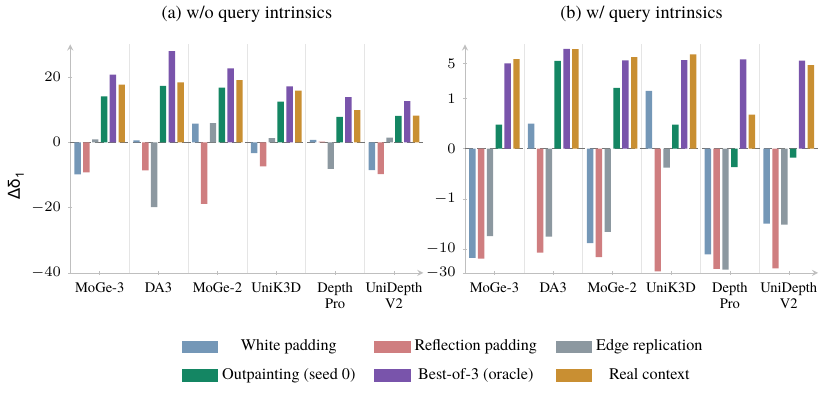}
\caption{Context probes on 3,406 images. \textbf{Top:} $Q_0$--$Q_4$ span 66.7\%, 75\%, 83.3\%, 91.7\%, and 100\% of each original dimension. Adjacent pairs are scored on the smaller query's valid pixels, using real context without selection. Solid/hatched bars denote known/unknown cameras. \textbf{Bottom:} Same-canvas controls, scored within the crop. Best-of-3 is a query-GT oracle. The right axis is symmetric-log, linear within $\pm1$.}
\label{fig:exp_real_context}
\label{fig:ablation_context}
\end{figure*}

{\widowpenalty=10000
The pipeline improves all 12 cropped-image settings (\cref{tab:exp_generated_delta1}, Crop; \suppl's~\cref{sec:supl_dataset_results}). We compare Query-only, fixed-seed outpainting, and mixed-bank selection from three candidates. Outpainting alone improves 10 settings; selection adds gains in all 12. DA3 gains the most, 22.65 percentage points, without query intrinsics. With known intrinsics, selection reverses the losses from a single outpainting on UniDepth V2 and Depth Pro. These gains also show that context helps beyond focal-length estimation.\par}

After diagnostic GT scale-and-shift alignment, Query-only and Outpaint differ by less than 0.7 $\delta_1$ points in every setting (\suppl's~\cref{sec:supl_spatial_icl_view}). Context thus mainly changes metric scale while largely preserving relative geometry.

\refstepcounter{subsubsection}
\begin{tcolorbox}[colback=gray!6, colframe=gray!50!black, boxrule=0.6pt, arc=2.5pt,
left=4pt, right=4pt, top=3pt, bottom=3pt, boxsep=1pt, qaspacing]
\small
\textbf{Q2: Does context still help full images?}\\[1.5pt]
\textbf{A: Yes, with diminishing returns.} Most models improve, but Depth Pro loses accuracy without known intrinsics. Q3 analyzes its sensitivity to FOV changes.
\end{tcolorbox}

The pipeline improves 11 of 12 full-image settings (\cref{tab:exp_generated_delta1}). DA3 without query intrinsics gains 5.61 points, compared with 22.65 on crops. Full images already show much of the scene layout, leaving fewer scale cues for outpainting to add. To control for query region and expansion extent, Q3 checks diminishing returns with real context. UniDepth V2's marginal gain with known intrinsics falls from 2.29 points in the first expansion to 0.68 in the last. Selection improves on a single outpainting in all 12 settings. Depth Pro drops from 62.09 to 49.85 without query intrinsics but improves with them.

\begin{table*}[t]
\centering
\begingroup
\definecolor{expBase}{HTML}{E5E5E5}
\definecolor{expGreenLight}{HTML}{E0F2DF}
\definecolor{expGreenDeep}{HTML}{87C995}
\definecolor{expRedLight}{HTML}{FBE1DD}
\definecolor{expRedDeep}{HTML}{EBA2A2}
\definecolor{expBlue}{HTML}{DDE7F5}
\definecolor{expYellow}{HTML}{FFF4C8}

\begin{minipage}{\textwidth}\centering\footnotesize
\captionsetup{type=table,hypcap=false}
\caption{Reference-guided selection on 2,635 non-DIODE queries ($\delta_1\uparrow$), with camera and canvas protocols as in \cref{tab:exp_generated_delta1}. Q: Query-only; O: Outpaint (seed 0); M/C/D: Select with mixed/cross-dataset/fixed-DIODE banks ($N=3$). Colors follow \cref{tab:exp_generated_delta1}; bold marks the best per model, input, and camera setting.}
\label{tab:exp_banks_combined}
\label{tab:reference_banks}
\setlength{\tabcolsep}{0pt}\renewcommand{\arraystretch}{1.75}
\begin{tabularx}{\textwidth}{@{}>{\raggedright\arraybackslash}p{61pt}@{\hspace{5pt}}*{5}{>{\centering\arraybackslash}X}@{\hspace{5pt}}*{5}{>{\centering\arraybackslash}X}@{\hspace{9pt}}*{5}{>{\centering\arraybackslash}X}@{\hspace{5pt}}*{5}{>{\centering\arraybackslash}X}@{}}\toprule
 & \multicolumn{10}{c}{\textbf{Without GT camera}} & \multicolumn{10}{c}{\textbf{With GT camera}} \\
\cmidrule(lr){2-11}\cmidrule(lr){12-21}
 & \multicolumn{5}{c}{Crop} & \multicolumn{5}{c}{Full image} & \multicolumn{5}{c}{Crop} & \multicolumn{5}{c}{Full image} \\
\cmidrule(lr){2-6}\cmidrule(lr){7-11}\cmidrule(lr){12-16}\cmidrule(lr){17-21}
Model & Q & O & M & C & D & Q & O & M & C & D & Q & O & M & C & D & Q & O & M & C & D \\\midrule
MoGe-3 & \cellcolor{expBase}63.21 & \cellcolor{expGreenDeep!81!expGreenLight}79.73 & \cellcolor{expGreenDeep!87!expGreenLight}\textbf{82.23} & \cellcolor{expGreenDeep!83!expGreenLight}80.27 & \cellcolor{expGreenDeep!83!expGreenLight}80.59 & \cellcolor{expBase}81.71 & \cellcolor{expGreenDeep!45!expGreenLight}86.84 & \cellcolor{expGreenDeep!49!expGreenLight}\textbf{87.74} & \cellcolor{expGreenDeep!46!expGreenLight}87.05 & \cellcolor{expGreenDeep!47!expGreenLight}87.16 & \cellcolor{expBase}80.84 & \cellcolor{expBlue}81.46 & \cellcolor{expGreenDeep!36!expGreenLight}\textbf{84.16} & \cellcolor{expGreenDeep!30!expGreenLight}83.10 & \cellcolor{expGreenDeep!34!expGreenLight}83.80 & \cellcolor{expBase}86.78 & \cellcolor{expBlue}87.36 & \cellcolor{expBlue}\textbf{88.42} & \cellcolor{expBlue}87.87 & \cellcolor{expBlue}88.23 \\
DA3 & \cellcolor{expBase}54.59 & \cellcolor{expGreenDeep!80!expGreenLight}70.53 & \cellcolor{expGreenDeep!94!expGreenLight}\textbf{76.70} & \cellcolor{expGreenDeep!84!expGreenLight}72.38 & \cellcolor{expGreenDeep!83!expGreenLight}71.72 & \cellcolor{expBase}75.72 & \cellcolor{expGreenDeep!34!expGreenLight}78.59 & \cellcolor{expGreenDeep!50!expGreenLight}\textbf{81.86} & \cellcolor{expGreenDeep!30!expGreenLight}77.92 & \cellcolor{expGreenDeep!34!expGreenLight}78.57 & \cellcolor{expBase}76.40 & \cellcolor{expGreenDeep!48!expGreenLight}82.16 & \cellcolor{expGreenDeep!57!expGreenLight}\textbf{84.47} & \cellcolor{expGreenDeep!46!expGreenLight}81.61 & \cellcolor{expGreenDeep!47!expGreenLight}81.91 & \cellcolor{expBase}86.39 & \cellcolor{expBlue}87.94 & \cellcolor{expGreenDeep!37!expGreenLight}\textbf{89.75} & \cellcolor{expBlue}87.88 & \cellcolor{expBlue}87.86 \\
MoGe-2 & \cellcolor{expBase}62.63 & \cellcolor{expGreenDeep!85!expGreenLight}80.77 & \cellcolor{expGreenDeep!88!expGreenLight}\textbf{82.04} & \cellcolor{expGreenDeep!84!expGreenLight}80.38 & \cellcolor{expGreenDeep!85!expGreenLight}80.81 & \cellcolor{expBase}81.24 & \cellcolor{expGreenDeep!44!expGreenLight}86.16 & \cellcolor{expGreenDeep!47!expGreenLight}\textbf{86.87} & \cellcolor{expGreenDeep!44!expGreenLight}86.17 & \cellcolor{expGreenDeep!46!expGreenLight}86.44 & \cellcolor{expBase}83.56 & \cellcolor{expBlue}85.51 & \cellcolor{expGreenDeep!33!expGreenLight}\textbf{86.31} & \cellcolor{expBlue}85.06 & \cellcolor{expGreenDeep!28!expGreenLight}85.56 & \cellcolor{expBase}88.80 & \cellcolor{expBlue}89.28 & \cellcolor{expBlue}\textbf{89.67} & \cellcolor{expBlue}89.06 & \cellcolor{expBlue}89.57 \\
UniDepth V2 & \cellcolor{expBase}69.04 & \cellcolor{expGreenDeep!54!expGreenLight}76.24 & \cellcolor{expGreenDeep!62!expGreenLight}\textbf{78.69} & \cellcolor{expGreenDeep!53!expGreenLight}75.95 & \cellcolor{expGreenDeep!52!expGreenLight}75.92 & \cellcolor{expBase}74.60 & \cellcolor{expYellow}74.27 & \cellcolor{expBlue}\textbf{75.55} & \cellcolor{expYellow}74.22 & \cellcolor{expYellow}73.90 & \cellcolor{expBase}78.55 & \cellcolor{expYellow}77.39 & \cellcolor{expGreenDeep!32!expGreenLight}\textbf{81.13} & \cellcolor{expRedDeep!33!expRedLight}75.89 & \cellcolor{expRedDeep!31!expRedLight}76.15 & \cellcolor{expBase}80.32 & \cellcolor{expYellow}80.23 & \cellcolor{expGreenDeep!36!expGreenLight}\textbf{83.47} & \cellcolor{expYellow}80.24 & \cellcolor{expYellow}79.66 \\
UniK3D & \cellcolor{expBase}66.56 & \cellcolor{expGreenDeep!69!expGreenLight}78.34 & \cellcolor{expGreenDeep!74!expGreenLight}\textbf{80.08} & \cellcolor{expGreenDeep!66!expGreenLight}77.44 & \cellcolor{expGreenDeep!67!expGreenLight}77.77 & \cellcolor{expBase}\textbf{83.18} & \cellcolor{expYellow}82.43 & \cellcolor{expYellow}83.00 & \cellcolor{expYellow}82.84 & \cellcolor{expYellow}82.63 & \cellcolor{expBase}80.16 & \cellcolor{expYellow}79.64 & \cellcolor{expBlue}\textbf{82.01} & \cellcolor{expRedDeep!32!expRedLight}77.57 & \cellcolor{expRedDeep!29!expRedLight}78.06 & \cellcolor{expBase}84.75 & \cellcolor{expYellow}83.96 & \cellcolor{expBlue}\textbf{86.32} & \cellcolor{expBlue}85.18 & \cellcolor{expBlue}85.11 \\
Depth Pro$^{\dagger}$ & \cellcolor{expBase}63.20 & \cellcolor{expYellow}62.80 & \cellcolor{expGreenDeep!30!expGreenLight}\textbf{65.50} & \cellcolor{expYellow}61.72 & \cellcolor{expYellow}61.96 & \cellcolor{expBase}\textbf{69.08} & \cellcolor{expRedDeep!85!expRedLight}50.92 & \cellcolor{expRedDeep!83!expRedLight}52.04 & \cellcolor{expRedDeep!85!expRedLight}50.88 & \cellcolor{expRedDeep!85!expRedLight}50.90 & \cellcolor{expBase}76.38 & \cellcolor{expYellow}74.69 & \cellcolor{expBlue}77.46 & \cellcolor{expBlue}78.26 & \cellcolor{expBlue}\textbf{78.27} & \cellcolor{expBase}74.79 & \cellcolor{expYellow}73.28 & \cellcolor{expBlue}75.62 & \cellcolor{expBlue}76.23 & \cellcolor{expBlue}\textbf{76.41} \\
\bottomrule\end{tabularx}\end{minipage}
\endgroup

\end{table*}
\flushbottom

\refstepcounter{subsubsection}
\label{sec:exp_probe}
\begin{samepage}
\begin{tcolorbox}[colback=gray!6, colframe=gray!50!black, boxrule=0.6pt, arc=2.5pt,
left=4pt, right=4pt, top=3pt, bottom=3pt, boxsep=1pt, qaspacing]
\small
\textbf{Q3: Do all models use richer context well?}\\[1.5pt]
\textbf{A: No.} Some models stop improving as the view widens, and others lose accuracy. Sensitivity to FOV changes can offset the benefit of extra scene cues.
\end{tcolorbox}

{\widowpenalty=10000
We restore real image borders in four steps and compare adjacent pairs on the smaller query's valid pixels (\cref{fig:exp_real_context}, top), without generation or selection.\par}
\end{samepage}

{\clubpenalty=10000\widowpenalty=10000
With known intrinsics, MoGe-2 and MoGe-3 still gain about 1.4--1.8 points in the last two expansions, while some other models approach saturation. Without them, MoGe and DA3 keep positive gains, but Depth Pro loses accuracy in the last two expansions. UniDepth V2's final gain also drops from 0.68 points to almost zero. These differences distinguish diminishing returns from FOV sensitivity.

Depth Pro's separate focal estimator sets metric scale~\cite{bochkovskii2025depthpro}. FOV expansion changes image composition and can disturb focal estimation. The resulting scale error may outweigh the benefit of added scene cues. Losses with real context rule out generation quality as the sole cause.\par}

\begin{figure*}[p]
    \centering
    \includegraphics[width=\textwidth,height=0.91\textheight,keepaspectratio]{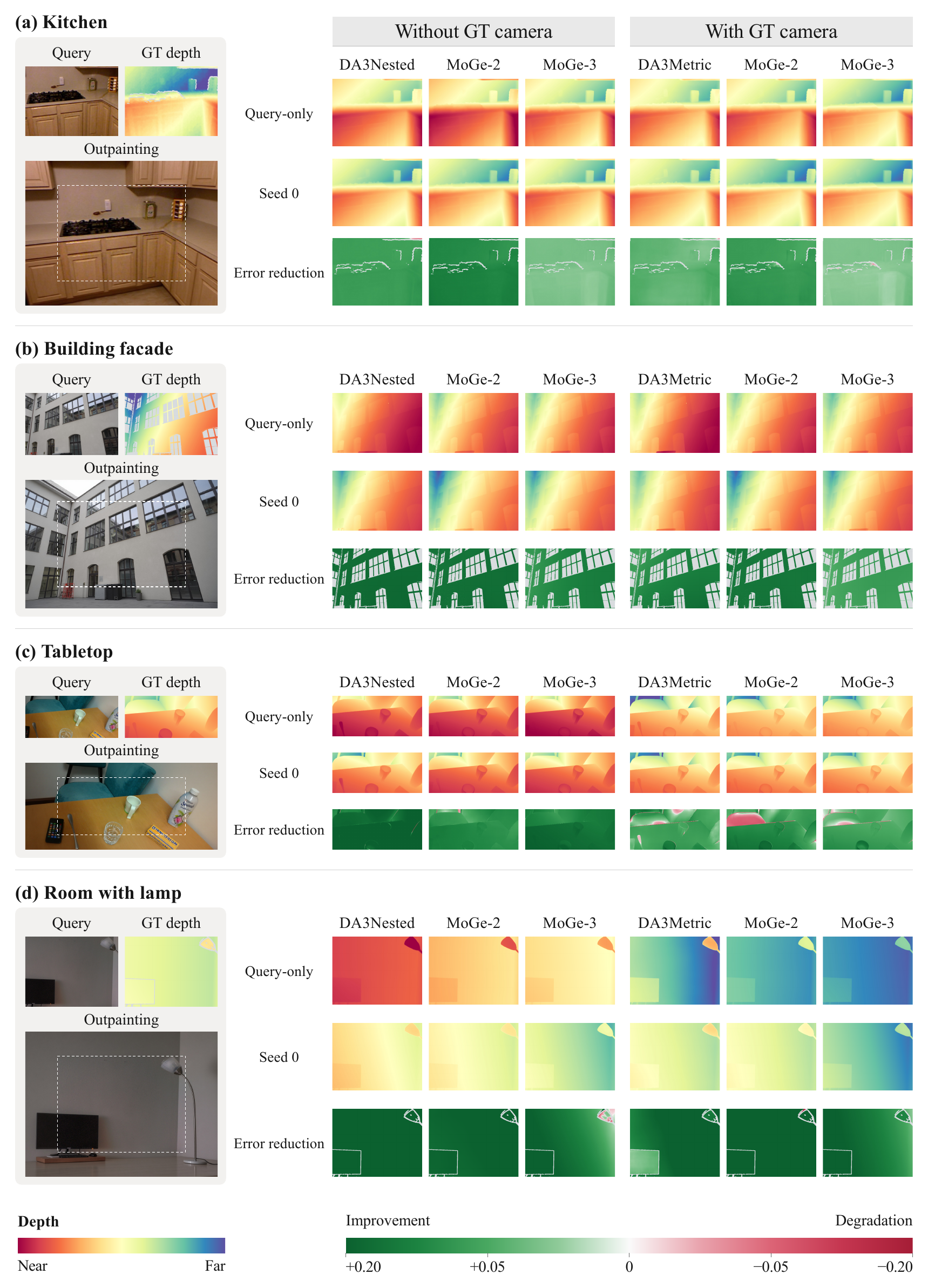}
    \caption{Query-only versus a single outpainting in four scenes: a kitchen, a building facade, a tabletop, and a room with a lamp. We show DA3, MoGe-2, and MoGe-3 with and without GT cameras. White dashed boxes mark the query region. Green/pink denotes a decrease/increase in per-pixel absolute relative error for seed 0 relative to Query-only; gray marks invalid GT. Error changes use a square-root color scale clipped at $\pm0.20$.}
    \label{fig:qualitative}
\end{figure*}

\begin{samepage}
\textbf{Qualitative results.}
Outpainting reduces errors on surfaces such as cabinets, facades, and tabletops (\cref{fig:qualitative}; \suppl's~\cref{sec:supl_qualitative}). Gains with known intrinsics show that context helps beyond camera estimation.\par
\end{samepage}

\subsection{Ablation Studies}
\label{sec:expr:ablation}
\begin{tcolorbox}[colback=gray!6, colframe=gray!50!black, boxrule=0.6pt, arc=2.5pt,
left=4pt, right=4pt, top=3pt, bottom=3pt, boxsep=1pt, qaspacing]
\small
\textbf{Q4: Does reference guidance help?}\\[1.5pt]
\textbf{A: Yes, with relevant references.} A mixed bank with in-domain examples improves on a single outpainting in every setting. Cross-domain banks give less consistent gains.
\end{tcolorbox}

In-domain references give more consistent gains (\cref{tab:exp_banks_combined}; \suppl's~\cref{sec:supl_selector_bank_gains,sec:supl_bank_absrel}). We fix the three candidates and compare banks on 2,635 non-DIODE queries. The mixed bank includes in-domain images; the cross-dataset bank excludes the query dataset; the fixed-DIODE bank always uses DIODE. Retrieval excludes the query and its scene or capture group. The mixed bank beats a single outpainting in all 24 settings and Query-only in 22. Cross-domain banks improve on outpainting in only about half, consistent with ICL's dependence on relevant examples~\cite{zhang2023what}.

{\clubpenalty=10000\widowpenalty=10000
With a fixed candidate pool, camera matching improves both metrics over random selection for all six models. Direction filtering further lowers AbsRel for every model, as do actual error signs compared with shuffled ones (\suppl's~\cref{sec:supl_selector_components}).\par}

\refstepcounter{subsubsection}
\label{sec:exp_context_content}
\label{sec:supl_context_content}
\begin{tcolorbox}[colback=gray!6, colframe=gray!50!black, boxrule=0.6pt, arc=2.5pt,
left=4pt, right=4pt, top=3pt, bottom=3pt, boxsep=1pt, qaspacing]
\small
\textbf{Q5: Does scene content matter beyond canvas size?}\\[1.5pt]
\textbf{A: Yes.} Outpainting beats padding on the same canvas in 11 of 12 settings. Selecting the best of three candidates with query GT reveals further gains, leaving room for better selection.
\end{tcolorbox}

Outpainting beats white padding, reflection, and edge replication in 11 of 12 same-canvas settings (\cref{fig:ablation_context}, bottom; \suppl's~\cref{sec:supl_context_absrel}). The best-of-three oracle adds up to 10.62 $\delta_1$ points over a single outpainting, improving every model and sometimes matching or exceeding real context. Selection uses references; the oracle requires query GT.

\section{Conclusion}
\label{sec:conclusion}

We introduced \modelname, which improves metric depth through generated context and reference-guided selection with fixed query pixels and model weights. Experiments show that gains extend from inputs with limited context to those with richer context, although their magnitude and consistency vary across models. Gains depend on context use and FOV robustness. Better generative models could provide more useful surroundings, while stronger video models could extend outpainting to earlier or later moments, expanding context in time as well as space.

\textbf{Future work.} Reference objects of known dimensions could anchor scale, and training with expanded contexts could improve FOV robustness. Context expansion could guide active reconstruction and room-scale trajectory planning for better metric depth. We hope this work encourages broader study of ICL for visual perception.

\begin{samepage}
\textbf{Limitations.} Outpainting may add misleading scale cues, and FOV changes can reduce accuracy for sensitive models (\cref{sec:supl_outpainting_extent,sec:supl_full_image,sec:supl_failure_cases}). Context extent and reference choice need validation for each model. Adaptive expansion and more reliable context selection remain future work.\par
\end{samepage}

\section*{Acknowledgments}
We thank Sida Peng for his valuable suggestions about reference-based guidance, and the members of \textit{Endless AI Lab} for their valuable feedback throughout this project. This work was supported by the National Natural Science Foundation of China
(No.~62602521),
the Research Center for Industries of the Future (RCIF) at Westlake University,
and the Westlake Education Foundation.
\par

\section*{LLM Usage Statement}
We used OpenAI Codex to assist with translation, drafting and polishing manuscript text, preparation of figures
and tables, and LaTeX typesetting.
In our experiments, we used FLUX.1-Fill-dev with pretrained OneReward weights
to generate outpainted context candidates. After generation, we pasted the
original image pixels back into the input region to preserve the query content.
The Method section and supplementary material give the generation settings.

The authors choose which suggestions to adopt, make all scientific
judgments, and take responsibility for the manuscript,
\mbox{experimental results, and conclusions.}\par

{\small
\bibliographystyle{ieeenat_fullname}
\bibliography{references}
\balance
\clearpage
\nobalance
}

\clearpage
\renewcommand{\dblfloatpagefraction}{0.94}
\captionsetup{skip=5pt}
\newenvironment{suppdisplay}
  {\noindent\begin{minipage}{\textwidth}%
   \renewenvironment{table*}[1][]{\captionsetup{type=table}}{\par}%
   \renewenvironment{figure*}[1][]{\captionsetup{type=figure}}{\par}}
  {\end{minipage}\par}
\maketitlesupplementary
\appendix
\setcounter{figure}{0}
\setcounter{table}{0}
\setcounter{equation}{0}
\renewcommand{\thefigure}{S\arabic{figure}}
\renewcommand{\thetable}{S\arabic{table}}
\renewcommand{\theequation}{S\arabic{equation}}
\renewcommand{\theHfigure}{supp.\arabic{figure}}
\renewcommand{\theHtable}{supp.\arabic{table}}
\renewcommand{\theHequation}{supp.\arabic{equation}}

\etocdepthtag.toc{supplementary}
\begingroup
\small
\hypersetup{linktoc=all}
\renewcommand{\numberline}[1]{\makebox[1.8em][l]{#1}}
\etocsettagdepth{main}{none}
\etocsettagdepth{supplementary}{section}
\etocsettocstyle{\noindent\textbf{Contents}\par\smallskip}{\medskip}
\tableofcontents
\endgroup

\section{Latent-Concept View of Spatial ICL}
\label{sec:supl_spatial_icl_view}

In language models, in-context learning (ICL) predicts query outputs from prompt demonstrations without parameter updates~\citep{brown2020language}. Spatially, the input image is the query, outpainted surroundings serve as demonstrations, and the predicted depth map is the output.

\citet{xie2022explanation} explain ICL as implicit Bayesian inference over latent concepts: the demonstrations in a prompt are assumed to share one latent concept with the query, and the model predicts by averaging outputs over concepts weighted by their posterior probabilities. In our setting, the latent concept $\concept\in\conceptspace$ is the global scale of the query scene. A single view fixes viewing directions but not metric distances along them, so scale information relies on learned priors. The surrounding context adds visual evidence of environment scale. Meanwhile, the query pixels constrain the relative geometry within the ROI, so context primarily shifts the scale of the prediction rather than its relative structure.

\begin{figure*}[!t]
    \centering
    \includegraphics[width=0.94\linewidth]{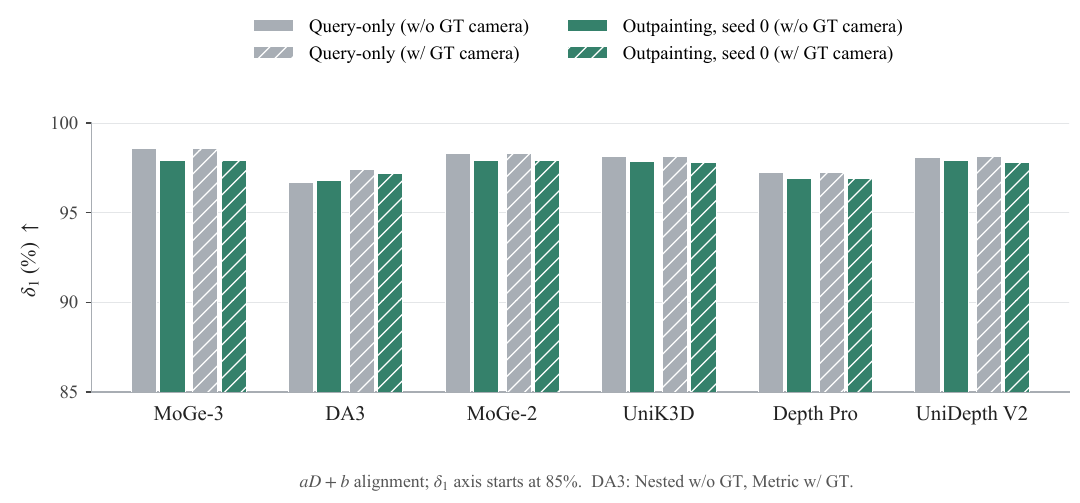}
    \caption{\textbf{Relative-depth accuracy with and without generated context.}
    We compare Query-only and outpainting (seed 0) after per-image
    scale-and-shift alignment to ground truth under both camera settings.
    Detailed numerical results are provided in \cref{tab:supl_relative_depth}.}
    \label{fig:affine_relative_depth}
\end{figure*}

To examine context's effect on relative structure, we compare query-only and outpainted predictions after per-image scale-and-shift alignment to ground truth. As shown in \cref{fig:affine_relative_depth,tab:supl_relative_depth}, $\delta_1$ changes by under 0.7 percentage points across all models and camera settings, confirming preserved relative depth within the query ROI.

\begin{table*}[tp]
    \centering
    \caption{\textbf{Relative-depth accuracy after scale-and-shift alignment.}
    We report $\delta_1$ (\%) for the six models in the main comparison.
    Outpaint uses the fixed seed-0 candidate.}
    \label{tab:supl_relative_depth}
    \small
    \setlength{\tabcolsep}{9pt}
    \renewcommand{\arraystretch}{1.15}
    \begin{tabular}{@{}lrrrr@{}}
        \toprule
        & \multicolumn{2}{c}{w/o query intrinsics}
        & \multicolumn{2}{c}{w/ query intrinsics} \\
        \cmidrule(lr){2-3}\cmidrule(l){4-5}
        Model & Query-only & Outpaint & Query-only & Outpaint \\
        \midrule
        MoGe-3 (ViT-G) & 98.594 & 97.927 & 98.595 & 97.927 \\
        Depth Anything 3 & 96.674 & 96.808 & 97.399 & 97.191 \\
        MoGe-2 & 98.309 & 97.931 & 98.309 & 97.931 \\
        UniK3D (ViT-L) & 98.125 & 97.867 & 98.155 & 97.789 \\
        Depth Pro & 97.268 & 96.917 & 97.267 & 96.916 \\
        UniDepth V2 & 98.095 & 97.910 & 98.125 & 97.787 \\
        \bottomrule
    \end{tabular}%
\end{table*}

Formally, let $\prior(\concept\mid\queryimage)$ denote the scale prior from query pixels, and let $\likelihood(\outpaintedcontext\mid\queryimage,\concept)$ score compatibility between context $\outpaintedcontext$ and scene scale $\concept$. Bayes' rule updates this belief:
\begin{equation}
    \prior(\concept\mid\queryimage,\outpaintedcontext)
    \;=\;
    \frac{\likelihood(\outpaintedcontext\mid\queryimage,\concept)\,\prior(\concept\mid\queryimage)}
         {\int_{\conceptspace}\likelihood(\outpaintedcontext\mid\queryimage,\concept')\,\prior(\concept'\mid\queryimage)\,\mathrm{d}\concept'}.
    \label{eq:scene_posterior}
\end{equation}
Each candidate $\outpaintedimage{\candidateindex}$ provides one context: setting $\outpaintedcontext=\outpaintedimage{\candidateindex}$ in \cref{eq:scene_posterior} yields posterior $\prior(\concept\mid\queryimage,\outpaintedimage{\candidateindex})$. The scale estimate is a posterior average over $\conceptspace$, so distinct candidates yield different depth predictions for the same query pixels \mbox{under frozen weights.}

However, generated context may favor an incorrect scene scale, so spatial context alone is not universally beneficial. We therefore generate multiple candidate contexts and select among them using an independent reference with known depth and camera intrinsics (\cref{sec:context_selection}).

\section{Implementation Details}
\label{sec:supl_impl}

\label{sec:supl_impl_model}
\paragraph{Inputs and evaluation regions.}
Queries are either full images or center crops spanning approximately two-thirds of the original width and height. After outpainting, we restore the original query pixels and map depth predictions to the query's GT grid. All methods are evaluated on the same valid pixels. For the real-context probe, we construct five nested inputs by restoring the removed periphery in four equal steps, without resizing (\cref{fig:exp_real_context}a). For each adjacent pair, we crop the larger input's prediction to the smaller query before evaluation.
For cropped queries, only the cropped RGB image is provided to the outpainting model;
the original surrounding pixels are not used as generation inputs.
The ROI remains fixed across depth models and context variants.

\phantomsection\label{par:reference_banks}
\paragraph{Outpainting extent and reference bank.}
In the main comparisons (\cref{tab:exp_generated_delta1,tab:exp_banks_combined})
and their supplementary counterparts, all six models use $25\%$ outpainting
per side for cropped queries and $10\%$ for full images
(\cref{tab:supl_full_image}), with or without query intrinsics.
The default mixed bank contains annotated
examples from all six datasets.

\paragraph{OneReward outpainting settings.}
We generate spatial context using FLUX.1-Fill-dev with pretrained
OneReward weights~\citep{gong2025onereward}.
Inference uses bfloat16 precision and 50 denoising steps, with
guidance scale set to 1.0 and true cfg set to 4.0.
VAE tiling and slicing are enabled.
All inputs use the positive prompt ``high-definition, perfect composition''
and the negative prompt ``nsfw''.
We derive each seed from the image identifier and candidate index.
The same outpaintings are reused across depth models and both camera settings.

The input ROI is centered in the outpainting canvas.
The added regions are initialized to white, and the generation mask is set
to 0 inside the ROI and 255 outside it.
After generation, we copy the pre-outpainting ROI pixels back to their
corresponding locations and verify pixelwise equality, ensuring that
outpainting changes only the \mbox{context outside the ROI.}

\paragraph{Pretrained depth models.}
We use the official implementations and pretrained weights of six depth
models through their native inference interfaces, keeping their network
architectures and parameters fixed.
For Depth Anything 3~\citep{lin2026depthanything3}, we use DA3Nested-Giant-Large-1.1 when input intrinsics
are unknown and DA3Metric-Large when they are known.
The remaining models use the same weights in both settings:
MoGe-2 (ViT-L), MoGe-3 (ViT-G), UniDepth V2 (ViT-L/14), UniK3D (ViT-L),
and the official pretrained Depth Pro model~\citep{wang2025moge2,kong2026moge3,piccinelli2025unidepthv2,piccinelli2025unik3d,bochkovskii2025depthpro}.

With known query intrinsics, we adjust the ground-truth calibration for
cropping, canvas offsets, and each model's internal resizing.
When intrinsics are unknown, UniK3D and UniDepth~V2 estimate camera rays
from the unexpanded query in the main comparisons. They map these rays
to each candidate canvas for depth prediction. For candidate selection,
we match each candidate's own estimated intrinsics to the reference camera.

\newpage
\paragraph{Selector implementation details.}
Reference retrieval uses a frozen SigLIP~2 SO400M image
encoder~\citep{tschannen2025siglip2}, with a patch size of 16 and an input
resolution of $384\times384$.
Images undergo the encoder's standard preprocessing, followed by attention
pooling to obtain 1152-dimensional descriptors.
We retrieve by cosine similarity after L2 normalization.

\onecolumn
\section{Additional Experimental Results}
\label{sec:supl_detailed_results}

\subsection{Selection versus Direct Rescaling}
\label{sec:supl_reference_strategy}

\begin{tcolorbox}[colback=gray!6, colframe=gray!50!black, boxrule=0.6pt, arc=2.5pt,
left=9pt, right=9pt, top=8pt, bottom=8pt, qaspacing]
\small
\textbf{Q6 --- Rescale depth or select a candidate?}\\[3.5pt]
\textbf{A: Guided selection.} Direct rescaling depends on the magnitude of the reference error and can reduce accuracy when the bank and query come from different domains. Guided selection uses the sign of the reference error and improves on the query-only baseline in most settings, with small losses in the remaining cases.
\end{tcolorbox}

\Cref{tab:ablation} compares three strategies on the same 2,635 non-DIODE queries. Both direct rescaling strategies multiply a depth prediction by $e^{-e_y}$, where $e_y$ is the reference error. One rescales depth predicted from the query image alone. The other rescales depth predicted after outpainting the query image with seed~0. Guided selection uses the sign of $e_y$ to choose a candidate and retains its predicted depth values. If no candidate qualifies, we use the anchor prediction when query intrinsics are unknown and the prediction from the query image alone when they are known. Within each bank, all three strategies share the retrieved references and error estimates.

Guided selection yields higher $\delta_1$ than directly rescaling the depth predicted after outpainting with seed~0 in 10 of 12 mixed-bank settings and all 24 cross-domain settings. These results suggest that selecting candidates by the sign of the reference error is more stable under domain shift than rescaling depth using its magnitude.

\medskip
\begin{suppdisplay}
\begingroup
\definecolor{bankBase}{HTML}{E2E2E2}
\definecolor{bankNear}{HTML}{F1F2D2}
\definecolor{bankGreenLight}{HTML}{D9EED8}
\definecolor{bankGreenDeep}{HTML}{86C995}
\definecolor{bankRedLight}{HTML}{F3D8D6}
\definecolor{bankRedDeep}{HTML}{D16A78}
\begin{table*}[!t]
\centering
\caption{Guided selection and direct rescaling on the same 2,635 non-DIODE queries ($\delta_1\uparrow$).
Select uses reference-guided selection.
Scale Q and Scale S0 directly rescale the Query-only and seed-0 outpainted predictions, respectively.
Gray denotes Query-only. Green and red indicate gains and losses against Query-only, with pale blue and yellow marking changes within $|\Delta\delta_1|<1$.
\textbf{Bold} and \underline{underlined} values mark the best and second-best strategies within each bank. }
\label{tab:ablation}
\small
\setlength{\tabcolsep}{4pt}
\renewcommand{\arraystretch}{1.48}
\begin{tabularx}{\linewidth}{@{}l*{10}{>{\centering\arraybackslash}X}@{}}
\toprule
 & & \multicolumn{3}{c}{Mixed} & \multicolumn{3}{c}{Cross-dataset} & \multicolumn{3}{c}{Fixed DIODE} \\
\cmidrule(lr){3-5}\cmidrule(lr){6-8}\cmidrule(l){9-11}
Model & Query-only & Select & Scale Q & Scale S0 & Select & Scale Q & Scale S0 & Select & Scale Q & Scale S0 \\
\midrule
\multicolumn{11}{@{}l}{\textit{Without query intrinsics}} \\
MoGe-3 (ViT-G) & \cellcolor{bankBase}63.21 & \cellcolor{bankGreenDeep!69!bankGreenLight}\textbf{82.23} & \cellcolor{bankRedDeep!20!bankRedLight}61.53 & \cellcolor{bankGreenDeep!67!bankGreenLight}\underline{76.47} & \cellcolor{bankGreenDeep!65!bankGreenLight}\textbf{80.27} & \cellcolor{bankRedDeep!66!bankRedLight}46.03 & \cellcolor{bankRedDeep!35!bankRedLight}\underline{61.22} & \cellcolor{bankGreenDeep!66!bankGreenLight}\textbf{80.59} & \cellcolor{bankRedDeep!69!bankRedLight}44.19 & \cellcolor{bankRedDeep!31!bankRedLight}\underline{62.03} \\
Depth Anything 3 & \cellcolor{bankBase}54.59 & \cellcolor{bankGreenDeep!74!bankGreenLight}\textbf{76.70} & \cellcolor{bankRedDeep!34!bankRedLight}49.94 & \cellcolor{bankGreenDeep!75!bankGreenLight}\underline{72.20} & \cellcolor{bankGreenDeep!67!bankGreenLight}\textbf{72.38} & \cellcolor{bankRedDeep!53!bankRedLight}43.44 & \cellcolor{bankGreenDeep!59!bankGreenLight}\underline{64.09} & \cellcolor{bankGreenDeep!65!bankGreenLight}\textbf{71.72} & \cellcolor{bankRedDeep!65!bankRedLight}37.88 & \cellcolor{bankRedDeep!40!bankRedLight}\underline{51.53} \\
MoGe-2 & \cellcolor{bankBase}62.63 & \cellcolor{bankGreenDeep!70!bankGreenLight}\textbf{82.04} & \cellcolor[HTML]{DDE7F5}63.47 & \cellcolor{bankGreenDeep!70!bankGreenLight}\underline{77.08} & \cellcolor{bankGreenDeep!67!bankGreenLight}\textbf{80.38} & \cellcolor{bankRedDeep!59!bankRedLight}48.70 & \cellcolor{bankRedDeep!42!bankRedLight}\underline{59.04} & \cellcolor{bankGreenDeep!67!bankGreenLight}\textbf{80.81} & \cellcolor{bankRedDeep!65!bankRedLight}45.63 & \cellcolor{bankRedDeep!32!bankRedLight}\underline{61.23} \\
UniK3D (ViT-L) & \cellcolor{bankBase}66.56 & \cellcolor{bankGreenDeep!68!bankGreenLight}\underline{80.08} & \cellcolor{bankGreenDeep!69!bankGreenLight}\textbf{80.66} & \cellcolor{bankGreenDeep!67!bankGreenLight}79.82 & \cellcolor{bankGreenDeep!62!bankGreenLight}\textbf{77.44} & \cellcolor{bankRedDeep!74!bankRedLight}49.73 & \cellcolor{bankRedDeep!58!bankRedLight}\underline{57.73} & \cellcolor{bankGreenDeep!63!bankGreenLight}\textbf{77.77} & \cellcolor{bankRedDeep!82!bankRedLight}44.90 & \cellcolor{bankRedDeep!79!bankRedLight}\underline{46.78} \\
Depth Pro & \cellcolor{bankBase}63.20 & \cellcolor{bankGreenDeep!37!bankGreenLight}\textbf{65.50} & \cellcolor{bankRedDeep!39!bankRedLight}57.19 & \cellcolor{bankNear}\underline{62.81} & \cellcolor{bankRedDeep!32!bankRedLight}\textbf{61.72} & \cellcolor{bankRedDeep!85!bankRedLight}34.08 & \cellcolor{bankRedDeep!84!bankRedLight}\underline{39.83} & \cellcolor{bankRedDeep!31!bankRedLight}\textbf{61.96} & \cellcolor{bankRedDeep!66!bankRedLight}45.77 & \cellcolor{bankRedDeep!70!bankRedLight}\underline{48.50} \\
UniDepth V2 & \cellcolor{bankBase}69.04 & \cellcolor{bankGreenDeep!60!bankGreenLight}\underline{78.69} & \cellcolor{bankGreenDeep!47!bankGreenLight}77.70 & \cellcolor{bankGreenDeep!61!bankGreenLight}\textbf{79.26} & \cellcolor{bankGreenDeep!53!bankGreenLight}\textbf{75.95} & \cellcolor{bankRedDeep!69!bankRedLight}54.89 & \cellcolor{bankRedDeep!58!bankRedLight}\underline{60.04} & \cellcolor{bankGreenDeep!53!bankGreenLight}\textbf{75.92} & \cellcolor{bankRedDeep!79!bankRedLight}44.32 & \cellcolor{bankRedDeep!83!bankRedLight}\underline{46.48} \\
\midrule
\multicolumn{11}{@{}l}{\textit{With query intrinsics}} \\
MoGe-3 (ViT-G) & \cellcolor{bankBase}80.84 & \cellcolor{bankGreenDeep!29!bankGreenLight}\textbf{84.16} & \cellcolor{bankGreenDeep!28!bankGreenLight}\underline{83.92} & \cellcolor{bankGreenDeep!38!bankGreenLight}83.39 & \cellcolor{bankGreenDeep!24!bankGreenLight}\textbf{83.10} & \cellcolor{bankRedDeep!50!bankRedLight}\underline{70.79} & \cellcolor{bankRedDeep!64!bankRedLight}69.10 & \cellcolor{bankGreenDeep!27!bankGreenLight}\textbf{83.80} & \cellcolor{bankRedDeep!48!bankRedLight}\underline{71.44} & \cellcolor{bankRedDeep!62!bankRedLight}70.29 \\
Depth Anything 3 & \cellcolor{bankBase}76.40 & \cellcolor{bankGreenDeep!45!bankGreenLight}\textbf{84.47} & \cellcolor{bankGreenDeep!44!bankGreenLight}\underline{84.09} & \cellcolor{bankGreenDeep!53!bankGreenLight}83.46 & \cellcolor{bankGreenDeep!36!bankGreenLight}\textbf{81.61} & \cellcolor{bankRedDeep!45!bankRedLight}68.31 & \cellcolor{bankRedDeep!54!bankRedLight}\underline{68.85} & \cellcolor{bankGreenDeep!37!bankGreenLight}\textbf{81.91} & \cellcolor{bankRedDeep!63!bankRedLight}60.50 & \cellcolor{bankRedDeep!70!bankRedLight}\underline{61.76} \\
MoGe-2 & \cellcolor{bankBase}83.56 & \cellcolor{bankGreenDeep!26!bankGreenLight}\textbf{86.31} & \cellcolor[HTML]{DDE7F5}\underline{84.26} & \cellcolor[HTML]{DDE7F5}83.73 & \cellcolor{bankGreenDeep!19!bankGreenLight}\textbf{85.06} & \cellcolor{bankRedDeep!68!bankRedLight}\underline{64.84} & \cellcolor{bankRedDeep!81!bankRedLight}62.71 & \cellcolor{bankGreenDeep!22!bankGreenLight}\textbf{85.56} & \cellcolor{bankRedDeep!66!bankRedLight}\underline{65.94} & \cellcolor{bankRedDeep!77!bankRedLight}64.72 \\
UniK3D (ViT-L) & \cellcolor{bankBase}80.16 & \cellcolor{bankGreenDeep!22!bankGreenLight}\underline{82.01} & \cellcolor{bankGreenDeep!38!bankGreenLight}\textbf{85.90} & \cellcolor[HTML]{DDE7F5}81.16 & \cellcolor{bankRedDeep!25!bankRedLight}\textbf{77.57} & \cellcolor{bankRedDeep!66!bankRedLight}\underline{62.69} & \cellcolor{bankRedDeep!77!bankRedLight}61.79 & \cellcolor{bankRedDeep!23!bankRedLight}\textbf{78.06} & \cellcolor{bankRedDeep!84!bankRedLight}51.92 & \cellcolor{bankRedDeep!90!bankRedLight}\underline{53.25} \\
Depth Pro & \cellcolor{bankBase}76.38 & \cellcolor{bankGreenDeep!16!bankGreenLight}\textbf{77.46} & \cellcolor{bankRedDeep!17!bankRedLight}\underline{75.21} & \cellcolor{bankRedDeep!45!bankRedLight}72.07 & \cellcolor{bankGreenDeep!22!bankGreenLight}\textbf{78.26} & \cellcolor{bankRedDeep!88!bankRedLight}\underline{45.23} & \cellcolor{bankRedDeep!98!bankRedLight}42.82 & \cellcolor{bankGreenDeep!22!bankGreenLight}\textbf{78.27} & \cellcolor{bankRedDeep!70!bankRedLight}\underline{56.90} & \cellcolor{bankRedDeep!79!bankRedLight}56.47 \\
UniDepth V2 & \cellcolor{bankBase}78.55 & \cellcolor{bankGreenDeep!38!bankGreenLight}81.13 & \cellcolor{bankGreenDeep!47!bankGreenLight}\textbf{83.42} & \cellcolor{bankGreenDeep!40!bankGreenLight}\underline{81.54} & \cellcolor{bankRedDeep!38!bankRedLight}\textbf{75.89} & \cellcolor{bankRedDeep!75!bankRedLight}\underline{61.32} & \cellcolor{bankRedDeep!79!bankRedLight}58.82 & \cellcolor{bankRedDeep!37!bankRedLight}\textbf{76.15} & \cellcolor{bankRedDeep!95!bankRedLight}47.72 & \cellcolor{bankRedDeep!94!bankRedLight}\underline{48.27} \\
\bottomrule
\end{tabularx}
\end{table*}
\endgroup

\end{suppdisplay}

\clearpage
\subsection{Sensitivity to Outpainting Extent}
\label{sec:supl_outpainting_extent}

\begin{tcolorbox}[colback=gray!6, colframe=gray!50!black, boxrule=0.6pt, arc=2.5pt,
left=9pt, right=9pt, top=6pt, bottom=6pt, qaspacing]
\small
\textbf{Q7 --- Why use $25\%$ outpainting per side for all cropped queries?}\\[2.5pt]
\textbf{A: Most models still benefit at this extent.} Across the tested
extents from $10\%$ to $25\%$ per side, $\delta_1$ exceeds the
unexpanded-crop baseline in most settings.
\end{tcolorbox}

{\small
We evaluate the same 3,406 cropped queries from all six datasets
at $0\%$, $10\%$, $15\%$, $20\%$, and $25\%$ per side
(\cref{tab:supl_extent_comparison}). The $0\%$ condition uses the original
crop. For the intermediate extents, we extract progressively larger
windows from the same seed-0 outpainting. The largest extent uses the
full outpainted canvas with its alignment padding, matching the
single-outpainting setting in \cref{tab:exp_generated_delta1}. We score
all extents on the same valid query pixels and average equally over images.

At $10\%$, $15\%$, $20\%$, and $25\%$ outpainting per side, $\delta_1$
exceeds the unexpanded-crop baseline in 12, 11, 11, and 10 of the
12 model and camera settings, respectively (\cref{tab:supl_extent_comparison}).
At $25\%$, the five models other than Depth Pro improve on both
$\delta_1$ and AbsRel in nine of their ten settings. UniDepth~V2 with
known intrinsics stays close to baseline. Its $\delta_1$ falls by
0.16 percentage points and AbsRel rises by 0.0002.

Without query intrinsics, Depth Pro's $\delta_1$ falls steadily from
$63.39\%$ at $10\%$ outpainting to $57.40\%$ at $25\%$. At $25\%$,
$\delta_1$ is still 1.78 percentage points above baseline, but AbsRel
rises from 0.2527 to 0.3160. In the real-context experiment, the last
two expansions also reduce Depth Pro's $\delta_1$ when intrinsics are
unknown (\cref{fig:exp_real_context}, top). This agrees with the
model's sensitivity to changes in field of view (FOV). Widening the
view further can offset the benefit of additional scene cues.
Under the same camera setting, $\delta_1$ for MoGe-2, MoGe-3, and
Depth Anything~3 rises with each expansion in both experiments.
The differences across models seen with real context also appear with
generated context. ContextDepth can improve absolute depth estimates
by generating surrounding scene content, with gains depending on how
well the model uses the new cues and maintains scale as the FOV changes.
\par}

\medskip
\begin{suppdisplay}
\begingroup
\definecolor{expGreenLight}{HTML}{E0F2DF}
\definecolor{expGreenDeep}{HTML}{87C995}
\definecolor{expRedLight}{HTML}{FBE1DD}
\definecolor{expRedDeep}{HTML}{EBA2A2}
\definecolor{expBlue}{HTML}{DDE7F5}
\definecolor{expYellow}{HTML}{FFF4C8}

\begin{table*}[tp]
\centering
\caption{\textbf{Outpainting-extent sweep across all six datasets.}
We evaluate the same 3,406 queries at each per-side extent, from the unexpanded crop to nominal $25\%$.
Each $\Delta$ compares with Query-only ($0\%$).
Blue and yellow mark gains and drops up to 2 percentage points in $\delta_1$ or 0.01 in AbsRel, before rounding.
Green and red mark larger changes.}
\label{tab:supl_extent_comparison}
\fontsize{9}{10.5}\selectfont
\setlength{\tabcolsep}{3.4pt}
\renewcommand{\arraystretch}{1.02}
\begin{tabular*}{\linewidth}{@{\extracolsep{\fill}}lrrrrrrrrr@{}}
\toprule
Model & $0\%$ & \multicolumn{2}{c}{$10\%$} & \multicolumn{2}{c}{$15\%$}
 & \multicolumn{2}{c}{$20\%$} & \multicolumn{2}{c}{$25\%$} \\
\cmidrule(lr){3-4}\cmidrule(lr){5-6}\cmidrule(lr){7-8}\cmidrule(l){9-10}
 & Query-only & Score & $\Delta$ & Score & $\Delta$ & Score & $\Delta$ & Score & $\Delta$ \\
\midrule
\multicolumn{10}{@{}l}{\textbf{$\delta_1$ (\%) $\uparrow$}\quad\textit{Without query intrinsics}} \\
MoGe-3 (ViT-G) & 62.67 & 72.51 & \cellcolor{expGreenDeep!50!expGreenLight}$+9.84$ & 75.28 & \cellcolor{expGreenDeep!50!expGreenLight}$+12.61$ & 76.39 & \cellcolor{expGreenDeep!50!expGreenLight}$+13.72$ & 76.73 & \cellcolor{expGreenDeep!50!expGreenLight}$+14.06$ \\
Depth Anything 3 & 51.17 & 61.26 & \cellcolor{expGreenDeep!50!expGreenLight}$+10.10$ & 62.76 & \cellcolor{expGreenDeep!50!expGreenLight}$+11.60$ & 65.29 & \cellcolor{expGreenDeep!50!expGreenLight}$+14.12$ & 68.47 & \cellcolor{expGreenDeep!50!expGreenLight}$+17.30$ \\
MoGe-2 & 60.32 & 71.95 & \cellcolor{expGreenDeep!50!expGreenLight}$+11.63$ & 74.89 & \cellcolor{expGreenDeep!50!expGreenLight}$+14.57$ & 76.31 & \cellcolor{expGreenDeep!50!expGreenLight}$+15.99$ & 77.06 & \cellcolor{expGreenDeep!50!expGreenLight}$+16.74$ \\
UniK3D (ViT-L) & 62.80 & 69.85 & \cellcolor{expGreenDeep!50!expGreenLight}$+7.05$ & 72.11 & \cellcolor{expGreenDeep!50!expGreenLight}$+9.31$ & 72.99 & \cellcolor{expGreenDeep!50!expGreenLight}$+10.19$ & 74.68 & \cellcolor{expGreenDeep!50!expGreenLight}$+11.88$ \\
Depth Pro & 55.62 & 63.39 & \cellcolor{expGreenDeep!50!expGreenLight}$+7.77$ & 60.05 & \cellcolor{expGreenDeep!50!expGreenLight}$+4.43$ & 58.15 & \cellcolor{expGreenDeep!50!expGreenLight}$+2.53$ & 57.40 & \cellcolor{expBlue}$+1.78$ \\
UniDepth V2 & 62.06 & 67.41 & \cellcolor{expGreenDeep!50!expGreenLight}$+5.35$ & 68.96 & \cellcolor{expGreenDeep!50!expGreenLight}$+6.90$ & 68.88 & \cellcolor{expGreenDeep!50!expGreenLight}$+6.82$ & 69.91 & \cellcolor{expGreenDeep!50!expGreenLight}$+7.85$ \\
\midrule
\multicolumn{10}{@{}l}{\textbf{$\delta_1$ (\%) $\uparrow$}\quad\textit{With query intrinsics}} \\
MoGe-3 (ViT-G) & 78.36 & 78.69 & \cellcolor{expBlue}$+0.33$ & 78.88 & \cellcolor{expBlue}$+0.51$ & 78.99 & \cellcolor{expBlue}$+0.63$ & 78.84 & \cellcolor{expBlue}$+0.48$ \\
Depth Anything 3 & 73.99 & 77.91 & \cellcolor{expGreenDeep!50!expGreenLight}$+3.92$ & 79.24 & \cellcolor{expGreenDeep!50!expGreenLight}$+5.25$ & 79.52 & \cellcolor{expGreenDeep!50!expGreenLight}$+5.54$ & 79.64 & \cellcolor{expGreenDeep!50!expGreenLight}$+5.66$ \\
MoGe-2 & 80.39 & 81.22 & \cellcolor{expBlue}$+0.82$ & 81.70 & \cellcolor{expBlue}$+1.30$ & 82.22 & \cellcolor{expBlue}$+1.82$ & 82.02 & \cellcolor{expBlue}$+1.62$ \\
UniK3D (ViT-L) & 76.26 & 77.12 & \cellcolor{expBlue}$+0.86$ & 77.62 & \cellcolor{expBlue}$+1.36$ & 76.98 & \cellcolor{expBlue}$+0.72$ & 76.74 & \cellcolor{expBlue}$+0.48$ \\
Depth Pro & 68.12 & 68.57 & \cellcolor{expBlue}$+0.45$ & 67.78 & \cellcolor{expYellow}$-0.34$ & 67.18 & \cellcolor{expYellow}$-0.93$ & 67.75 & \cellcolor{expYellow}$-0.37$ \\
UniDepth V2 & 73.01 & 74.17 & \cellcolor{expBlue}$+1.16$ & 73.90 & \cellcolor{expBlue}$+0.89$ & 73.60 & \cellcolor{expBlue}$+0.59$ & 72.85 & \cellcolor{expYellow}$-0.16$ \\
\midrule
\multicolumn{10}{@{}l}{\textbf{AbsRel $\downarrow$}\quad\textit{Without query intrinsics}} \\
MoGe-3 (ViT-G) & 0.2309 & 0.2180 & \cellcolor{expGreenDeep!50!expGreenLight}$-0.0128$ & 0.2185 & \cellcolor{expGreenDeep!50!expGreenLight}$-0.0124$ & 0.2214 & \cellcolor{expBlue}$-0.0094$ & 0.2248 & \cellcolor{expBlue}$-0.0060$ \\
Depth Anything 3 & 0.2361 & 0.2057 & \cellcolor{expGreenDeep!50!expGreenLight}$-0.0304$ & 0.2132 & \cellcolor{expGreenDeep!50!expGreenLight}$-0.0229$ & 0.2111 & \cellcolor{expGreenDeep!50!expGreenLight}$-0.0250$ & 0.2038 & \cellcolor{expGreenDeep!50!expGreenLight}$-0.0323$ \\
MoGe-2 & 0.2075 & 0.1990 & \cellcolor{expBlue}$-0.0085$ & 0.1987 & \cellcolor{expBlue}$-0.0088$ & 0.1954 & \cellcolor{expGreenDeep!50!expGreenLight}$-0.0121$ & 0.1970 & \cellcolor{expGreenDeep!50!expGreenLight}$-0.0105$ \\
UniK3D (ViT-L) & 0.2625 & 0.2612 & \cellcolor{expBlue}$-0.0013$ & 0.2634 & \cellcolor{expYellow}$+0.0009$ & 0.2430 & \cellcolor{expGreenDeep!50!expGreenLight}$-0.0196$ & 0.2395 & \cellcolor{expGreenDeep!50!expGreenLight}$-0.0230$ \\
Depth Pro & 0.2527 & 0.2483 & \cellcolor{expBlue}$-0.0044$ & 0.3086 & \cellcolor{expRedDeep!50!expRedLight}$+0.0560$ & 0.3347 & \cellcolor{expRedDeep!50!expRedLight}$+0.0821$ & 0.3160 & \cellcolor{expRedDeep!50!expRedLight}$+0.0634$ \\
UniDepth V2 & 0.2917 & 0.2868 & \cellcolor{expBlue}$-0.0049$ & 0.2838 & \cellcolor{expBlue}$-0.0079$ & 0.2814 & \cellcolor{expGreenDeep!50!expGreenLight}$-0.0103$ & 0.2775 & \cellcolor{expGreenDeep!50!expGreenLight}$-0.0142$ \\
\midrule
\multicolumn{10}{@{}l}{\textbf{AbsRel $\downarrow$}\quad\textit{With query intrinsics}} \\
MoGe-3 (ViT-G) & 0.2368 & 0.2268 & \cellcolor{expBlue}$-0.0099$ & 0.2256 & \cellcolor{expGreenDeep!50!expGreenLight}$-0.0111$ & 0.2244 & \cellcolor{expGreenDeep!50!expGreenLight}$-0.0124$ & 0.2276 & \cellcolor{expBlue}$-0.0091$ \\
Depth Anything 3 & 0.2056 & 0.1810 & \cellcolor{expGreenDeep!50!expGreenLight}$-0.0246$ & 0.1745 & \cellcolor{expGreenDeep!50!expGreenLight}$-0.0312$ & 0.1723 & \cellcolor{expGreenDeep!50!expGreenLight}$-0.0333$ & 0.1724 & \cellcolor{expGreenDeep!50!expGreenLight}$-0.0332$ \\
MoGe-2 & 0.1954 & 0.1917 & \cellcolor{expBlue}$-0.0037$ & 0.1904 & \cellcolor{expBlue}$-0.0050$ & 0.1854 & \cellcolor{expBlue}$-0.0100$ & 0.1854 & \cellcolor{expGreenDeep!50!expGreenLight}$-0.0100$ \\
UniK3D (ViT-L) & 0.2457 & 0.2509 & \cellcolor{expYellow}$+0.0052$ & 0.2537 & \cellcolor{expYellow}$+0.0080$ & 0.2361 & \cellcolor{expBlue}$-0.0096$ & 0.2349 & \cellcolor{expGreenDeep!50!expGreenLight}$-0.0108$ \\
Depth Pro & 0.2248 & 0.2093 & \cellcolor{expGreenDeep!50!expGreenLight}$-0.0155$ & 0.2203 & \cellcolor{expBlue}$-0.0045$ & 0.2279 & \cellcolor{expYellow}$+0.0031$ & 0.2236 & \cellcolor{expBlue}$-0.0012$ \\
UniDepth V2 & 0.2765 & 0.2720 & \cellcolor{expBlue}$-0.0046$ & 0.2776 & \cellcolor{expYellow}$+0.0011$ & 0.2735 & \cellcolor{expBlue}$-0.0031$ & 0.2768 & \cellcolor{expYellow}$+0.0002$ \\
\bottomrule
\end{tabular*}
\end{table*}
\endgroup

\end{suppdisplay}

\begingroup
\definecolor{datasetBestLight}{HTML}{E0F2DF}
\definecolor{datasetBestDeep}{HTML}{87C995}
\definecolor{datasetSecondLight}{HTML}{FFF4C8}
\definecolor{datasetSecondDeep}{HTML}{DCEBB5}
\definecolor{datasetWorstLight}{HTML}{FBE1DD}
\definecolor{datasetWorstDeep}{HTML}{EBA2A2}
\begin{table*}[p]
\subsection{Per-Dataset Results}
\label{sec:supl_dataset_results}
\label{sec:supl_dataset_camera}

\Cref{tab:supl_dataset_metrics} reports each method's $\delta_1$ and
AbsRel on each of the six datasets, with and without query intrinsics.
\par\medskip
\centering
\caption{\textbf{Per-dataset metric depth results on cropped queries without query intrinsics.} \textcolor{datasetBestDeep!75!black}{Green}, \textcolor{datasetSecondDeep!65!black}{yellow-green}, and \textcolor{datasetWorstDeep!75!black}{red} denote the best, second-best, and worst results within each model, dataset, and metric; shading reflects metric quality. \textbf{Bold} and \underline{underlined} values mark the best and second-best results, ranked before rounding. $n$ is the query count; All denotes the average over all queries.}
\label{tab:supl_dataset_metrics}
\label{tab:supl_dataset_metrics_unknown}
\fontsize{9}{10.5}\selectfont
\setlength{\tabcolsep}{2pt}
\renewcommand{\arraystretch}{1.07}
\textbf{(a) Threshold accuracy $\delta_1$\textcolor{ForestGreen}{$\uparrow$} (\%)}\par\vspace{4pt}
\begin{tabular*}{\linewidth}{@{\extracolsep{\fill}}ll*{6}{r}c@{}}
\toprule
Model & Method & DIODE & ETH3D & HAMMER & KITTI & NYUv2 & iBims-1 & All \\
 & & {\scriptsize $n=771$} & {\scriptsize $n=454$} & {\scriptsize $n=775$} & {\scriptsize $n=652$} & {\scriptsize $n=654$} & {\scriptsize $n=100$} & {\scriptsize $n=3{,}406$} \\
\midrule
\multirow{3}{*}{MoGe-3 (ViT-G)} & Query-only & \cellcolor{datasetWorstDeep!39!datasetWorstLight}60.83 & \cellcolor{datasetWorstDeep!23!datasetWorstLight}74.87 & \cellcolor{datasetWorstDeep!59!datasetWorstLight}43.33 & \cellcolor{datasetWorstDeep!56!datasetWorstLight}45.67 & \cellcolor{datasetBestDeep!99!datasetBestLight}\textbf{94.30} & \cellcolor{datasetWorstDeep!22!datasetWorstLight}75.48 & \cellcolor{datasetWorstDeep!37!datasetWorstLight}62.67 \\
 & Outpaint & \cellcolor{datasetSecondDeep!67!datasetSecondLight}\underline{66.45} & \cellcolor{datasetSecondDeep!85!datasetSecondLight}\underline{81.74} & \cellcolor{datasetSecondDeep!63!datasetSecondLight}\underline{62.99} & \cellcolor{datasetSecondDeep!90!datasetSecondLight}\underline{86.51} & \cellcolor{datasetWorstDeep!5!datasetWorstLight}90.67 & \cellcolor{datasetSecondDeep!88!datasetSecondLight}\underline{84.72} & \cellcolor{datasetSecondDeep!79!datasetSecondLight}\underline{76.73} \\
 & \textit{Outpaint + Select} & \cellcolor{datasetBestDeep!69!datasetBestLight}\textbf{67.92} & \cellcolor{datasetBestDeep!86!datasetBestLight}\textbf{82.49} & \cellcolor{datasetBestDeep!67!datasetBestLight}\textbf{66.20} & \cellcolor{datasetBestDeep!93!datasetBestLight}\textbf{88.70} & \cellcolor{datasetSecondDeep!98!datasetSecondLight}\underline{93.38} & \cellcolor{datasetBestDeep!94!datasetBestLight}\textbf{90.12} & \cellcolor{datasetBestDeep!82!datasetBestLight}\textbf{78.99} \\
\midrule
\multirow{3}{*}{Depth Anything 3} & Query-only & \cellcolor{datasetWorstDeep!63!datasetWorstLight}39.49 & \cellcolor{datasetWorstDeep!44!datasetWorstLight}56.66 & \cellcolor{datasetWorstDeep!39!datasetWorstLight}60.71 & \cellcolor{datasetWorstDeep!100!datasetWorstLight}7.42 & \cellcolor{datasetSecondDeep!94!datasetSecondLight}\underline{90.14} & \cellcolor{datasetWorstDeep!25!datasetWorstLight}72.76 & \cellcolor{datasetWorstDeep!50!datasetWorstLight}51.17 \\
 & Outpaint & \cellcolor{datasetSecondDeep!62!datasetSecondLight}\underline{61.45} & \cellcolor{datasetBestDeep!83!datasetBestLight}\textbf{80.04} & \cellcolor{datasetSecondDeep!63!datasetSecondLight}\underline{62.39} & \cellcolor{datasetSecondDeep!51!datasetSecondLight}\underline{52.35} & \cellcolor{datasetWorstDeep!6!datasetWorstLight}89.43 & \cellcolor{datasetSecondDeep!89!datasetSecondLight}\underline{85.24} & \cellcolor{datasetSecondDeep!70!datasetSecondLight}\underline{68.47} \\
 & \textit{Outpaint + Select} & \cellcolor{datasetBestDeep!65!datasetBestLight}\textbf{63.99} & \cellcolor{datasetSecondDeep!82!datasetSecondLight}\underline{79.35} & \cellcolor{datasetBestDeep!71!datasetBestLight}\textbf{69.36} & \cellcolor{datasetBestDeep!66!datasetBestLight}\textbf{65.65} & \cellcolor{datasetBestDeep!97!datasetBestLight}\textbf{92.64} & \cellcolor{datasetBestDeep!93!datasetBestLight}\textbf{89.30} & \cellcolor{datasetBestDeep!76!datasetBestLight}\textbf{73.82} \\
\midrule
\multirow{3}{*}{MoGe-2} & Query-only & \cellcolor{datasetWorstDeep!49!datasetWorstLight}52.40 & \cellcolor{datasetWorstDeep!15!datasetWorstLight}81.85 & \cellcolor{datasetWorstDeep!57!datasetWorstLight}44.86 & \cellcolor{datasetWorstDeep!67!datasetWorstLight}36.48 & \cellcolor{datasetBestDeep!100!datasetBestLight}\textbf{95.03} & \cellcolor{datasetWorstDeep!26!datasetWorstLight}71.87 & \cellcolor{datasetWorstDeep!40!datasetWorstLight}60.32 \\
 & Outpaint & \cellcolor{datasetSecondDeep!65!datasetSecondLight}\underline{64.37} & \cellcolor{datasetBestDeep!91!datasetBestLight}\textbf{86.83} & \cellcolor{datasetSecondDeep!65!datasetSecondLight}\underline{64.48} & \cellcolor{datasetSecondDeep!88!datasetSecondLight}\underline{84.77} & \cellcolor{datasetWorstDeep!4!datasetWorstLight}91.53 & \cellcolor{datasetSecondDeep!86!datasetSecondLight}\underline{83.09} & \cellcolor{datasetSecondDeep!79!datasetSecondLight}\underline{77.06} \\
 & \textit{Outpaint + Select} & \cellcolor{datasetBestDeep!66!datasetBestLight}\textbf{65.42} & \cellcolor{datasetSecondDeep!89!datasetSecondLight}\underline{85.75} & \cellcolor{datasetBestDeep!66!datasetBestLight}\textbf{65.34} & \cellcolor{datasetBestDeep!92!datasetBestLight}\textbf{87.65} & \cellcolor{datasetSecondDeep!98!datasetSecondLight}\underline{92.97} & \cellcolor{datasetBestDeep!90!datasetBestLight}\textbf{86.56} & \cellcolor{datasetBestDeep!81!datasetBestLight}\textbf{78.28} \\
\midrule
\multirow{3}{*}{UniK3D (ViT-L)} & Query-only & \cellcolor{datasetWorstDeep!51!datasetWorstLight}49.95 & \cellcolor{datasetBestDeep!88!datasetBestLight}\textbf{84.52} & \cellcolor{datasetSecondDeep!63!datasetSecondLight}\underline{62.57} & \cellcolor{datasetWorstDeep!77!datasetWorstLight}27.91 & \cellcolor{datasetBestDeep!99!datasetBestLight}\textbf{93.79} & \cellcolor{datasetBestDeep!94!datasetBestLight}\textbf{89.85} & \cellcolor{datasetWorstDeep!37!datasetWorstLight}62.80 \\
 & Outpaint & \cellcolor{datasetSecondDeep!62!datasetSecondLight}\underline{62.17} & \cellcolor{datasetSecondDeep!84!datasetSecondLight}\underline{80.85} & \cellcolor{datasetWorstDeep!39!datasetWorstLight}60.99 & \cellcolor{datasetSecondDeep!92!datasetSecondLight}\underline{88.11} & \cellcolor{datasetWorstDeep!11!datasetWorstLight}85.74 & \cellcolor{datasetWorstDeep!7!datasetWorstLight}89.32 & \cellcolor{datasetSecondDeep!77!datasetSecondLight}\underline{74.68} \\
 & \textit{Outpaint + Select} & \cellcolor{datasetBestDeep!64!datasetBestLight}\textbf{63.72} & \cellcolor{datasetWorstDeep!17!datasetWorstLight}80.22 & \cellcolor{datasetBestDeep!65!datasetBestLight}\textbf{64.76} & \cellcolor{datasetBestDeep!94!datasetBestLight}\textbf{89.73} & \cellcolor{datasetSecondDeep!91!datasetSecondLight}\underline{87.03} & \cellcolor{datasetSecondDeep!94!datasetSecondLight}\underline{89.74} & \cellcolor{datasetBestDeep!79!datasetBestLight}\textbf{76.37} \\
\midrule
\multirow{3}{*}{Depth Pro} & Query-only & \cellcolor{datasetWorstDeep!75!datasetWorstLight}29.70 & \cellcolor{datasetBestDeep!38!datasetBestLight}\textbf{41.01} & \cellcolor{datasetBestDeep!61!datasetBestLight}\textbf{61.16} & \cellcolor{datasetWorstDeep!39!datasetWorstLight}61.08 & \cellcolor{datasetWorstDeep!15!datasetWorstLight}81.70 & \cellcolor{datasetWorstDeep!26!datasetWorstLight}72.55 & \cellcolor{datasetWorstDeep!45!datasetWorstLight}55.62 \\
 & Outpaint & \cellcolor{datasetSecondDeep!36!datasetSecondLight}\underline{38.93} & \cellcolor{datasetWorstDeep!66!datasetWorstLight}36.89 & \cellcolor{datasetWorstDeep!55!datasetWorstLight}46.60 & \cellcolor{datasetSecondDeep!74!datasetSecondLight}\underline{72.45} & \cellcolor{datasetSecondDeep!92!datasetSecondLight}\underline{87.98} & \cellcolor{datasetSecondDeep!81!datasetSecondLight}\underline{78.50} & \cellcolor{datasetSecondDeep!57!datasetSecondLight}\underline{57.40} \\
 & \textit{Outpaint + Select} & \cellcolor{datasetBestDeep!39!datasetBestLight}\textbf{41.20} & \cellcolor{datasetSecondDeep!37!datasetSecondLight}\underline{39.57} & \cellcolor{datasetSecondDeep!49!datasetSecondLight}\underline{50.56} & \cellcolor{datasetBestDeep!78!datasetBestLight}\textbf{75.79} & \cellcolor{datasetBestDeep!93!datasetBestLight}\textbf{88.59} & \cellcolor{datasetBestDeep!84!datasetBestLight}\textbf{80.91} & \cellcolor{datasetBestDeep!60!datasetBestLight}\textbf{60.00} \\
\midrule
\multirow{3}{*}{UniDepth V2} & Query-only & \cellcolor{datasetWorstDeep!65!datasetWorstLight}38.19 & \cellcolor{datasetBestDeep!81!datasetBestLight}\textbf{78.15} & \cellcolor{datasetWorstDeep!45!datasetWorstLight}56.02 & \cellcolor{datasetWorstDeep!45!datasetWorstLight}55.36 & \cellcolor{datasetSecondDeep!93!datasetSecondLight}\underline{89.30} & \cellcolor{datasetWorstDeep!11!datasetWorstLight}85.37 & \cellcolor{datasetWorstDeep!38!datasetWorstLight}62.06 \\
 & Outpaint & \cellcolor{datasetSecondDeep!47!datasetSecondLight}\underline{48.25} & \cellcolor{datasetWorstDeep!31!datasetWorstLight}67.87 & \cellcolor{datasetSecondDeep!57!datasetSecondLight}\underline{57.07} & \cellcolor{datasetSecondDeep!95!datasetSecondLight}\underline{90.64} & \cellcolor{datasetWorstDeep!8!datasetWorstLight}88.45 & \cellcolor{datasetBestDeep!93!datasetBestLight}\textbf{89.00} & \cellcolor{datasetSecondDeep!71!datasetSecondLight}\underline{69.91} \\
 & \textit{Outpaint + Select} & \cellcolor{datasetBestDeep!48!datasetBestLight}\textbf{49.31} & \cellcolor{datasetSecondDeep!72!datasetSecondLight}\underline{70.44} & \cellcolor{datasetBestDeep!61!datasetBestLight}\textbf{60.74} & \cellcolor{datasetBestDeep!96!datasetBestLight}\textbf{91.64} & \cellcolor{datasetBestDeep!96!datasetBestLight}\textbf{91.44} & \cellcolor{datasetSecondDeep!91!datasetSecondLight}\underline{87.36} & \cellcolor{datasetBestDeep!74!datasetBestLight}\textbf{72.04} \\
\bottomrule
\end{tabular*}
\par\vspace{10pt}
\textbf{(b) Absolute relative error (AbsRel\textcolor{ForestGreen}{$\downarrow$})}\par\vspace{4pt}
\begin{tabular*}{\linewidth}{@{\extracolsep{\fill}}ll*{6}{r}c@{}}
\toprule
Model & Method & DIODE & ETH3D & HAMMER & KITTI & NYUv2 & iBims-1 & All \\
 & & {\scriptsize $n=771$} & {\scriptsize $n=454$} & {\scriptsize $n=775$} & {\scriptsize $n=652$} & {\scriptsize $n=654$} & {\scriptsize $n=100$} & {\scriptsize $n=3{,}406$} \\
\midrule
\multirow{3}{*}{MoGe-3 (ViT-G)} & Query-only & \cellcolor{datasetWorstDeep!30!datasetWorstLight}0.2215 & \cellcolor{datasetWorstDeep!18!datasetWorstLight}0.1652 & \cellcolor{datasetBestDeep!27!datasetBestLight}\textbf{0.4262} & \cellcolor{datasetWorstDeep!28!datasetWorstLight}0.2159 & \cellcolor{datasetBestDeep!100!datasetBestLight}\textbf{0.0843} & \cellcolor{datasetWorstDeep!13!datasetWorstLight}0.1433 & \cellcolor{datasetWorstDeep!32!datasetWorstLight}0.2309 \\
 & Outpaint & \cellcolor{datasetSecondDeep!74!datasetSecondLight}\underline{0.2061} & \cellcolor{datasetSecondDeep!86!datasetSecondLight}\underline{0.1487} & \cellcolor{datasetWorstDeep!88!datasetWorstLight}0.4991 & \cellcolor{datasetSecondDeep!94!datasetSecondLight}\underline{0.1126} & \cellcolor{datasetWorstDeep!4!datasetWorstLight}0.1009 & \cellcolor{datasetSecondDeep!90!datasetSecondLight}\underline{0.1308} & \cellcolor{datasetSecondDeep!70!datasetSecondLight}\underline{0.2248} \\
 & \textit{Outpaint + Select} & \cellcolor{datasetBestDeep!76!datasetBestLight}\textbf{0.1966} & \cellcolor{datasetBestDeep!86!datasetBestLight}\textbf{0.1474} & \cellcolor{datasetSecondDeep!25!datasetSecondLight}\underline{0.4350} & \cellcolor{datasetBestDeep!95!datasetBestLight}\textbf{0.1053} & \cellcolor{datasetSecondDeep!98!datasetSecondLight}\underline{0.0895} & \cellcolor{datasetBestDeep!93!datasetBestLight}\textbf{0.1135} & \cellcolor{datasetBestDeep!74!datasetBestLight}\textbf{0.2038} \\
\midrule
\multirow{3}{*}{Depth Anything 3} & Query-only & \cellcolor{datasetWorstDeep!45!datasetWorstLight}0.2930 & \cellcolor{datasetWorstDeep!28!datasetWorstLight}0.2157 & \cellcolor{datasetBestDeep!72!datasetBestLight}\textbf{0.2156} & \cellcolor{datasetWorstDeep!59!datasetWorstLight}0.3583 & \cellcolor{datasetSecondDeep!96!datasetSecondLight}\underline{0.0994} & \cellcolor{datasetWorstDeep!14!datasetWorstLight}0.1457 & \cellcolor{datasetWorstDeep!33!datasetWorstLight}0.2361 \\
 & Outpaint & \cellcolor{datasetSecondDeep!71!datasetSecondLight}\underline{0.2175} & \cellcolor{datasetBestDeep!81!datasetBestLight}\textbf{0.1721} & \cellcolor{datasetWorstDeep!45!datasetWorstLight}0.2958 & \cellcolor{datasetSecondDeep!73!datasetSecondLight}\underline{0.2101} & \cellcolor{datasetWorstDeep!5!datasetWorstLight}0.1058 & \cellcolor{datasetSecondDeep!90!datasetSecondLight}\underline{0.1270} & \cellcolor{datasetSecondDeep!74!datasetSecondLight}\underline{0.2038} \\
 & \textit{Outpaint + Select} & \cellcolor{datasetBestDeep!73!datasetBestLight}\textbf{0.2113} & \cellcolor{datasetSecondDeep!81!datasetSecondLight}\underline{0.1735} & \cellcolor{datasetSecondDeep!67!datasetSecondLight}\underline{0.2383} & \cellcolor{datasetBestDeep!81!datasetBestLight}\textbf{0.1709} & \cellcolor{datasetBestDeep!98!datasetBestLight}\textbf{0.0917} & \cellcolor{datasetBestDeep!94!datasetBestLight}\textbf{0.1107} & \cellcolor{datasetBestDeep!79!datasetBestLight}\textbf{0.1788} \\
\midrule
\multirow{3}{*}{MoGe-2} & Query-only & \cellcolor{datasetWorstDeep!30!datasetWorstLight}0.2250 & \cellcolor{datasetWorstDeep!9!datasetWorstLight}0.1237 & \cellcolor{datasetBestDeep!48!datasetBestLight}\textbf{0.3275} & \cellcolor{datasetWorstDeep!32!datasetWorstLight}0.2347 & \cellcolor{datasetBestDeep!100!datasetBestLight}\textbf{0.0820} & \cellcolor{datasetWorstDeep!18!datasetWorstLight}0.1656 & \cellcolor{datasetWorstDeep!27!datasetWorstLight}0.2075 \\
 & Outpaint & \cellcolor{datasetBestDeep!76!datasetBestLight}\textbf{0.1948} & \cellcolor{datasetBestDeep!92!datasetBestLight}\textbf{0.1182} & \cellcolor{datasetWorstDeep!68!datasetWorstLight}0.4024 & \cellcolor{datasetSecondDeep!93!datasetSecondLight}\underline{0.1158} & \cellcolor{datasetWorstDeep!4!datasetWorstLight}0.1014 & \cellcolor{datasetSecondDeep!89!datasetSecondLight}\underline{0.1350} & \cellcolor{datasetSecondDeep!76!datasetSecondLight}\underline{0.1970} \\
 & \textit{Outpaint + Select} & \cellcolor{datasetSecondDeep!76!datasetSecondLight}\underline{0.1948} & \cellcolor{datasetSecondDeep!91!datasetSecondLight}\underline{0.1236} & \cellcolor{datasetSecondDeep!44!datasetSecondLight}\underline{0.3466} & \cellcolor{datasetBestDeep!94!datasetBestLight}\textbf{0.1092} & \cellcolor{datasetSecondDeep!98!datasetSecondLight}\underline{0.0914} & \cellcolor{datasetBestDeep!92!datasetBestLight}\textbf{0.1189} & \cellcolor{datasetBestDeep!79!datasetBestLight}\textbf{0.1814} \\
\midrule
\multirow{3}{*}{UniK3D (ViT-L)} & Query-only & \cellcolor{datasetWorstDeep!85!datasetWorstLight}0.4922 & \cellcolor{datasetBestDeep!90!datasetBestLight}\textbf{0.1293} & \cellcolor{datasetSecondDeep!53!datasetSecondLight}\underline{0.3087} & \cellcolor{datasetWorstDeep!31!datasetWorstLight}0.2300 & \cellcolor{datasetBestDeep!99!datasetBestLight}\textbf{0.0862} & \cellcolor{datasetBestDeep!95!datasetBestLight}\textbf{0.1042} & \cellcolor{datasetWorstDeep!37!datasetWorstLight}0.2625 \\
 & Outpaint & \cellcolor{datasetSecondDeep!42!datasetSecondLight}\underline{0.3598} & \cellcolor{datasetSecondDeep!84!datasetSecondLight}\underline{0.1583} & \cellcolor{datasetWorstDeep!57!datasetWorstLight}0.3548 & \cellcolor{datasetSecondDeep!88!datasetSecondLight}\underline{0.1415} & \cellcolor{datasetWorstDeep!11!datasetWorstLight}0.1339 & \cellcolor{datasetWorstDeep!7!datasetWorstLight}0.1176 & \cellcolor{datasetSecondDeep!67!datasetSecondLight}\underline{0.2395} \\
 & \textit{Outpaint + Select} & \cellcolor{datasetBestDeep!60!datasetBestLight}\textbf{0.2749} & \cellcolor{datasetWorstDeep!16!datasetWorstLight}0.1600 & \cellcolor{datasetBestDeep!56!datasetBestLight}\textbf{0.2938} & \cellcolor{datasetBestDeep!89!datasetBestLight}\textbf{0.1370} & \cellcolor{datasetSecondDeep!90!datasetSecondLight}\underline{0.1297} & \cellcolor{datasetSecondDeep!93!datasetSecondLight}\underline{0.1160} & \cellcolor{datasetBestDeep!74!datasetBestLight}\textbf{0.2049} \\
\midrule
\multirow{3}{*}{Depth Pro} & Query-only & \cellcolor{datasetWorstDeep!58!datasetWorstLight}0.3575 & \cellcolor{datasetBestDeep!51!datasetBestLight}\textbf{0.3198} & \cellcolor{datasetBestDeep!58!datasetBestLight}\textbf{0.2788} & \cellcolor{datasetSecondDeep!79!datasetSecondLight}\underline{0.1845} & \cellcolor{datasetWorstDeep!10!datasetWorstLight}0.1310 & \cellcolor{datasetWorstDeep!20!datasetWorstLight}0.1771 & \cellcolor{datasetBestDeep!65!datasetBestLight}\textbf{0.2527} \\
 & Outpaint & \cellcolor{datasetSecondDeep!50!datasetSecondLight}\underline{0.3240} & \cellcolor{datasetWorstDeep!59!datasetWorstLight}0.3657 & \cellcolor{datasetWorstDeep!100!datasetWorstLight}0.5639 & \cellcolor{datasetWorstDeep!23!datasetWorstLight}0.1916 & \cellcolor{datasetBestDeep!91!datasetBestLight}\textbf{0.1247} & \cellcolor{datasetSecondDeep!82!datasetSecondLight}\underline{0.1708} & \cellcolor{datasetWorstDeep!49!datasetWorstLight}0.3160 \\
 & \textit{Outpaint + Select} & \cellcolor{datasetBestDeep!53!datasetBestLight}\textbf{0.3066} & \cellcolor{datasetSecondDeep!44!datasetSecondLight}\underline{0.3502} & \cellcolor{datasetSecondDeep!20!datasetSecondLight}\underline{0.4679} & \cellcolor{datasetBestDeep!80!datasetBestLight}\textbf{0.1802} & \cellcolor{datasetSecondDeep!91!datasetSecondLight}\underline{0.1257} & \cellcolor{datasetBestDeep!83!datasetBestLight}\textbf{0.1650} & \cellcolor{datasetSecondDeep!58!datasetSecondLight}\underline{0.2860} \\
\midrule
\multirow{3}{*}{UniDepth V2} & Query-only & \cellcolor{datasetWorstDeep!100!datasetWorstLight}0.5536 & \cellcolor{datasetBestDeep!84!datasetBestLight}\textbf{0.1572} & \cellcolor{datasetBestDeep!42!datasetBestLight}\textbf{0.3555} & \cellcolor{datasetWorstDeep!24!datasetWorstLight}0.1953 & \cellcolor{datasetSecondDeep!92!datasetSecondLight}\underline{0.1221} & \cellcolor{datasetWorstDeep!9!datasetWorstLight}0.1259 & \cellcolor{datasetWorstDeep!44!datasetWorstLight}0.2917 \\
 & Outpaint & \cellcolor{datasetSecondDeep!22!datasetSecondLight}\underline{0.4556} & \cellcolor{datasetWorstDeep!23!datasetWorstLight}0.1934 & \cellcolor{datasetWorstDeep!73!datasetWorstLight}0.4319 & \cellcolor{datasetSecondDeep!92!datasetSecondLight}\underline{0.1218} & \cellcolor{datasetWorstDeep!8!datasetWorstLight}0.1227 & \cellcolor{datasetSecondDeep!93!datasetSecondLight}\underline{0.1153} & \cellcolor{datasetSecondDeep!59!datasetSecondLight}\underline{0.2775} \\
 & \textit{Outpaint + Select} & \cellcolor{datasetBestDeep!34!datasetBestLight}\textbf{0.4021} & \cellcolor{datasetSecondDeep!79!datasetSecondLight}\underline{0.1851} & \cellcolor{datasetSecondDeep!40!datasetSecondLight}\underline{0.3702} & \cellcolor{datasetBestDeep!93!datasetBestLight}\textbf{0.1176} & \cellcolor{datasetBestDeep!95!datasetBestLight}\textbf{0.1085} & \cellcolor{datasetBestDeep!93!datasetBestLight}\textbf{0.1139} & \cellcolor{datasetBestDeep!66!datasetBestLight}\textbf{0.2466} \\
\bottomrule
\end{tabular*}
\end{table*}
\begin{table*}[p]
\centering
\ContinuedFloat
\caption{\textbf{Per-dataset metric depth results with query intrinsics (continued).}\\
Colors and notation follow the preceding page.}
\label{tab:supl_dataset_metrics_known}
\fontsize{9}{10.5}\selectfont
\setlength{\tabcolsep}{2pt}
\renewcommand{\arraystretch}{1.14}
\textbf{(a) Threshold accuracy $\delta_1$\textcolor{ForestGreen}{$\uparrow$} (\%)}\par\vspace{4pt}
\begin{tabular*}{\linewidth}{@{\extracolsep{\fill}}ll*{6}{r}c@{}}
\toprule
Model & Method & DIODE & ETH3D & HAMMER & KITTI & NYUv2 & iBims-1 & All \\
 & & {\scriptsize $n=771$} & {\scriptsize $n=454$} & {\scriptsize $n=775$} & {\scriptsize $n=652$} & {\scriptsize $n=654$} & {\scriptsize $n=100$} & {\scriptsize $n=3{,}406$} \\
\midrule
\multirow{3}{*}{MoGe-3 (ViT-G)} & Query-only & \cellcolor{datasetWorstDeep!47!datasetWorstLight}69.87 & \cellcolor{datasetBestDeep!86!datasetBestLight}\textbf{88.46} & \cellcolor{datasetWorstDeep!77!datasetWorstLight}52.73 & \cellcolor{datasetWorstDeep!8!datasetWorstLight}91.76 & \cellcolor{datasetBestDeep!100!datasetBestLight}\textbf{96.55} & \cellcolor{datasetWorstDeep!11!datasetWorstLight}90.24 & \cellcolor{datasetWorstDeep!32!datasetWorstLight}78.36 \\
 & Outpaint & \cellcolor{datasetSecondDeep!53!datasetSecondLight}\underline{69.88} & \cellcolor{datasetWorstDeep!17!datasetWorstLight}86.78 & \cellcolor{datasetSecondDeep!29!datasetSecondLight}\underline{56.45} & \cellcolor{datasetSecondDeep!94!datasetSecondLight}\underline{93.07} & \cellcolor{datasetWorstDeep!4!datasetWorstLight}94.38 & \cellcolor{datasetBestDeep!90!datasetBestLight}\textbf{90.96} & \cellcolor{datasetSecondDeep!69!datasetSecondLight}\underline{78.84} \\
 & \textit{Outpaint + Select} & \cellcolor{datasetBestDeep!55!datasetBestLight}\textbf{71.15} & \cellcolor{datasetSecondDeep!84!datasetSecondLight}\underline{87.68} & \cellcolor{datasetBestDeep!43!datasetBestLight}\textbf{64.02} & \cellcolor{datasetBestDeep!94!datasetBestLight}\textbf{93.31} & \cellcolor{datasetSecondDeep!98!datasetSecondLight}\underline{95.50} & \cellcolor{datasetSecondDeep!89!datasetSecondLight}\underline{90.36} & \cellcolor{datasetBestDeep!73!datasetBestLight}\textbf{81.21} \\
\midrule
\multirow{3}{*}{Depth Anything 3} & Query-only & \cellcolor{datasetWorstDeep!54!datasetWorstLight}65.77 & \cellcolor{datasetWorstDeep!29!datasetWorstLight}80.20 & \cellcolor{datasetWorstDeep!95!datasetWorstLight}42.66 & \cellcolor{datasetWorstDeep!8!datasetWorstLight}91.83 & \cellcolor{datasetBestDeep!100!datasetBestLight}\textbf{96.35} & \cellcolor{datasetWorstDeep!13!datasetWorstLight}89.45 & \cellcolor{datasetWorstDeep!40!datasetWorstLight}73.99 \\
 & Outpaint & \cellcolor{datasetBestDeep!55!datasetBestLight}\textbf{71.05} & \cellcolor{datasetSecondDeep!76!datasetSecondLight}\underline{83.11} & \cellcolor{datasetSecondDeep!37!datasetSecondLight}\underline{60.60} & \cellcolor{datasetSecondDeep!93!datasetSecondLight}\underline{92.83} & \cellcolor{datasetWorstDeep!3!datasetWorstLight}94.85 & \cellcolor{datasetBestDeep!93!datasetBestLight}\textbf{92.42} & \cellcolor{datasetSecondDeep!70!datasetSecondLight}\underline{79.64} \\
 & \textit{Outpaint + Select} & \cellcolor{datasetSecondDeep!52!datasetSecondLight}\underline{69.39} & \cellcolor{datasetBestDeep!77!datasetBestLight}\textbf{83.47} & \cellcolor{datasetBestDeep!48!datasetBestLight}\textbf{67.09} & \cellcolor{datasetBestDeep!94!datasetBestLight}\textbf{93.04} & \cellcolor{datasetSecondDeep!99!datasetSecondLight}\underline{96.23} & \cellcolor{datasetSecondDeep!90!datasetSecondLight}\underline{90.82} & \cellcolor{datasetBestDeep!73!datasetBestLight}\textbf{81.05} \\
\midrule
\multirow{3}{*}{MoGe-2} & Query-only & \cellcolor{datasetWorstDeep!48!datasetWorstLight}69.59 & \cellcolor{datasetSecondDeep!86!datasetSecondLight}\underline{88.39} & \cellcolor{datasetWorstDeep!56!datasetWorstLight}64.71 & \cellcolor{datasetWorstDeep!13!datasetWorstLight}89.01 & \cellcolor{datasetBestDeep!100!datasetBestLight}\textbf{96.33} & \cellcolor{datasetSecondDeep!86!datasetSecondLight}\underline{88.56} & \cellcolor{datasetWorstDeep!29!datasetWorstLight}80.39 \\
 & Outpaint & \cellcolor{datasetSecondDeep!53!datasetSecondLight}\underline{70.11} & \cellcolor{datasetBestDeep!88!datasetBestLight}\textbf{89.60} & \cellcolor{datasetSecondDeep!51!datasetSecondLight}\underline{68.90} & \cellcolor{datasetSecondDeep!93!datasetSecondLight}\underline{92.82} & \cellcolor{datasetWorstDeep!4!datasetWorstLight}94.13 & \cellcolor{datasetBestDeep!91!datasetBestLight}\textbf{91.52} & \cellcolor{datasetSecondDeep!74!datasetSecondLight}\underline{82.02} \\
 & \textit{Outpaint + Select} & \cellcolor{datasetBestDeep!55!datasetBestLight}\textbf{70.96} & \cellcolor{datasetWorstDeep!17!datasetWorstLight}87.15 & \cellcolor{datasetBestDeep!58!datasetBestLight}\textbf{72.51} & \cellcolor{datasetBestDeep!94!datasetBestLight}\textbf{93.11} & \cellcolor{datasetSecondDeep!97!datasetSecondLight}\underline{94.98} & \cellcolor{datasetWorstDeep!15!datasetWorstLight}88.32 & \cellcolor{datasetBestDeep!76!datasetBestLight}\textbf{82.83} \\
\midrule
\multirow{3}{*}{UniK3D (ViT-L)} & Query-only & \cellcolor{datasetWorstDeep!59!datasetWorstLight}62.93 & \cellcolor{datasetBestDeep!87!datasetBestLight}\textbf{89.39} & \cellcolor{datasetSecondDeep!23!datasetSecondLight}\underline{52.99} & \cellcolor{datasetWorstDeep!10!datasetWorstLight}90.90 & \cellcolor{datasetBestDeep!94!datasetBestLight}\textbf{93.24} & \cellcolor{datasetBestDeep!94!datasetBestLight}\textbf{93.27} & \cellcolor{datasetWorstDeep!36!datasetWorstLight}76.26 \\
 & Outpaint & \cellcolor{datasetSecondDeep!48!datasetSecondLight}\underline{66.82} & \cellcolor{datasetSecondDeep!80!datasetSecondLight}\underline{85.04} & \cellcolor{datasetWorstDeep!81!datasetWorstLight}50.64 & \cellcolor{datasetBestDeep!99!datasetBestLight}\textbf{95.93} & \cellcolor{datasetSecondDeep!93!datasetSecondLight}\underline{92.79} & \cellcolor{datasetSecondDeep!85!datasetSecondLight}\underline{87.77} & \cellcolor{datasetSecondDeep!65!datasetSecondLight}\underline{76.74} \\
 & \textit{Outpaint + Select} & \cellcolor{datasetBestDeep!48!datasetBestLight}\textbf{67.05} & \cellcolor{datasetWorstDeep!22!datasetWorstLight}84.13 & \cellcolor{datasetBestDeep!36!datasetBestLight}\textbf{60.21} & \cellcolor{datasetSecondDeep!98!datasetSecondLight}\underline{95.34} & \cellcolor{datasetWorstDeep!8!datasetWorstLight}92.28 & \cellcolor{datasetWorstDeep!17!datasetWorstLight}87.10 & \cellcolor{datasetBestDeep!68!datasetBestLight}\textbf{78.62} \\
\midrule
\multirow{3}{*}{Depth Pro} & Query-only & \cellcolor{datasetWorstDeep!100!datasetWorstLight}39.89 & \cellcolor{datasetBestDeep!19!datasetBestLight}\textbf{50.49} & \cellcolor{datasetSecondDeep!52!datasetSecondLight}\underline{69.21} & \cellcolor{datasetBestDeep!84!datasetBestLight}\textbf{87.53} & \cellcolor{datasetWorstDeep!11!datasetWorstLight}90.09 & \cellcolor{datasetBestDeep!83!datasetBestLight}\textbf{86.97} & \cellcolor{datasetSecondDeep!50!datasetSecondLight}\underline{68.12} \\
 & Outpaint & \cellcolor{datasetSecondDeep!7!datasetSecondLight}\underline{44.01} & \cellcolor{datasetWorstDeep!98!datasetWorstLight}41.00 & \cellcolor{datasetWorstDeep!49!datasetWorstLight}68.74 & \cellcolor{datasetSecondDeep!84!datasetSecondLight}\underline{87.50} & \cellcolor{datasetSecondDeep!89!datasetSecondLight}\underline{90.55} & \cellcolor{datasetWorstDeep!18!datasetWorstLight}86.60 & \cellcolor{datasetWorstDeep!51!datasetWorstLight}67.75 \\
 & \textit{Outpaint + Select} & \cellcolor{datasetBestDeep!13!datasetBestLight}\textbf{46.98} & \cellcolor{datasetSecondDeep!18!datasetSecondLight}\underline{49.87} & \cellcolor{datasetBestDeep!58!datasetBestLight}\textbf{72.97} & \cellcolor{datasetWorstDeep!16!datasetWorstLight}87.42 & \cellcolor{datasetBestDeep!90!datasetBestLight}\textbf{90.61} & \cellcolor{datasetSecondDeep!83!datasetSecondLight}\underline{86.66} & \cellcolor{datasetBestDeep!54!datasetBestLight}\textbf{70.56} \\
\midrule
\multirow{3}{*}{UniDepth V2} & Query-only & \cellcolor{datasetWorstDeep!75!datasetWorstLight}54.05 & \cellcolor{datasetBestDeep!80!datasetBestLight}\textbf{85.27} & \cellcolor{datasetSecondDeep!14!datasetSecondLight}\underline{47.83} & \cellcolor{datasetWorstDeep!4!datasetWorstLight}94.18 & \cellcolor{datasetSecondDeep!93!datasetSecondLight}\underline{92.86} & \cellcolor{datasetBestDeep!90!datasetBestLight}\textbf{90.71} & \cellcolor{datasetSecondDeep!58!datasetSecondLight}\underline{73.01} \\
 & Outpaint & \cellcolor{datasetBestDeep!31!datasetBestLight}\textbf{57.31} & \cellcolor{datasetWorstDeep!29!datasetWorstLight}79.88 & \cellcolor{datasetWorstDeep!87!datasetWorstLight}47.01 & \cellcolor{datasetBestDeep!99!datasetBestLight}\textbf{95.78} & \cellcolor{datasetWorstDeep!9!datasetWorstLight}91.48 & \cellcolor{datasetSecondDeep!88!datasetSecondLight}\underline{89.55} & \cellcolor{datasetWorstDeep!42!datasetWorstLight}72.85 \\
 & \textit{Outpaint + Select} & \cellcolor{datasetSecondDeep!29!datasetSecondLight}\underline{56.52} & \cellcolor{datasetSecondDeep!79!datasetSecondLight}\underline{84.46} & \cellcolor{datasetBestDeep!28!datasetBestLight}\textbf{55.54} & \cellcolor{datasetSecondDeep!98!datasetSecondLight}\underline{95.20} & \cellcolor{datasetBestDeep!96!datasetBestLight}\textbf{94.09} & \cellcolor{datasetWorstDeep!15!datasetWorstLight}87.81 & \cellcolor{datasetBestDeep!63!datasetBestLight}\textbf{75.56} \\
\bottomrule
\end{tabular*}
\par\vspace{10pt}
\textbf{(b) Absolute relative error (AbsRel\textcolor{ForestGreen}{$\downarrow$})}\par\vspace{4pt}
\begin{tabular*}{\linewidth}{@{\extracolsep{\fill}}ll*{6}{r}c@{}}
\toprule
Model & Method & DIODE & ETH3D & HAMMER & KITTI & NYUv2 & iBims-1 & All \\
 & & {\scriptsize $n=771$} & {\scriptsize $n=454$} & {\scriptsize $n=775$} & {\scriptsize $n=652$} & {\scriptsize $n=654$} & {\scriptsize $n=100$} & {\scriptsize $n=3{,}406$} \\
\midrule
\multirow{3}{*}{MoGe-3 (ViT-G)} & Query-only & \cellcolor{datasetWorstDeep!33!datasetWorstLight}0.2335 & \cellcolor{datasetWorstDeep!16!datasetWorstLight}0.1468 & \cellcolor{datasetWorstDeep!100!datasetWorstLight}0.5735 & \cellcolor{datasetWorstDeep!5!datasetWorstLight}0.0925 & \cellcolor{datasetBestDeep!100!datasetBestLight}\textbf{0.0690} & \cellcolor{datasetBestDeep!94!datasetBestLight}\textbf{0.0985} & \cellcolor{datasetWorstDeep!33!datasetWorstLight}0.2368 \\
 & Outpaint & \cellcolor{datasetSecondDeep!71!datasetSecondLight}\underline{0.2167} & \cellcolor{datasetBestDeep!88!datasetBestLight}\textbf{0.1300} & \cellcolor{datasetSecondDeep!5!datasetSecondLight}\underline{0.5507} & \cellcolor{datasetSecondDeep!96!datasetSecondLight}\underline{0.0874} & \cellcolor{datasetWorstDeep!3!datasetWorstLight}0.0844 & \cellcolor{datasetWorstDeep!7!datasetWorstLight}0.1019 & \cellcolor{datasetSecondDeep!68!datasetSecondLight}\underline{0.2276} \\
 & \textit{Outpaint + Select} & \cellcolor{datasetBestDeep!73!datasetBestLight}\textbf{0.2066} & \cellcolor{datasetSecondDeep!87!datasetSecondLight}\underline{0.1323} & \cellcolor{datasetBestDeep!28!datasetBestLight}\textbf{0.4330} & \cellcolor{datasetBestDeep!97!datasetBestLight}\textbf{0.0844} & \cellcolor{datasetSecondDeep!98!datasetSecondLight}\underline{0.0778} & \cellcolor{datasetSecondDeep!94!datasetSecondLight}\underline{0.1004} & \cellcolor{datasetBestDeep!75!datasetBestLight}\textbf{0.1970} \\
\midrule
\multirow{3}{*}{Depth Anything 3} & Query-only & \cellcolor{datasetWorstDeep!28!datasetWorstLight}0.2115 & \cellcolor{datasetWorstDeep!14!datasetWorstLight}0.1398 & \cellcolor{datasetWorstDeep!77!datasetWorstLight}0.4573 & \cellcolor{datasetWorstDeep!6!datasetWorstLight}0.0966 & \cellcolor{datasetBestDeep!99!datasetBestLight}\textbf{0.0725} & \cellcolor{datasetBestDeep!96!datasetBestLight}\textbf{0.0898} & \cellcolor{datasetWorstDeep!27!datasetWorstLight}0.2056 \\
 & Outpaint & \cellcolor{datasetBestDeep!76!datasetBestLight}\textbf{0.1903} & \cellcolor{datasetSecondDeep!86!datasetSecondLight}\underline{0.1382} & \cellcolor{datasetSecondDeep!47!datasetSecondLight}\underline{0.3340} & \cellcolor{datasetSecondDeep!96!datasetSecondLight}\underline{0.0902} & \cellcolor{datasetWorstDeep!2!datasetWorstLight}0.0776 & \cellcolor{datasetWorstDeep!5!datasetWorstLight}0.0946 & \cellcolor{datasetSecondDeep!79!datasetSecondLight}\underline{0.1724} \\
 & \textit{Outpaint + Select} & \cellcolor{datasetSecondDeep!75!datasetSecondLight}\underline{0.1929} & \cellcolor{datasetBestDeep!88!datasetBestLight}\textbf{0.1287} & \cellcolor{datasetBestDeep!60!datasetBestLight}\textbf{0.2684} & \cellcolor{datasetBestDeep!96!datasetBestLight}\textbf{0.0873} & \cellcolor{datasetSecondDeep!99!datasetSecondLight}\underline{0.0738} & \cellcolor{datasetSecondDeep!95!datasetSecondLight}\underline{0.0938} & \cellcolor{datasetBestDeep!83!datasetBestLight}\textbf{0.1555} \\
\midrule
\multirow{3}{*}{MoGe-2} & Query-only & \cellcolor{datasetWorstDeep!28!datasetWorstLight}0.2091 & \cellcolor{datasetSecondDeep!91!datasetSecondLight}\underline{0.1142} & \cellcolor{datasetWorstDeep!69!datasetWorstLight}0.4192 & \cellcolor{datasetWorstDeep!8!datasetWorstLight}0.1105 & \cellcolor{datasetBestDeep!100!datasetBestLight}\textbf{0.0683} & \cellcolor{datasetWorstDeep!8!datasetWorstLight}0.1095 & \cellcolor{datasetWorstDeep!25!datasetWorstLight}0.1954 \\
 & Outpaint & \cellcolor{datasetSecondDeep!74!datasetSecondLight}\underline{0.2018} & \cellcolor{datasetBestDeep!93!datasetBestLight}\textbf{0.1056} & \cellcolor{datasetSecondDeep!37!datasetSecondLight}\underline{0.3863} & \cellcolor{datasetSecondDeep!94!datasetSecondLight}\underline{0.0991} & \cellcolor{datasetWorstDeep!3!datasetWorstLight}0.0824 & \cellcolor{datasetBestDeep!94!datasetBestLight}\textbf{0.1003} & \cellcolor{datasetSecondDeep!77!datasetSecondLight}\underline{0.1854} \\
 & \textit{Outpaint + Select} & \cellcolor{datasetBestDeep!74!datasetBestLight}\textbf{0.2015} & \cellcolor{datasetWorstDeep!9!datasetWorstLight}0.1144 & \cellcolor{datasetBestDeep!57!datasetBestLight}\textbf{0.2849} & \cellcolor{datasetBestDeep!95!datasetBestLight}\textbf{0.0941} & \cellcolor{datasetSecondDeep!98!datasetSecondLight}\underline{0.0776} & \cellcolor{datasetSecondDeep!93!datasetSecondLight}\underline{0.1033} & \cellcolor{datasetBestDeep!82!datasetBestLight}\textbf{0.1616} \\
\midrule
\multirow{3}{*}{UniK3D (ViT-L)} & Query-only & \cellcolor{datasetWorstDeep!73!datasetWorstLight}0.4357 & \cellcolor{datasetBestDeep!90!datasetBestLight}\textbf{0.1186} & \cellcolor{datasetSecondDeep!37!datasetSecondLight}\underline{0.3882} & \cellcolor{datasetWorstDeep!12!datasetWorstLight}0.1274 & \cellcolor{datasetBestDeep!97!datasetBestLight}\textbf{0.0829} & \cellcolor{datasetBestDeep!96!datasetBestLight}\textbf{0.0903} & \cellcolor{datasetWorstDeep!35!datasetWorstLight}0.2457 \\
 & Outpaint & \cellcolor{datasetSecondDeep!45!datasetSecondLight}\underline{0.3455} & \cellcolor{datasetWorstDeep!15!datasetWorstLight}0.1445 & \cellcolor{datasetWorstDeep!75!datasetWorstLight}0.4450 & \cellcolor{datasetBestDeep!99!datasetBestLight}\textbf{0.0730} & \cellcolor{datasetWorstDeep!6!datasetWorstLight}0.0963 & \cellcolor{datasetSecondDeep!88!datasetSecondLight}\underline{0.1279} & \cellcolor{datasetSecondDeep!67!datasetSecondLight}\underline{0.2349} \\
 & \textit{Outpaint + Select} & \cellcolor{datasetBestDeep!58!datasetBestLight}\textbf{0.2830} & \cellcolor{datasetSecondDeep!86!datasetSecondLight}\underline{0.1390} & \cellcolor{datasetBestDeep!57!datasetBestLight}\textbf{0.2865} & \cellcolor{datasetSecondDeep!98!datasetSecondLight}\underline{0.0779} & \cellcolor{datasetSecondDeep!95!datasetSecondLight}\underline{0.0958} & \cellcolor{datasetWorstDeep!13!datasetWorstLight}0.1316 & \cellcolor{datasetBestDeep!77!datasetBestLight}\textbf{0.1850} \\
\midrule
\multirow{3}{*}{Depth Pro} & Query-only & \cellcolor{datasetWorstDeep!51!datasetWorstLight}0.3277 & \cellcolor{datasetSecondDeep!58!datasetSecondLight}\underline{0.2784} & \cellcolor{datasetWorstDeep!45!datasetWorstLight}0.2941 & \cellcolor{datasetWorstDeep!10!datasetWorstLight}0.1172 & \cellcolor{datasetSecondDeep!93!datasetSecondLight}\underline{0.1059} & \cellcolor{datasetBestDeep!88!datasetBestLight}\textbf{0.1294} & \cellcolor{datasetWorstDeep!31!datasetWorstLight}0.2248 \\
 & Outpaint & \cellcolor{datasetSecondDeep!52!datasetSecondLight}\underline{0.3128} & \cellcolor{datasetWorstDeep!50!datasetWorstLight}0.3224 & \cellcolor{datasetSecondDeep!58!datasetSecondLight}\underline{0.2791} & \cellcolor{datasetSecondDeep!91!datasetSecondLight}\underline{0.1161} & \cellcolor{datasetBestDeep!93!datasetBestLight}\textbf{0.1045} & \cellcolor{datasetWorstDeep!13!datasetWorstLight}0.1356 & \cellcolor{datasetSecondDeep!69!datasetSecondLight}\underline{0.2236} \\
 & \textit{Outpaint + Select} & \cellcolor{datasetBestDeep!55!datasetBestLight}\textbf{0.2945} & \cellcolor{datasetBestDeep!58!datasetBestLight}\textbf{0.2784} & \cellcolor{datasetBestDeep!72!datasetBestLight}\textbf{0.2102} & \cellcolor{datasetBestDeep!91!datasetBestLight}\textbf{0.1157} & \cellcolor{datasetWorstDeep!7!datasetWorstLight}0.1060 & \cellcolor{datasetSecondDeep!87!datasetSecondLight}\underline{0.1349} & \cellcolor{datasetBestDeep!74!datasetBestLight}\textbf{0.1981} \\
\midrule
\multirow{3}{*}{UniDepth V2} & Query-only & \cellcolor{datasetWorstDeep!91!datasetWorstLight}0.5265 & \cellcolor{datasetSecondDeep!85!datasetSecondLight}\underline{0.1431} & \cellcolor{datasetSecondDeep!31!datasetSecondLight}\underline{0.4192} & \cellcolor{datasetWorstDeep!8!datasetWorstLight}0.1076 & \cellcolor{datasetSecondDeep!93!datasetSecondLight}\underline{0.1014} & \cellcolor{datasetBestDeep!95!datasetBestLight}\textbf{0.0959} & \cellcolor{datasetSecondDeep!59!datasetSecondLight}\underline{0.2765} \\
 & Outpaint & \cellcolor{datasetSecondDeep!22!datasetSecondLight}\underline{0.4611} & \cellcolor{datasetWorstDeep!20!datasetWorstLight}0.1691 & \cellcolor{datasetWorstDeep!85!datasetWorstLight}0.4958 & \cellcolor{datasetBestDeep!99!datasetBestLight}\textbf{0.0710} & \cellcolor{datasetWorstDeep!7!datasetWorstLight}0.1047 & \cellcolor{datasetSecondDeep!91!datasetSecondLight}\underline{0.1138} & \cellcolor{datasetWorstDeep!41!datasetWorstLight}0.2768 \\
 & \textit{Outpaint + Select} & \cellcolor{datasetBestDeep!35!datasetBestLight}\textbf{0.3970} & \cellcolor{datasetBestDeep!86!datasetBestLight}\textbf{0.1411} & \cellcolor{datasetBestDeep!48!datasetBestLight}\textbf{0.3302} & \cellcolor{datasetSecondDeep!99!datasetSecondLight}\underline{0.0755} & \cellcolor{datasetBestDeep!96!datasetBestLight}\textbf{0.0872} & \cellcolor{datasetWorstDeep!11!datasetWorstLight}0.1232 & \cellcolor{datasetBestDeep!70!datasetBestLight}\textbf{0.2186} \\
\bottomrule
\end{tabular*}
\end{table*}
\endgroup

\clearpage
\subsection{Additional Results under AbsRel}
\label{sec:supl_absrel_results}
\label{sec:supl_absrel_ablation}

\Cref{tab:supl_reference_bank_absrel} reports AbsRel for the crop
results in \cref{tab:reference_banks}. \Cref{fig:supl_context_absrel} reports
AbsRel for the same-canvas controls in \cref{fig:ablation_context} (bottom).
\Cref{tab:supl_reference_strategy_absrel} reports AbsRel for
guided selection and both direct rescaling strategies in \cref{tab:ablation}.

\bigskip
\begin{suppdisplay}
\begingroup
\definecolor{bankAbsBase}{HTML}{E2E2E2}
\definecolor{bankAbsGreenLight}{HTML}{D9EED8}
\definecolor{bankAbsGreenDeep}{HTML}{86C995}
\definecolor{bankAbsRedLight}{HTML}{F3D8D6}
\definecolor{bankAbsRedDeep}{HTML}{D16A78}
\definecolor{bankAbsNear}{HTML}{F1F2D2}
\definecolor{bankAbsBlueNear}{HTML}{DDE7F5}
\begin{table*}[tp]
\subsubsection{Reference-Bank Composition}
\label{sec:supl_bank_absrel}
\centering
\caption{\textbf{Reference-bank composition evaluated with AbsRel.}
We evaluate 2,635 non-DIODE crops. Outpaint uses seed~0.
\textcolor{black!45}{Gray} denotes Query-only;
\textcolor{bankAbsGreenDeep!75!black}{green} and
\textcolor{bankAbsRedDeep!75!black}{red} mark lower and higher AbsRel
relative to Query-only, respectively, with darker shades indicating larger changes.
Pale \textcolor{bankAbsBlueNear!60!blue}{blue} and \textcolor{bankAbsNear!60!black}{yellow} mark marginal reductions and increases of at most $0.01$.
\textbf{Bold} marks the lowest AbsRel within \mbox{each model and camera setting.}}
\label{tab:supl_reference_bank_absrel}
\small
\setlength{\tabcolsep}{3pt}
\renewcommand{\arraystretch}{1.12}
\resizebox{\linewidth}{!}{%
\begin{tabular}{@{}l*{10}{r}@{}}
\toprule
\multicolumn{1}{c}{AbsRel\textcolor{ForestGreen}{$\downarrow$}}
& \multicolumn{5}{c}{\textit{w/o query intrinsics}}
& \multicolumn{5}{c}{\textit{w/ query intrinsics}} \\
\cmidrule(lr){2-6}\cmidrule(l){7-11}
Model & Query-only & Outpaint & Mixed & Cross-dataset & Fixed DIODE
      & Query-only & Outpaint & Mixed & Cross-dataset & Fixed DIODE \\
\midrule
MoGe-3 (ViT-G)
& \cellcolor{bankAbsBase}0.2336
& \cellcolor{bankAbsBlueNear}0.2303
& \cellcolor{bankAbsGreenDeep!50!bankAbsGreenLight}\textbf{0.2059}
& \cellcolor{bankAbsGreenDeep!38!bankAbsGreenLight}0.2136
& \cellcolor{bankAbsGreenDeep!41!bankAbsGreenLight}0.2116
& \cellcolor{bankAbsBase}0.2377
& \cellcolor{bankAbsBlueNear}0.2308
& \cellcolor{bankAbsGreenDeep!69!bankAbsGreenLight}\textbf{0.1941}
& \cellcolor{bankAbsGreenDeep!64!bankAbsGreenLight}0.1994
& \cellcolor{bankAbsGreenDeep!68!bankAbsGreenLight}0.1957 \\
Depth Anything 3
& \cellcolor{bankAbsBase}0.2194
& \cellcolor{bankAbsGreenDeep!62!bankAbsGreenLight}0.1997
& \cellcolor{bankAbsGreenDeep!76!bankAbsGreenLight}\textbf{0.1692}
& \cellcolor{bankAbsGreenDeep!59!bankAbsGreenLight}0.1848
& \cellcolor{bankAbsGreenDeep!57!bankAbsGreenLight}0.1869
& \cellcolor{bankAbsBase}0.2039
& \cellcolor{bankAbsGreenDeep!79!bankAbsGreenLight}0.1672
& \cellcolor{bankAbsGreenDeep!84!bankAbsGreenLight}\textbf{0.1446}
& \cellcolor{bankAbsGreenDeep!73!bankAbsGreenLight}0.1563
& \cellcolor{bankAbsGreenDeep!73!bankAbsGreenLight}0.1570 \\
MoGe-2
& \cellcolor{bankAbsBase}0.2024
& \cellcolor{bankAbsBlueNear}0.1977
& \cellcolor{bankAbsGreenDeep!46!bankAbsGreenLight}\textbf{0.1775}
& \cellcolor{bankAbsGreenDeep!34!bankAbsGreenLight}0.1843
& \cellcolor{bankAbsGreenDeep!38!bankAbsGreenLight}0.1825
& \cellcolor{bankAbsBase}0.1914
& \cellcolor{bankAbsGreenDeep!50!bankAbsGreenLight}0.1806
& \cellcolor{bankAbsGreenDeep!67!bankAbsGreenLight}\textbf{0.1499}
& \cellcolor{bankAbsGreenDeep!58!bankAbsGreenLight}0.1577
& \cellcolor{bankAbsGreenDeep!59!bankAbsGreenLight}0.1572 \\
UniK3D (ViT-L)
& \cellcolor{bankAbsBase}0.1953
& \cellcolor{bankAbsNear}0.2043
& \cellcolor{bankAbsGreenDeep!50!bankAbsGreenLight}\textbf{0.1845}
& \cellcolor{bankAbsNear}0.1982
& \cellcolor{bankAbsNear}0.1968
& \cellcolor{bankAbsBase}0.1901
& \cellcolor{bankAbsRedDeep!52!bankAbsRedLight}0.2026
& \cellcolor{bankAbsGreenDeep!58!bankAbsGreenLight}\textbf{0.1563}
& \cellcolor{bankAbsNear}0.1925
& \cellcolor{bankAbsBlueNear}0.1898 \\
Depth Pro
& \cellcolor{bankAbsBase}\textbf{0.2220}
& \cellcolor{bankAbsRedDeep!100!bankAbsRedLight}0.3137
& \cellcolor{bankAbsRedDeep!95!bankAbsRedLight}0.2800
& \cellcolor{bankAbsRedDeep!100!bankAbsRedLight}0.3014
& \cellcolor{bankAbsRedDeep!100!bankAbsRedLight}0.3011
& \cellcolor{bankAbsBase}0.1947
& \cellcolor{bankAbsNear}0.1975
& \cellcolor{bankAbsGreenDeep!46!bankAbsGreenLight}0.1698
& \cellcolor{bankAbsGreenDeep!45!bankAbsGreenLight}0.1707
& \cellcolor{bankAbsGreenDeep!48!bankAbsGreenLight}\textbf{0.1687} \\
UniDepth V2
& \cellcolor{bankAbsBase}0.2150
& \cellcolor{bankAbsRedDeep!49!bankAbsRedLight}0.2253
& \cellcolor{bankAbsGreenDeep!54!bankAbsGreenLight}\textbf{0.2011}
& \cellcolor{bankAbsNear}0.2176
& \cellcolor{bankAbsNear}0.2185
& \cellcolor{bankAbsBase}0.2034
& \cellcolor{bankAbsRedDeep!61!bankAbsRedLight}0.2228
& \cellcolor{bankAbsGreenDeep!79!bankAbsGreenLight}\textbf{0.1664}
& \cellcolor{bankAbsNear}0.2085
& \cellcolor{bankAbsNear}0.2129 \\
\bottomrule
\end{tabular}%
}
\end{table*}
\endgroup

\end{suppdisplay}
\bigskip
\begin{suppdisplay}
\begin{figure*}[tp]
    \subsubsection{Context Content and Candidate Potential}
    \label{sec:supl_context_absrel}
    \centering
    \includegraphics[width=\linewidth]{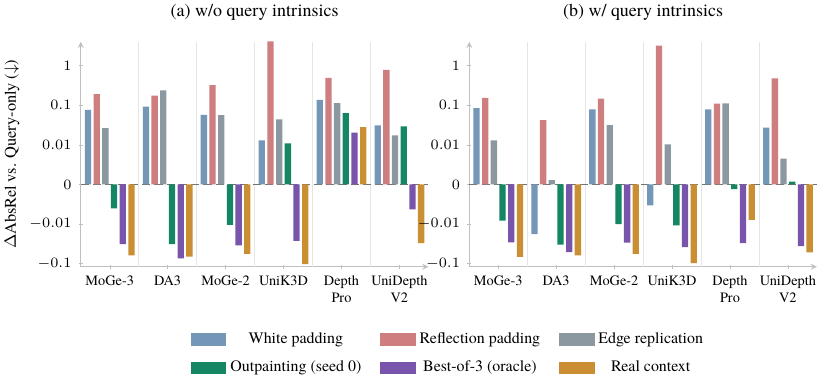}
    \caption{\textbf{Context content and candidate potential (AbsRel).}
    Bars show changes from Query-only; negative is better.
    \textcolor[HTML]{7497B7}{Blue},
    \textcolor[HTML]{CF7E80}{red}, and \textcolor[HTML]{8C98A0}{gray}
    denote white padding, reflection padding, and edge replication;
    \textcolor[HTML]{148663}{green}, \textcolor[HTML]{7954AB}{purple}, and
    \textcolor[HTML]{C98F32}{orange} denote fixed outpainting (seed~0),
    the Best-of-3 oracle (chosen by $\delta_1$), and real context.
    Panels (a)/(b) use unknown/known
    query intrinsics and symmetric-log y-axes.}
    \label{fig:supl_context_absrel}
\end{figure*}

\end{suppdisplay}
\clearpage
\begin{suppdisplay}
\begingroup
\definecolor{strategyAbsBase}{HTML}{E2E2E2}
\definecolor{strategyAbsBlue}{HTML}{DDE7F5}
\definecolor{strategyAbsYellow}{HTML}{F1F2D2}
\definecolor{strategyAbsGreenLight}{HTML}{D9EED8}
\definecolor{strategyAbsGreenDeep}{HTML}{86C995}
\definecolor{strategyAbsRedLight}{HTML}{F3D8D6}
\definecolor{strategyAbsRedDeep}{HTML}{D16A78}
\begin{table*}[tp]
\subsubsection{Selection versus Direct Rescaling}
\label{sec:supl_reference_strategy_absrel}
\centering
\caption{\textbf{Guided selection versus direct rescaling under AbsRel.}
All entries report AbsRel\textcolor{ForestGreen}{$\downarrow$}.
Both panels use the same 2,635 non-DIODE queries.
In (a), \textcolor{black!45}{gray} denotes Query-only.
\textcolor{strategyAbsGreenDeep!75!black}{Green} and
\textcolor{strategyAbsRedDeep!75!black}{red} indicate decreases and increases
relative to Query-only, with darker shades indicating larger changes.
Pale \textcolor{cvprblue}{blue} and
\textcolor{strategyAbsYellow!60!black}{yellow} mark decreases and increases
of at most $0.01$, respectively. \textbf{Bold} and \underline{underlining}
mark the lower and higher AbsRel between the two strategies within each
model, \mbox{reference bank, and camera setting.}}
\label{tab:supl_reference_strategy_absrel}
\fontsize{8.5}{10.2}\selectfont
\setlength{\tabcolsep}{1pt}
\renewcommand{\arraystretch}{1.02}
\setlength{\aboverulesep}{1pt}
\setlength{\belowrulesep}{1.5pt}
\textbf{(a) Guided selection and direct rescaling of Query-only predictions}\par\smallskip
\begin{tabularx}{\linewidth}{@{}l@{\hspace{5pt}}*{7}{>{\centering\arraybackslash}X}@{\hspace{8pt}}*{7}{>{\centering\arraybackslash}X}@{}}
\toprule
& \multicolumn{7}{c}{\textbf{Without query intrinsics}}
& \multicolumn{7}{c}{\textbf{With query intrinsics}} \\
\cmidrule(lr){2-8}\cmidrule(lr){9-15}
\multirow{2}{*}{Model} & \multirow{2}{*}{\shortstack{Query-\\only}}
& \multicolumn{3}{c}{Guided selection} & \multicolumn{3}{c}{Direct rescaling}
& \multirow{2}{*}{\shortstack{Query-\\only}}
& \multicolumn{3}{c}{Guided selection} & \multicolumn{3}{c}{Direct rescaling} \\
\cmidrule(lr){3-5}\cmidrule(lr){6-8}\cmidrule(lr){10-12}\cmidrule(lr){13-15}
& & Mixed & \shortstack{Cross-\\dataset} & \shortstack{Fixed\\DIODE}
& Mixed & \shortstack{Cross-\\dataset} & \shortstack{Fixed\\DIODE}
& & Mixed & \shortstack{Cross-\\dataset} & \shortstack{Fixed\\DIODE}
& Mixed & \shortstack{Cross-\\dataset} & \shortstack{Fixed\\DIODE} \\
\midrule
MoGe-3 (ViT-G) & \cellcolor{strategyAbsBase}0.2336 & \cellcolor{strategyAbsGreenDeep!33!strategyAbsGreenLight}\underline{0.2059} & \cellcolor{strategyAbsGreenDeep!28!strategyAbsGreenLight}\textbf{0.2136} & \cellcolor{strategyAbsGreenDeep!30!strategyAbsGreenLight}\textbf{0.2116} & \cellcolor{strategyAbsGreenDeep!35!strategyAbsGreenLight}\textbf{0.2031} & \cellcolor{strategyAbsRedDeep!40!strategyAbsRedLight}\underline{0.2734} & \cellcolor{strategyAbsRedDeep!48!strategyAbsRedLight}\underline{0.2910}
    & \cellcolor{strategyAbsBase}0.2377 & \cellcolor{strategyAbsGreenDeep!42!strategyAbsGreenLight}\underline{0.1941} & \cellcolor{strategyAbsGreenDeep!39!strategyAbsGreenLight}\textbf{0.1994} & \cellcolor{strategyAbsGreenDeep!41!strategyAbsGreenLight}\textbf{0.1957} & \cellcolor{strategyAbsGreenDeep!57!strategyAbsGreenLight}\textbf{0.1578} & \cellcolor{strategyAbsGreenDeep!34!strategyAbsGreenLight}\underline{0.2089} & \cellcolor{strategyAbsGreenDeep!30!strategyAbsGreenLight}\underline{0.2151} \\
Depth Anything 3 & \cellcolor{strategyAbsBase}0.2194 & \cellcolor{strategyAbsGreenDeep!45!strategyAbsGreenLight}\textbf{0.1692} & \cellcolor{strategyAbsGreenDeep!37!strategyAbsGreenLight}\textbf{0.1848} & \cellcolor{strategyAbsGreenDeep!36!strategyAbsGreenLight}\textbf{0.1869} & \cellcolor{strategyAbsRedDeep!21!strategyAbsRedLight}\underline{0.2309} & \cellcolor{strategyAbsRedDeep!35!strategyAbsRedLight}\underline{0.2509} & \cellcolor{strategyAbsRedDeep!53!strategyAbsRedLight}\underline{0.2896}
    & \cellcolor{strategyAbsBase}0.2039 & \cellcolor{strategyAbsGreenDeep!49!strategyAbsGreenLight}\underline{0.1446} & \cellcolor{strategyAbsGreenDeep!44!strategyAbsGreenLight}\textbf{0.1563} & \cellcolor{strategyAbsGreenDeep!43!strategyAbsGreenLight}\textbf{0.1570} & \cellcolor{strategyAbsGreenDeep!51!strategyAbsGreenLight}\textbf{0.1378} & \cellcolor{strategyAbsBlue}\underline{0.1951} & \cellcolor{strategyAbsRedDeep!22!strategyAbsRedLight}\underline{0.2159} \\
MoGe-2 & \cellcolor{strategyAbsBase}0.2024 & \cellcolor{strategyAbsGreenDeep!32!strategyAbsGreenLight}\textbf{0.1775} & \cellcolor{strategyAbsGreenDeep!27!strategyAbsGreenLight}\textbf{0.1843} & \cellcolor{strategyAbsGreenDeep!28!strategyAbsGreenLight}\textbf{0.1825} & \cellcolor{strategyAbsGreenDeep!24!strategyAbsGreenLight}\underline{0.1883} & \cellcolor{strategyAbsRedDeep!44!strategyAbsRedLight}\underline{0.2506} & \cellcolor{strategyAbsRedDeep!47!strategyAbsRedLight}\underline{0.2588}
    & \cellcolor{strategyAbsBase}0.1914 & \cellcolor{strategyAbsGreenDeep!41!strategyAbsGreenLight}\textbf{0.1499} & \cellcolor{strategyAbsGreenDeep!37!strategyAbsGreenLight}\textbf{0.1577} & \cellcolor{strategyAbsGreenDeep!37!strategyAbsGreenLight}\textbf{0.1572} & \cellcolor{strategyAbsGreenDeep!40!strategyAbsGreenLight}\underline{0.1519} & \cellcolor{strategyAbsRedDeep!30!strategyAbsRedLight}\underline{0.2134} & \cellcolor{strategyAbsRedDeep!29!strategyAbsRedLight}\underline{0.2130} \\
UniK3D (ViT-L) & \cellcolor{strategyAbsBase}0.1953 & \cellcolor{strategyAbsGreenDeep!33!strategyAbsGreenLight}\underline{0.1845} & \cellcolor{strategyAbsYellow}\textbf{0.1982} & \cellcolor{strategyAbsYellow}\textbf{0.1968} & \cellcolor{strategyAbsGreenDeep!40!strategyAbsGreenLight}\textbf{0.1554} & \cellcolor{strategyAbsRedDeep!60!strategyAbsRedLight}\underline{0.2653} & \cellcolor{strategyAbsRedDeep!61!strategyAbsRedLight}\underline{0.2873}
    & \cellcolor{strategyAbsBase}0.1901 & \cellcolor{strategyAbsGreenDeep!37!strategyAbsGreenLight}\underline{0.1563} & \cellcolor{strategyAbsYellow}\textbf{0.1925} & \cellcolor{strategyAbsBlue}\textbf{0.1898} & \cellcolor{strategyAbsGreenDeep!47!strategyAbsGreenLight}\textbf{0.1344} & \cellcolor{strategyAbsRedDeep!53!strategyAbsRedLight}\underline{0.2607} & \cellcolor{strategyAbsRedDeep!62!strategyAbsRedLight}\underline{0.2857} \\
Depth Pro & \cellcolor{strategyAbsBase}0.2220 & \cellcolor{strategyAbsRedDeep!56!strategyAbsRedLight}\underline{0.2800} & \cellcolor{strategyAbsRedDeep!63!strategyAbsRedLight}\textbf{0.3014} & \cellcolor{strategyAbsRedDeep!63!strategyAbsRedLight}\textbf{0.3011} & \cellcolor{strategyAbsBlue}\textbf{0.2216} & \cellcolor{strategyAbsRedDeep!76!strategyAbsRedLight}\underline{0.3646} & \cellcolor{strategyAbsRedDeep!57!strategyAbsRedLight}\underline{0.3035}
    & \cellcolor{strategyAbsBase}0.1947 & \cellcolor{strategyAbsGreenDeep!32!strategyAbsGreenLight}\textbf{0.1698} & \cellcolor{strategyAbsGreenDeep!31!strategyAbsGreenLight}\textbf{0.1707} & \cellcolor{strategyAbsGreenDeep!32!strategyAbsGreenLight}\textbf{0.1687} & \cellcolor{strategyAbsGreenDeep!27!strategyAbsGreenLight}\underline{0.1767} & \cellcolor{strategyAbsRedDeep!93!strategyAbsRedLight}\underline{0.4112} & \cellcolor{strategyAbsRedDeep!61!strategyAbsRedLight}\underline{0.2875} \\
UniDepth V2 & \cellcolor{strategyAbsBase}0.2150 & \cellcolor{strategyAbsGreenDeep!35!strategyAbsGreenLight}\underline{0.2011} & \cellcolor{strategyAbsYellow}\textbf{0.2176} & \cellcolor{strategyAbsYellow}\textbf{0.2185} & \cellcolor{strategyAbsGreenDeep!46!strategyAbsGreenLight}\textbf{0.1623} & \cellcolor{strategyAbsRedDeep!53!strategyAbsRedLight}\underline{0.2865} & \cellcolor{strategyAbsRedDeep!66!strategyAbsRedLight}\underline{0.3252}
    & \cellcolor{strategyAbsBase}0.2034 & \cellcolor{strategyAbsGreenDeep!48!strategyAbsGreenLight}\underline{0.1664} & \cellcolor{strategyAbsYellow}\textbf{0.2085} & \cellcolor{strategyAbsYellow}\textbf{0.2129} & \cellcolor{strategyAbsGreenDeep!58!strategyAbsGreenLight}\textbf{0.1379} & \cellcolor{strategyAbsRedDeep!63!strategyAbsRedLight}\underline{0.2838} & \cellcolor{strategyAbsRedDeep!73!strategyAbsRedLight}\underline{0.3215} \\
\bottomrule
\end{tabularx}
\par\smallskip
\textbf{(b) Direct rescaling of seed-0 outpainted predictions}\par\smallskip
\begin{tabularx}{0.9\linewidth}{@{}l@{\hspace{5pt}}*{3}{>{\centering\arraybackslash}X}@{\hspace{8pt}}*{3}{>{\centering\arraybackslash}X}@{}}
\toprule
& \multicolumn{3}{c}{\textbf{Without query intrinsics}}
& \multicolumn{3}{c}{\textbf{With query intrinsics}} \\
\cmidrule(lr){2-4}\cmidrule(lr){5-7}
Model & Mixed & Cross-dataset & Fixed DIODE & Mixed & Cross-dataset & Fixed DIODE \\
\midrule
MoGe-3 (ViT-G)   & 0.1789 & 0.2351 & 0.2433 & 0.1591 & 0.2126 & 0.2166 \\
Depth Anything 3 & 0.1763 & 0.2046 & 0.2398 & 0.1343 & 0.1870 & 0.2082 \\
MoGe-2           & 0.1809 & 0.2307 & 0.2248 & 0.1555 & 0.2158 & 0.2131 \\
UniK3D (ViT-L)   & 0.1585 & 0.2770 & 0.3035 & 0.1723 & 0.2754 & 0.3013 \\
Depth Pro        & 0.2835 & 0.5303 & 0.3798 & 0.1915 & 0.4122 & 0.2903 \\
UniDepth V2      & 0.1635 & 0.3048 & 0.3446 & 0.1643 & 0.3137 & 0.3451 \\
\bottomrule
\end{tabularx}
\end{table*}
\endgroup

\end{suppdisplay}

\subsection{Depth Pro's Sensitivity to FOV Changes}
\label{sec:supl_full_image}

Depth Pro~\citep{bochkovskii2025depthpro} uses a multiscale ViT
encoder and a dense decoder to predict canonical inverse depth $\hat C$.
Its field-of-view (FOV) head combines features from a separate image
encoder and the depth network to estimate the horizontal FOV
$\hat\theta$. When the query focal length is unavailable, Depth Pro
converts this angle into a pixel focal length $\hat f_x$ and uses it
to recover metric depth. For an input of width $W$, with numerical
clipping omitted,
\begin{equation*}
    \hat f_x = \frac{W}{2\tan(\hat\theta/2)}, \qquad
    \hat Z(p) = \frac{\hat f_x}{W\hat C(p)}
              = \frac{1}{2\tan(\hat\theta/2)\hat C(p)}.
\end{equation*}

For a fixed inverse-depth map, underestimating the FOV scales all
depths up, and overestimating it scales them down. Because all pixels
share this scale factor, absolute depth is highly sensitive to the
accuracy of the FOV estimate. Outpainting changes
both the image composition and the fraction of the network input
occupied by the original query. Both branches can respond to these
changes. Without known intrinsics, the input width cancels in the
depth conversion, and metric depth depends on how the two predictions
change together.

\medskip
\begin{suppdisplay}
\begingroup
\begin{table*}[tp]
    \centering
    \definecolor{fullImageBestLight}{HTML}{E0F2DF}
    \definecolor{fullImageBestDeep}{HTML}{87C995}
    \definecolor{fullImageSecondLight}{HTML}{FFF4C8}
    \definecolor{fullImageSecondDeep}{HTML}{DCEBB5}
    \definecolor{fullImageWorstLight}{HTML}{FBE1DD}
    \definecolor{fullImageWorstDeep}{HTML}{EBA2A2}
    \caption{\textbf{Metric depth estimation with full-image queries.}
    $\delta_1$ is reported in percent.
    \textcolor{fullImageBestDeep!75!black}{Green},
    \textcolor{fullImageSecondDeep!65!black}{yellow-green}, and
    \textcolor{fullImageWorstDeep!75!black}{red} denote the best,
    second-best, and worst results within each model, camera setting,
    and metric; shading reflects absolute metric quality within each
    camera setting and metric. \textbf{Bold} and \underline{underlined}
    entries mark the best and second-best results.}
    \label{tab:supl_full_image}
    \small
    \setlength{\tabcolsep}{2pt}
    \renewcommand{\arraystretch}{1.04}
    \setlength{\aboverulesep}{1.2pt}
    \setlength{\belowrulesep}{1.5pt}
    \color{black}
    \begin{tabularx}{\linewidth}{@{}l@{\hspace{5pt}}*{6}{>{\centering\arraybackslash}X}@{\hspace{8pt}}*{6}{>{\centering\arraybackslash}X}@{}}
    \toprule
    & \multicolumn{6}{c}{\textbf{Without query intrinsics}}
    & \multicolumn{6}{c}{\textbf{With query intrinsics}} \\
    \cmidrule(lr){2-7}\cmidrule(lr){8-13}
    & \multicolumn{2}{c}{Query-only}
    & \multicolumn{2}{c}{Outpaint (seed 0)}
    & \multicolumn{2}{c}{Outpaint + Select}
    & \multicolumn{2}{c}{Query-only}
    & \multicolumn{2}{c}{Outpaint (seed 0)}
    & \multicolumn{2}{c}{Outpaint + Select} \\
    \cmidrule(lr){2-3}\cmidrule(lr){4-5}\cmidrule(lr){6-7}
    \cmidrule(lr){8-9}\cmidrule(lr){10-11}\cmidrule(lr){12-13}
    Model & $\delta_1$ (\%)\textcolor{ForestGreen}{$\uparrow$} & AbsRel\textcolor{ForestGreen}{$\downarrow$}
          & $\delta_1$ (\%)\textcolor{ForestGreen}{$\uparrow$} & AbsRel\textcolor{ForestGreen}{$\downarrow$}
          & $\delta_1$ (\%)\textcolor{ForestGreen}{$\uparrow$} & AbsRel\textcolor{ForestGreen}{$\downarrow$}
          & $\delta_1$ (\%)\textcolor{ForestGreen}{$\uparrow$} & AbsRel\textcolor{ForestGreen}{$\downarrow$}
          & $\delta_1$ (\%)\textcolor{ForestGreen}{$\uparrow$} & AbsRel\textcolor{ForestGreen}{$\downarrow$}
          & $\delta_1$ (\%)\textcolor{ForestGreen}{$\uparrow$} & AbsRel\textcolor{ForestGreen}{$\downarrow$} \\
    \midrule
    MoGe-3 (ViT-G) & \cellcolor{fullImageWorstDeep!24!fullImageWorstLight}79.63 & \cellcolor{fullImageSecondDeep!87!fullImageSecondLight}\underline{0.1638} & \cellcolor{fullImageSecondDeep!97!fullImageSecondLight}\underline{84.77} & \cellcolor{fullImageWorstDeep!15!fullImageWorstLight}0.1661 & \cellcolor{fullImageBestDeep!100!fullImageBestLight}\textbf{85.40} & \cellcolor{fullImageBestDeep!90!fullImageBestLight}\textbf{0.1599}
        & \cellcolor{fullImageWorstDeep!13!fullImageWorstLight}84.83 & \cellcolor{fullImageSecondDeep!59!fullImageSecondLight}\underline{0.1630} & \cellcolor{fullImageSecondDeep!92!fullImageSecondLight}\underline{85.81} & \cellcolor{fullImageWorstDeep!46!fullImageWorstLight}0.1681 & \cellcolor{fullImageBestDeep!95!fullImageBestLight}\textbf{86.53} & \cellcolor{fullImageBestDeep!68!fullImageBestLight}\textbf{0.1528} \\
    DA3 & \cellcolor{fullImageWorstDeep!51!fullImageWorstLight}73.06 & \cellcolor{fullImageWorstDeep!12!fullImageWorstLight}0.1619 & \cellcolor{fullImageSecondDeep!60!fullImageSecondLight}\underline{75.69} & \cellcolor{fullImageSecondDeep!89!fullImageSecondLight}\underline{0.1612} & \cellcolor{fullImageBestDeep!72!fullImageBestLight}\textbf{78.67} & \cellcolor{fullImageBestDeep!98!fullImageBestLight}\textbf{0.1491}
        & \cellcolor{fullImageWorstDeep!16!fullImageWorstLight}84.17 & \cellcolor{fullImageWorstDeep!14!fullImageWorstLight}0.1337 & \cellcolor{fullImageSecondDeep!89!fullImageSecondLight}\underline{85.21} & \cellcolor{fullImageSecondDeep!97!fullImageSecondLight}\underline{0.1218} & \cellcolor{fullImageBestDeep!96!fullImageBestLight}\textbf{86.65} & \cellcolor{fullImageBestDeep!100!fullImageBestLight}\textbf{0.1181} \\
    MoGe-2 & \cellcolor{fullImageWorstDeep!29!fullImageWorstLight}78.35 & \cellcolor{fullImageWorstDeep!8!fullImageWorstLight}0.1570 & \cellcolor{fullImageSecondDeep!95!fullImageSecondLight}\underline{84.07} & \cellcolor{fullImageSecondDeep!97!fullImageSecondLight}\underline{0.1503} & \cellcolor{fullImageBestDeep!97!fullImageBestLight}\textbf{84.64} & \cellcolor{fullImageBestDeep!100!fullImageBestLight}\textbf{0.1458}
        & \cellcolor{fullImageWorstDeep!4!fullImageWorstLight}86.77 & \cellcolor{fullImageWorstDeep!24!fullImageWorstLight}0.1441 & \cellcolor{fullImageSecondDeep!99!fullImageSecondLight}\underline{87.36} & \cellcolor{fullImageSecondDeep!79!fullImageSecondLight}\underline{0.1408} & \cellcolor{fullImageBestDeep!100!fullImageBestLight}\textbf{87.57} & \cellcolor{fullImageBestDeep!86!fullImageBestLight}\textbf{0.1335} \\
    UniK3D (ViT-L) & \cellcolor{fullImageWorstDeep!19!fullImageWorstLight}80.85 & \cellcolor{fullImageBestDeep!88!fullImageBestLight}\textbf{0.1621} & \cellcolor{fullImageSecondDeep!82!fullImageSecondLight}\underline{81.03} & \cellcolor{fullImageWorstDeep!17!fullImageWorstLight}\mbox{0.1685} & \cellcolor{fullImageBestDeep!84!fullImageBestLight}\textbf{81.58} & \cellcolor{fullImageSecondDeep!86!fullImageSecondLight}\underline{0.1653}
        & \cellcolor{fullImageSecondDeep!83!fullImageSecondLight}\underline{83.94} & \cellcolor{fullImageSecondDeep!73!fullImageSecondLight}\underline{0.1478} & \cellcolor{fullImageWorstDeep!23!fullImageWorstLight}82.73 & \cellcolor{fullImageWorstDeep!36!fullImageWorstLight}0.1571 & \cellcolor{fullImageBestDeep!87!fullImageBestLight}\textbf{84.87} & \cellcolor{fullImageBestDeep!75!fullImageBestLight}\textbf{0.1454} \\
    Depth Pro & \cellcolor{fullImageBestDeep!37!fullImageBestLight}\textbf{62.09} & \cellcolor{fullImageBestDeep!31!fullImageBestLight}\textbf{0.2803} & \cellcolor{fullImageWorstDeep!100!fullImageWorstLight}\mbox{48.48} & \cellcolor{fullImageWorstDeep!100!fullImageWorstLight}\mbox{0.3410} & \cellcolor{fullImageSecondDeep!4!fullImageSecondLight}\underline{49.85} & \cellcolor{fullImageSecondDeep!5!fullImageSecondLight}\underline{0.3313}
        & \cellcolor{fullImageSecondDeep!5!fullImageSecondLight}\underline{67.69} & \cellcolor{fullImageWorstDeep!93!fullImageWorstLight}0.2197 & \cellcolor{fullImageWorstDeep!100!fullImageWorstLight}66.59 & \cellcolor{fullImageSecondDeep!10!fullImageSecondLight}\underline{0.2159} & \cellcolor{fullImageBestDeep!11!fullImageBestLight}\textbf{68.97} & \cellcolor{fullImageBestDeep!21!fullImageBestLight}\textbf{0.2045} \\
    UniDepth V2 & \cellcolor{fullImageWorstDeep!65!fullImageWorstLight}69.49 & \cellcolor{fullImageWorstDeep!85!fullImageWorstLight}0.2607 & \cellcolor{fullImageSecondDeep!42!fullImageSecondLight}\underline{71.23} & \cellcolor{fullImageSecondDeep!27!fullImageSecondLight}\underline{0.2436} & \cellcolor{fullImageBestDeep!46!fullImageBestLight}\textbf{72.24} & \cellcolor{fullImageBestDeep!35!fullImageBestLight}\textbf{0.2339}
        & \cellcolor{fullImageSecondDeep!51!fullImageSecondLight}\underline{77.37} & \cellcolor{fullImageWorstDeep!100!fullImageWorstLight}\mbox{0.2230} & \cellcolor{fullImageWorstDeep!53!fullImageWorstLight}\mbox{77.28} & \cellcolor{fullImageSecondDeep!4!fullImageSecondLight}\underline{0.2225} & \cellcolor{fullImageBestDeep!61!fullImageBestLight}\textbf{79.92} & \cellcolor{fullImageBestDeep!27!fullImageBestLight}\textbf{0.1947} \\
    \bottomrule
    \end{tabularx}
\end{table*}
\endgroup
\end{suppdisplay}

\clearpage
\subsection{Selector Gains across Reference Banks}
\label{sec:supl_selector_bank_gains}

In their foreground segmentation experiments on visual in-context
learning, \citet{zhang2023what} trained a retriever to select labeled
image--mask examples for each query based on how those examples
affected segmentation accuracy. On Pascal, supervised retrieval
improved mean intersection over union (mIoU) by 8.00 percentage
points over random example selection. The same retriever still
outperformed random selection on MSCOCO, but the gap narrowed to
3.17 points.

In ContextDepth, a reference image paired with ground-truth depth
plays a similar role. Whether the model overestimates or underestimates
depth on that image guides the choice of outpainting for the query.
\Cref{tab:supl_selector_bank_gains} uses the same 2,635 non-DIODE
cropped queries as \cref{tab:reference_banks}. We fix three candidates
per query and vary only the reference bank. The mixed bank allows
retrieval from the query dataset but excludes images from the same
scene or capture group. With this bank, selection raises $\delta_1$
and lowers AbsRel relative to a single outpainting (seed~0) in all
12 model and camera settings. The mean gain in $\delta_1$ is
2.62 percentage points. When all references come from other datasets,
AbsRel still falls in all 12 settings, but the mean gain in $\delta_1$
shrinks to 0.03 points. Some settings show a drop in $\delta_1$, usually
less than one percentage point. As in visual ICL, cross-domain
references can still help, but a bank that includes in-domain examples
gives more consistent gains.
\medskip

\begin{suppdisplay}
\begingroup
\definecolor{selectorGainBlue}{HTML}{DDE7F5}
\definecolor{selectorGainYellow}{HTML}{F1F2D2}
\definecolor{selectorGainGreenLight}{HTML}{D9EED8}
\definecolor{selectorGainGreenDeep}{HTML}{86C995}
\definecolor{selectorGainRedLight}{HTML}{F3D8D6}
\definecolor{selectorGainRedDeep}{HTML}{D16A78}
\begin{table*}[tp]
\centering
\caption{\textbf{Selector gains over fixed outpainting (seed~0) on cropped queries.}
Entries report selected scores minus seed-0 scores;
$\Delta\delta_1$ is measured in percentage points (pp).
\textcolor{selectorGainGreenDeep!75!black}{Green} and
\textcolor{selectorGainRedDeep!75!black}{red} denote gains and losses,
with darker shades indicating larger changes.
Pale \textcolor{cvprblue}{blue} and
\textcolor{selectorGainYellow!60!black}{yellow} mark gains and losses
of at most $1$ pp in $\delta_1$ or $0.01$ in AbsRel, respectively.
\textbf{Mean} is the unweighted average across the twelve model--camera settings.}
\label{tab:supl_selector_bank_gains}
\fontsize{9}{10.5}\selectfont
\setlength{\tabcolsep}{2pt}
\renewcommand{\arraystretch}{1.18}
\begin{tabularx}{\linewidth}{@{}l@{\hspace{5pt}}*{4}{>{\centering\arraybackslash}X}@{\hspace{8pt}}*{4}{>{\centering\arraybackslash}X}@{}}
\toprule
& \multicolumn{4}{c}{\textbf{Without query intrinsics}}
& \multicolumn{4}{c}{\textbf{With query intrinsics}} \\
\cmidrule(lr){2-5}\cmidrule(lr){6-9}
& \multicolumn{2}{c}{Mixed} & \multicolumn{2}{c}{Cross-dataset}
& \multicolumn{2}{c}{Mixed} & \multicolumn{2}{c}{Cross-dataset} \\
\cmidrule(lr){2-3}\cmidrule(lr){4-5}\cmidrule(lr){6-7}\cmidrule(lr){8-9}
Model & $\Delta\delta_1$ (pp)\textcolor{ForestGreen}{$\uparrow$}
      & $\Delta\mathrm{AbsRel}$\textcolor{ForestGreen}{$\downarrow$}
      & $\Delta\delta_1$ (pp)\textcolor{ForestGreen}{$\uparrow$}
      & $\Delta\mathrm{AbsRel}$\textcolor{ForestGreen}{$\downarrow$}
      & $\Delta\delta_1$ (pp)\textcolor{ForestGreen}{$\uparrow$}
      & $\Delta\mathrm{AbsRel}$\textcolor{ForestGreen}{$\downarrow$}
      & $\Delta\delta_1$ (pp)\textcolor{ForestGreen}{$\uparrow$}
      & $\Delta\mathrm{AbsRel}$\textcolor{ForestGreen}{$\downarrow$} \\
\midrule
MoGe-3 (ViT-G) & \cellcolor{selectorGainGreenDeep!64!selectorGainGreenLight}$+2.49$ & \cellcolor{selectorGainGreenDeep!66!selectorGainGreenLight}$-0.0244$ & \cellcolor{selectorGainBlue}$+0.53$ & \cellcolor{selectorGainGreenDeep!55!selectorGainGreenLight}$-0.0167$
    & \cellcolor{selectorGainGreenDeep!66!selectorGainGreenLight}$+2.70$ & \cellcolor{selectorGainGreenDeep!81!selectorGainGreenLight}$-0.0367$ & \cellcolor{selectorGainGreenDeep!52!selectorGainGreenLight}$+1.64$ & \cellcolor{selectorGainGreenDeep!75!selectorGainGreenLight}$-0.0314$ \\
DA3 & \cellcolor{selectorGainGreenDeep!100!selectorGainGreenLight}$+6.17$ & \cellcolor{selectorGainGreenDeep!74!selectorGainGreenLight}$-0.0305$ & \cellcolor{selectorGainGreenDeep!55!selectorGainGreenLight}$+1.85$ & \cellcolor{selectorGainGreenDeep!52!selectorGainGreenLight}$-0.0149$
    & \cellcolor{selectorGainGreenDeep!61!selectorGainGreenLight}$+2.31$ & \cellcolor{selectorGainGreenDeep!64!selectorGainGreenLight}$-0.0226$ & \cellcolor{selectorGainYellow}$-0.55$ & \cellcolor{selectorGainGreenDeep!44!selectorGainGreenLight}$-0.0109$ \\
MoGe-2 & \cellcolor{selectorGainGreenDeep!45!selectorGainGreenLight}$+1.27$ & \cellcolor{selectorGainGreenDeep!60!selectorGainGreenLight}$-0.0202$ & \cellcolor{selectorGainYellow}$-0.39$ & \cellcolor{selectorGainGreenDeep!49!selectorGainGreenLight}$-0.0133$
    & \cellcolor{selectorGainBlue}$+0.80$ & \cellcolor{selectorGainGreenDeep!74!selectorGainGreenLight}$-0.0306$ & \cellcolor{selectorGainYellow}$-0.44$ & \cellcolor{selectorGainGreenDeep!64!selectorGainGreenLight}$-0.0229$ \\
UniK3D (ViT-L) & \cellcolor{selectorGainGreenDeep!61!selectorGainGreenLight}$+1.74$ & \cellcolor{selectorGainGreenDeep!64!selectorGainGreenLight}$-0.0199$ & \cellcolor{selectorGainYellow}$-0.90$ & \cellcolor{selectorGainBlue}$-0.0062$
    & \cellcolor{selectorGainGreenDeep!62!selectorGainGreenLight}$+2.36$ & \cellcolor{selectorGainGreenDeep!92!selectorGainGreenLight}$-0.0463$ & \cellcolor{selectorGainRedDeep!58!selectorGainRedLight}$-2.07$ & \cellcolor{selectorGainGreenDeep!43!selectorGainGreenLight}$-0.0101$ \\
Depth Pro & \cellcolor{selectorGainGreenDeep!72!selectorGainGreenLight}$+2.69$ & \cellcolor{selectorGainGreenDeep!79!selectorGainGreenLight}$-0.0337$ & \cellcolor{selectorGainRedDeep!51!selectorGainRedLight}$-1.08$ & \cellcolor{selectorGainGreenDeep!54!selectorGainGreenLight}$-0.0123$
    & \cellcolor{selectorGainGreenDeep!67!selectorGainGreenLight}$+2.77$ & \cellcolor{selectorGainGreenDeep!71!selectorGainGreenLight}$-0.0276$ & \cellcolor{selectorGainGreenDeep!76!selectorGainGreenLight}$+3.57$ & \cellcolor{selectorGainGreenDeep!70!selectorGainGreenLight}$-0.0268$ \\
UniDepth V2 & \cellcolor{selectorGainGreenDeep!69!selectorGainGreenLight}$+2.45$ & \cellcolor{selectorGainGreenDeep!69!selectorGainGreenLight}$-0.0242$ & \cellcolor{selectorGainYellow}$-0.29$ & \cellcolor{selectorGainBlue}$-0.0078$
    & \cellcolor{selectorGainGreenDeep!82!selectorGainGreenLight}$+3.74$ & \cellcolor{selectorGainGreenDeep!97!selectorGainGreenLight}$-0.0564$ & \cellcolor{selectorGainRedDeep!58!selectorGainRedLight}$-1.50$ & \cellcolor{selectorGainGreenDeep!56!selectorGainGreenLight}$-0.0143$ \\
\midrule
\multirow{2}{*}{\textbf{Mean}} & \multicolumn{4}{c}{Mixed (both settings)}
& \multicolumn{4}{c}{Cross-dataset (both settings)} \\
& \multicolumn{2}{c}{\cellcolor{selectorGainGreenDeep!71!selectorGainGreenLight}$\mathbf{+2.62}$} & \multicolumn{2}{c}{\cellcolor{selectorGainGreenDeep!76!selectorGainGreenLight}$\mathbf{-0.0311}$} & \multicolumn{2}{c}{\cellcolor{selectorGainBlue}$\mathbf{+0.03}$} & \multicolumn{2}{c}{\cellcolor{selectorGainGreenDeep!58!selectorGainGreenLight}$\mathbf{-0.0156}$} \\
\bottomrule
\end{tabularx}
\end{table*}
\endgroup

\end{suppdisplay}
\smallskip

\subsection{Ablation of Selector Components}
\label{sec:supl_selector_components}

With the candidate pool fixed, camera matching raises $\delta_1$
and lowers AbsRel for all six models relative to random selection.
Direction filtering further lowers AbsRel for every model. Actual
reference-error signs also lower AbsRel for all six compared with signs
shuffled within each dataset (\cref{tab:supl_selector_components}).

\medskip
\begin{suppdisplay}
\begingroup
\definecolor{componentGray}{HTML}{E2E2E2}
\definecolor{componentBlue}{HTML}{DDE7F5}
\definecolor{componentYellow}{HTML}{F1F2D2}
\definecolor{componentGreenLight}{HTML}{D9EED8}
\definecolor{componentGreenDeep}{HTML}{86C995}
\definecolor{componentRedLight}{HTML}{F3D8D6}
\definecolor{componentRedDeep}{HTML}{D16A78}
\begin{table*}[tp]
\centering
\caption{\textbf{Selector component ablation without query intrinsics.}
All settings use the mixed bank and the same three-candidate pool for 3,406 cropped queries.
Camera uses camera matching; Full adds reference-error direction filtering.
Actual$-$shuffled reports actual-sign scores minus their exact expectation
under within-dataset sign permutations, preserving sign proportions and all
other selection inputs.
\textbf{Bold}/\underline{underline} mark the best/second-best of the three strategies.
\textcolor{black!45}{Gray} marks Random.
\textcolor{componentGreenDeep!75!black}{Green}/\textcolor{componentRedDeep!75!black}{red}
indicate gains/losses versus Random (strategies) or shuffled signs (sign control);
darker shades indicate larger changes. Pale
\textcolor{cvprblue}{blue}/\textcolor{componentYellow!60!black}{yellow}
mark gains/losses of at most $1$ pp in $\delta_1$ or $0.01$ in AbsRel.}
\label{tab:supl_selector_components}
\fontsize{9}{10.5}\selectfont
\setlength{\tabcolsep}{3pt}
\renewcommand{\arraystretch}{1.18}
\begin{tabular}{@{}l@{\hspace{9pt}}cc@{\hspace{8pt}}cc@{\hspace{8pt}}cc@{\hspace{10pt}}cc@{\hspace{3pt}}}
\toprule
\multirow{2}{*}{Model}
& \multicolumn{2}{c}{Random}
& \multicolumn{2}{c}{Camera}
& \multicolumn{2}{c}{Full}
& \multicolumn{2}{c}{Actual $-$ shuffled} \\
\cmidrule(lr){2-3}\cmidrule(lr){4-5}\cmidrule(lr){6-7}\cmidrule(l){8-9}
& $\delta_1$ (\%)\textcolor{ForestGreen}{$\uparrow$}
& AbsRel\textcolor{ForestGreen}{$\downarrow$}
& $\delta_1$ (\%)\textcolor{ForestGreen}{$\uparrow$}
& AbsRel\textcolor{ForestGreen}{$\downarrow$}
& $\delta_1$ (\%)\textcolor{ForestGreen}{$\uparrow$}
& AbsRel\textcolor{ForestGreen}{$\downarrow$}
& $\Delta\delta_1$ (pp)\textcolor{ForestGreen}{$\uparrow$}
& $\Delta$AbsRel\textcolor{ForestGreen}{$\downarrow$} \\
\midrule
MoGe-3 (ViT-G) & \cellcolor{componentGray}77.25 & \cellcolor{componentGray}0.2205 & \cellcolor{componentGreenDeep!61!componentGreenLight}\textbf{79.01} & \cellcolor{componentBlue}\underline{0.2179} & \cellcolor{componentGreenDeep!61!componentGreenLight}\underline{78.99} & \cellcolor{componentGreenDeep!70!componentGreenLight}\textbf{0.2038}  & \cellcolor{componentBlue}$+0.479$ & \cellcolor{componentBlue}$-0.00295$ \\
Depth Anything 3 & \cellcolor{componentGray}69.08 & \cellcolor{componentGray}0.1998 & \cellcolor{componentGreenDeep!95!componentGreenLight}\underline{73.37} & \cellcolor{componentGreenDeep!60!componentGreenLight}\underline{0.1875} & \cellcolor{componentGreenDeep!100!componentGreenLight}\textbf{73.82} & \cellcolor{componentGreenDeep!79!componentGreenLight}\textbf{0.1788}  & \cellcolor{componentBlue}$+0.453$ & \cellcolor{componentBlue}$-0.00161$ \\
MoGe-2 & \cellcolor{componentGray}77.14 & \cellcolor{componentGray}0.1949 & \cellcolor{componentGreenDeep!69!componentGreenLight}\textbf{79.42} & \cellcolor{componentBlue}\underline{0.1873} & \cellcolor{componentGreenDeep!49!componentGreenLight}\underline{78.28} & \cellcolor{componentGreenDeep!63!componentGreenLight}\textbf{0.1814}  & \cellcolor{componentYellow}$-0.006$ & \cellcolor{componentBlue}$-0.00162$ \\
UniK3D (ViT-L) & \cellcolor{componentGray}75.27 & \cellcolor{componentGray}0.2652 & \cellcolor{componentBlue}\underline{76.17} & \cellcolor{componentGreenDeep!68!componentGreenLight}\underline{0.2495} & \cellcolor{componentGreenDeep!49!componentGreenLight}\textbf{76.43} & \cellcolor{componentGreenDeep!100!componentGreenLight}\textbf{0.2315}  & \cellcolor{componentBlue}$+0.351$ & \cellcolor{componentGreenDeep!58!componentGreenLight}$-0.01136$ \\
Depth Pro & \cellcolor{componentGray}63.32 & \cellcolor{componentGray}0.2507 & \cellcolor{componentGreenDeep!58!componentGreenLight}\underline{64.94} & \cellcolor{componentGreenDeep!61!componentGreenLight}\underline{0.2380} & \cellcolor{componentGreenDeep!61!componentGreenLight}\textbf{65.08} & \cellcolor{componentGreenDeep!72!componentGreenLight}\textbf{0.2331}  & \cellcolor{componentBlue}$+0.312$ & \cellcolor{componentBlue}$-0.00416$ \\
UniDepth V2 & \cellcolor{componentGray}70.17 & \cellcolor{componentGray}0.2830 & \cellcolor{componentBlue}\underline{71.09} & \cellcolor{componentBlue}\underline{0.2789} & \cellcolor{componentGreenDeep!55!componentGreenLight}\textbf{71.58} & \cellcolor{componentGreenDeep!81!componentGreenLight}\textbf{0.2608}  & \cellcolor{componentBlue}$+0.288$ & \cellcolor{componentBlue}$-0.00535$ \\
\bottomrule
\end{tabular}
\end{table*}
\endgroup

\end{suppdisplay}

\clearpage
\section{Qualitative Comparisons}
\label{sec:supl_qualitative}

\Cref{fig:more_qualitative} follows the setup in \cref{fig:qualitative}
and shows depth estimates before and after outpainting in five additional
indoor and outdoor scenes.

\medskip
\begin{suppdisplay}
\begin{figure*}[p]
    \centering
    \includegraphics[width=\linewidth,height=0.84\textheight,keepaspectratio]{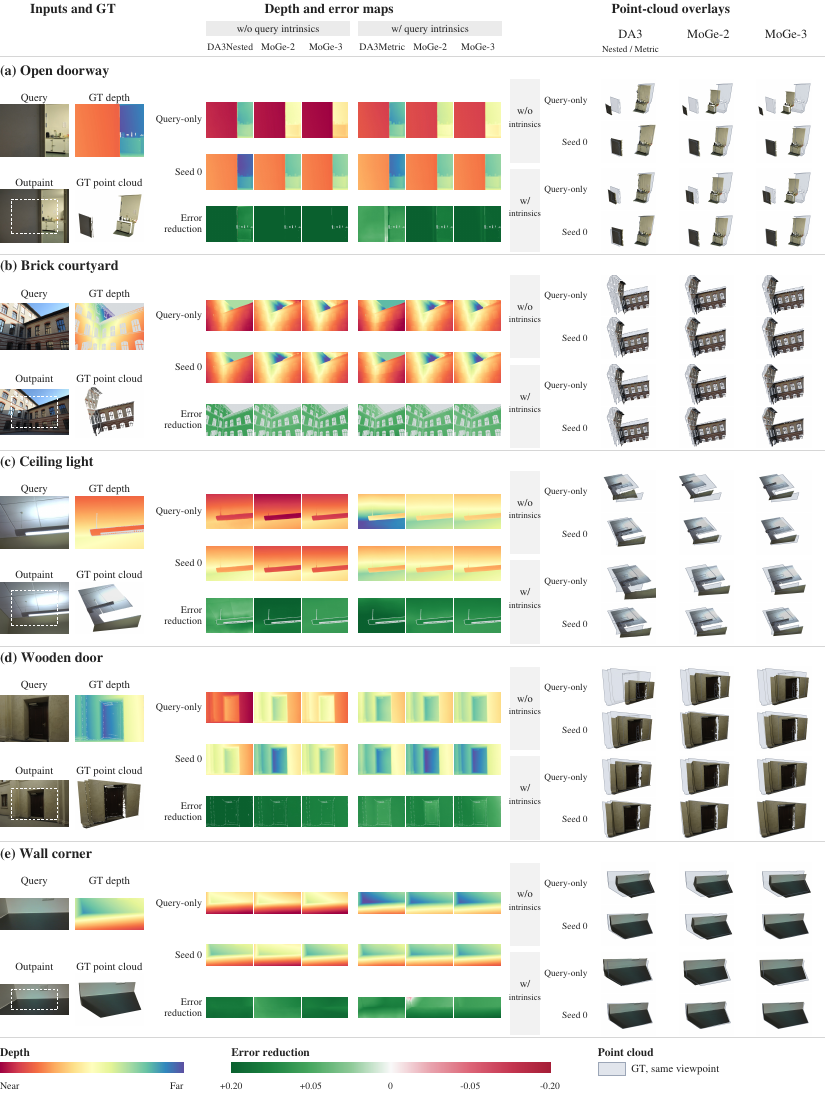}
    \caption{\textbf{Additional qualitative comparisons across five scenes.}
    Each row presents one scene. Left: query RGB, GT depth, seed-0
    outpainting, and GT point cloud; dashed boxes mark the query ROI.
    Middle: Query-only depth, seed-0 depth, and error reduction, with
    columns grouped by query-intrinsic availability.
    Right: point clouds in three model columns; upper/lower groups
    compare Query-only and seed~0 without/with query intrinsics.
    Depth colors run from \textcolor[HTML]{B2184B}{red} (near) to
    \textcolor[HTML]{5E4FA2}{purple} (far).
    \textcolor[HTML]{0B612F}{Green}/\textcolor[HTML]{DC6476}{pink}
    indicate lower/higher per-pixel AbsRel.
    \textcolor{black!45}{Light gray} point clouds show GT overlaid from
    the same viewpoint.}
    \label{fig:more_qualitative}
\end{figure*}

\end{suppdisplay}

\clearpage
\section{Failure Case Analysis}
\label{sec:supl_failure_cases}

Visually plausible outpaintings can suggest a scale inconsistent with the
actual scene, so visual quality alone is an unreliable guide to their
usefulness for metric depth estimation. \Cref{fig:supl_failure_case} shows
examples of these failures.

\medskip
\begin{suppdisplay}
\begin{figure*}[p]
    \centering
    \includegraphics[trim=0 66bp 0 0,clip,width=\linewidth,height=0.80\textheight,keepaspectratio]{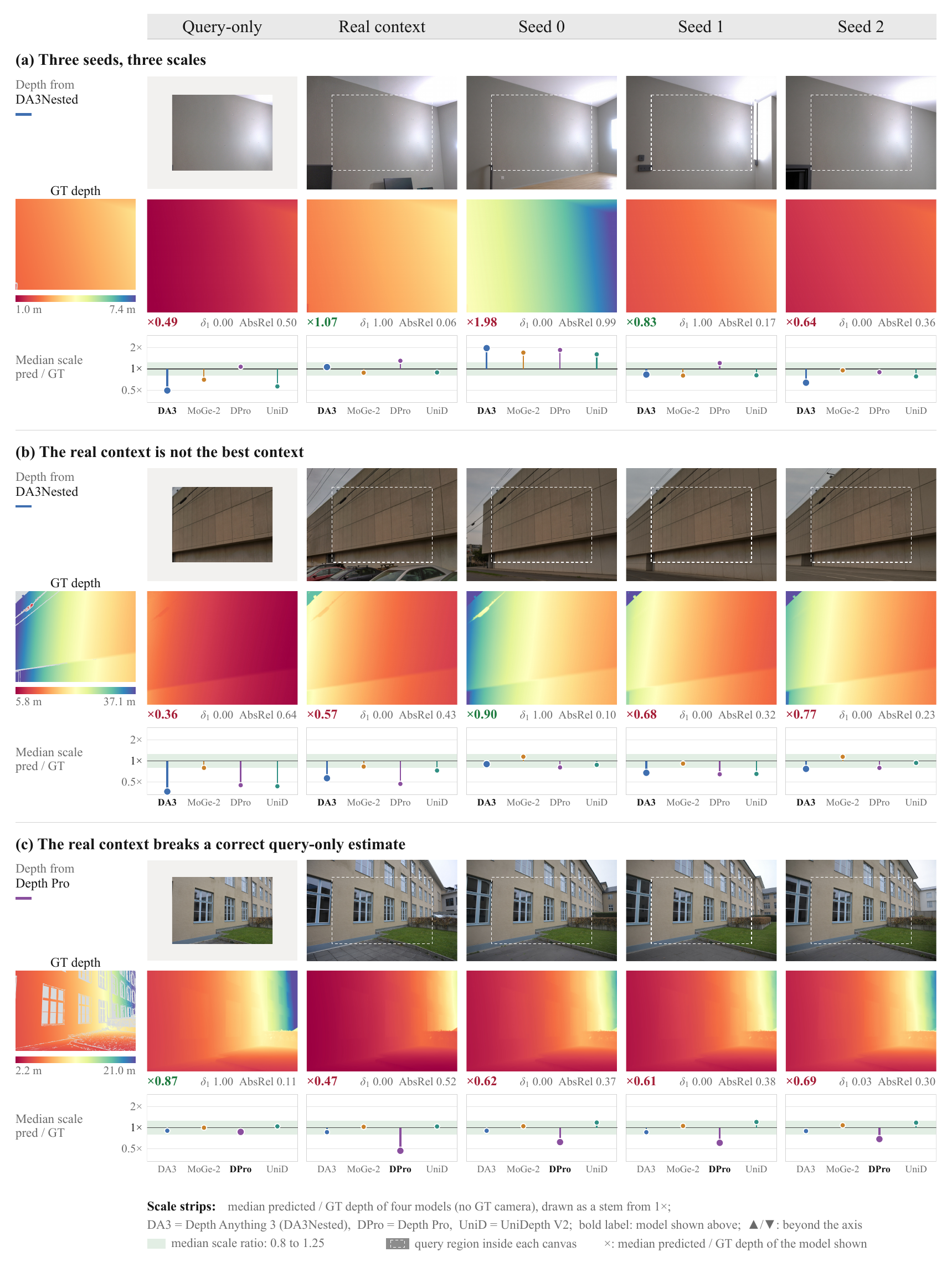}
    \caption{\textbf{Context-induced scale failures and counterintuitive cases.}
    Columns compare Query-only, real context, and seeds 0/1/2 from left
    to right. RGB inputs appear above the corresponding ROI depth
    predictions, with GT depth on the left. Dashed boxes mark the fixed
    query ROI; all metrics use its valid pixels. Predictions and GT share
    a depth color scale in meters within each case. The $\times$ value is the
    median predicted-to-GT depth ratio, with $1\times$ indicating scale
    agreement; $\delta_1$ is reported as a fraction in $[0,1]$.
    Bottom strips show median scale ratios for four models: colored
    markers correspond to the labeled models, with stems extending from
    $1\times$ to each ratio. The \textcolor{ForestGreen}{pale green} band
    marks $[0.8,1.25]$; triangles indicate values beyond the axis range.
    DA3, DPro, and UniD denote Depth Anything~3 (Nested), Depth Pro,
    and UniDepth~V2; bold labels identify the displayed depth model.
    All results are without query intrinsics.}
    \label{fig:supl_failure_case}
\end{figure*}

\end{suppdisplay}

\twocolumn[{%
\section{Context Expansion with Depth Pro 2}
\label{sec:supl_depthpro2}

Depth Pro~2-H+~\citep{hu2026depthpro2} surpasses Depth Pro in absolute depth
accuracy across all four Query-only settings ($\delta_1$, \cref{tab:exp_generated_delta1,tab:supl_depthpro2}).
Both models convert normalized inverse depth to metric depth using focal length
(\cref{sec:supl_full_image}). Each input uses its own focal estimate unless
calibration is supplied. We therefore expect full-image outpainting to remain
sensitive to the camera setting.

On crops, ContextDepth raises $\delta_1$ by 13.41 points with estimated
intrinsics and 2.46 with known intrinsics. On full images with estimated
intrinsics, selection recovers part of the drop from a single outpainting
(79.83\% to 82.82\%) but falls short of Query-only (84.01\%). The final
change goes from $-1.19$ points with estimated intrinsics to $+1.07$ with
known intrinsics, as in Depth Pro ($-12.24$ and $+1.28$). This supports
our finding that FOV sensitivity can limit gains on full images
(\cref{sec:exp_probe}).

\medskip
\begin{suppdisplay}
\begin{table*}
\centering
\caption{\textbf{Depth Pro 2-H+ on 3,406 queries.} Outpaint uses seed 0
and extends crops by 25\% per side and full images by 10\%. Colors follow
\cref{tab:supl_extent_comparison}, with darker shades for larger changes from Query-only (gray).
Bold marks the best result within each setting.
$\delta_1$ uses all valid ground-truth pixels. AbsRel requires finite,
positive predictions for the query and all three candidates in both camera
settings, excluding 0.023\% of crop pixels and 0.008\% of full-image pixels
with valid ground truth. All images are retained.}
\label{tab:supl_depthpro2}
\small
\definecolor{expBase}{HTML}{E5E5E5}
\definecolor{expGreenLight}{HTML}{E0F2DF}
\definecolor{expGreenDeep}{HTML}{87C995}
\definecolor{expRedLight}{HTML}{FBE1DD}
\definecolor{expRedDeep}{HTML}{EBA2A2}
\definecolor{expBlue}{HTML}{DDE7F5}
\definecolor{expYellow}{HTML}{FFF4C8}
\setlength{\tabcolsep}{0pt}\renewcommand{\arraystretch}{1.08}
\begin{tabularx}{\textwidth}{@{}>{\raggedright\arraybackslash}p{44pt}@{\hspace{5pt}}*{3}{>{\centering\arraybackslash}X}@{\hspace{5pt}}*{3}{>{\centering\arraybackslash}X}@{\hspace{9pt}}*{3}{>{\centering\arraybackslash}X}@{\hspace{5pt}}*{3}{>{\centering\arraybackslash}X}@{}}\toprule
 & \multicolumn{6}{c}{\textbf{Without GT camera}} & \multicolumn{6}{c}{\textbf{With GT camera}} \\
\cmidrule(lr){2-7}\cmidrule(lr){8-13}
 & \multicolumn{3}{c}{Crop} & \multicolumn{3}{c}{Full image} & \multicolumn{3}{c}{Crop} & \multicolumn{3}{c}{Full image} \\
\cmidrule(lr){2-4}\cmidrule(lr){5-7}\cmidrule(lr){8-10}\cmidrule(lr){11-13}
Metric & {\scriptsize Query-only} & {\scriptsize Outpaint} & \shortstack{\scriptsize Outpaint\\[-1pt]\scriptsize + Select} & {\scriptsize Query-only} & {\scriptsize Outpaint} & \shortstack{\scriptsize Outpaint\\[-1pt]\scriptsize + Select} & {\scriptsize Query-only} & {\scriptsize Outpaint} & \shortstack{\scriptsize Outpaint\\[-1pt]\scriptsize + Select} & {\scriptsize Query-only} & {\scriptsize Outpaint} & \shortstack{\scriptsize Outpaint\\[-1pt]\scriptsize + Select} \\\midrule
$\delta_1$ (\%) $\uparrow$
 & \cellcolor{expBase}62.80 & \cellcolor{expGreenDeep!59!expGreenLight}71.49 & \cellcolor{expGreenDeep!73!expGreenLight}\textbf{76.21}
 & \cellcolor{expBase}\textbf{84.01} & \cellcolor{expRedDeep!41!expRedLight}79.83 & \cellcolor{expYellow}82.82
 & \cellcolor{expBase}84.08 & \cellcolor{expBlue}85.59 & \cellcolor{expGreenDeep!31!expGreenLight}\textbf{86.54}
 & \cellcolor{expBase}90.89 & \cellcolor{expBlue}91.39 & \cellcolor{expBlue}\textbf{91.96} \\
AbsRel $\downarrow$
 & \cellcolor{expBase}0.2089 & \cellcolor{expYellow}0.2141 & \cellcolor{expGreenDeep!39!expGreenLight}\textbf{0.1894}
 & \cellcolor{expBase}\textbf{0.1386} & \cellcolor{expRedDeep!70!expRedLight}0.1839 & \cellcolor{expRedDeep!27!expRedLight}0.1508
 & \cellcolor{expBase}0.1391 & \cellcolor{expBlue}0.1349 & \cellcolor{expGreenDeep!25!expGreenLight}\textbf{0.1283}
 & \cellcolor{expBase}0.1121 & \cellcolor{expRedDeep!30!expRedLight}0.1257 & \cellcolor{expBlue}\textbf{0.1043} \\
\bottomrule
\end{tabularx}
\end{table*}
\end{suppdisplay}
\medskip
}]

\end{document}